\documentclass{article} 
\usepackage{iclr2027_conference,times}

\usepackage{amsmath,amsfonts,bm}

\def\eqref#1{equation~\ref{#1}}

\def\1{\bm{1}}

\DeclareMathAlphabet{\mathsfit}{\encodingdefault}{\sfdefault}{m}{sl}
\SetMathAlphabet{\mathsfit}{bold}{\encodingdefault}{\sfdefault}{bx}{n}

\usepackage{hyperref}
\usepackage{url}

\usepackage{algorithm}
\usepackage{algorithmic}
\usepackage{graphicx}
\usepackage{subcaption}
\usepackage{multirow}
\usepackage{booktabs}
\usepackage{xcolor}
\usepackage{amsmath}
\usepackage{amssymb}
\usepackage{mathtools}
\usepackage[dvipsnames,svgnames,x11names]{xcolor}
\usepackage{amsthm}

\usepackage{wrapfig}

\newtheorem{theorem}{Theorem}
\newtheorem{lemma}{Lemma}
\newtheorem{corollary}{Corollary}
\newtheorem{proposition}{Proposition}
\newtheorem{assumption}{Assumption}
\newtheorem{remark}{Remark}

\theoremstyle{definition}

\title{Conformal Prediction for Multivariate Time Series Forecasting Under Heterogeneous Distribution Shifts}

\author{Songlin Du$^{1*}$, Zhijian Zhou$^{1*}$, Xinyu Su$^{2,3*}$, Ling Luo$^{1}$, Uwe Aickelin$^{1}$\\
$^{1}$School of Computing and Information Systems, FEIT, The University of Melbourne\\
$^{2}$Artificial Intelligence Innovation and Incubation Institute, Fudan University\\
$^{3}$Shanghai Academy of Artificial Intelligence for Science\\
\texttt{\{sodu,zhijian.zhou.2\}@student.unimelb.edu.au} \quad \texttt{{xysu}@fudan.edu.cn}\\
\texttt{\{ling.luo,uwe.aickelin\}@unimelb.edu.au} 
}

\iclrfinalcopy 
\begin{document}

\maketitle
\begingroup
\renewcommand{\thefootnote}{$*$}
\footnotetext{Equal contribution.}
\endgroup

\begin{abstract}
\vspace{-2mm}
\emph{Conformal prediction on multivariate time series forecasting} provides intervals that cover true values with high probability, supporting reliable decision-making under uncertainty. Existing conformal methods typically target marginal coverage across all components and rely on the assumption that calibration and future forecast data have a joint distribution invariant under reordering. However, distribution shifts are common in time series, violating this invariance assumption, and can furthermore be heterogeneous across components in multivariate settings, leading to component-specific coverage failures. In this paper, we propose \emph{Boundary-aware Conformal Recalibration} (BaCR), which combines two complementary mechanisms: \emph{a unified recalibrator} that periodically adapts the quantile estimates used to construct prediction intervals, and \emph{component-wise trackers} that provide immediate online interval correction within the finite range supported by these quantile estimates and report a signal when additional expansion is needed. Theoretically, we derive an exact decomposition of component-wise empirical coverage error that characterizes tracker correction and the boundary limitations from the conditional quantile estimates. Experiments on a synthetic benchmark and four real-world datasets show that BaCR substantially reduces component-wise undercoverage, especially on large-shift components, and produces more efficient intervals compared to baselines. Here is the github link: https://github.com/sdu1998/BaCR. 
\end{abstract}

\vspace{-2mm}
\section{Introduction}
\vspace{-2mm}
Multivariate time series forecasting (MTSF) is a foundational task across science and engineering~\citep{aburto2007improved, liang2018geoman, lim2021time, liu2025stochastic}. Beyond point estimates, reliable uncertainty quantification is essential for deploying forecasting models in risk-sensitive settings, particularly when decisions depend on individual variables~\citep{petropoulos2022forecasting, liu2027diffx}.

Conformal prediction (CP), introduced by~\citet{vovk1999machine}, is a nonparametric framework to quantify uncertainty, which provides a finite-sample marginal coverage guarantee under the exchangeability assumption. This framework offers a general methodology for converting the outputs of black-box models into prediction sets~\citep{angelopoulos2023conformal}.

\begin{figure*}
    \centering
    \begin{subfigure}{0.48\textwidth}
        \centering
        \includegraphics[width=\linewidth]{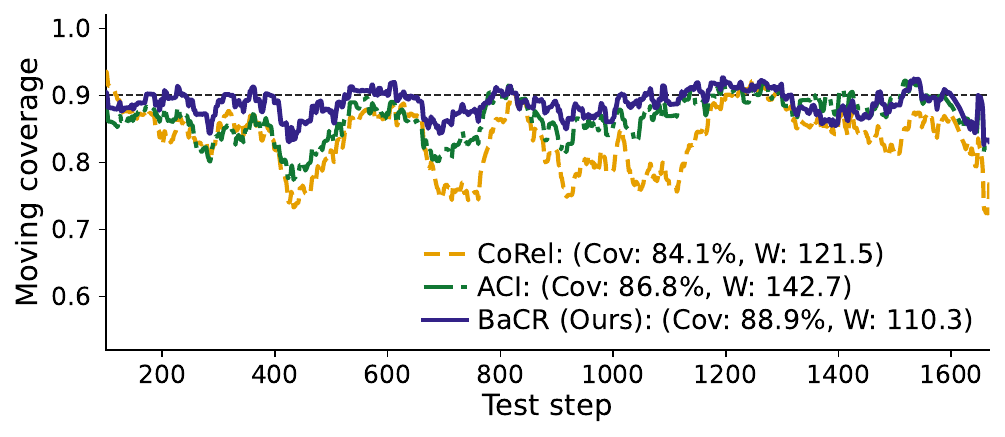}
        \vspace{-3mm}
        \caption{Largest-shift Component}
        \label{fig:IE_largeshift}
    \end{subfigure}
    \hfill
    \begin{subfigure}{0.48\textwidth}
        \centering
        \includegraphics[width=\linewidth]{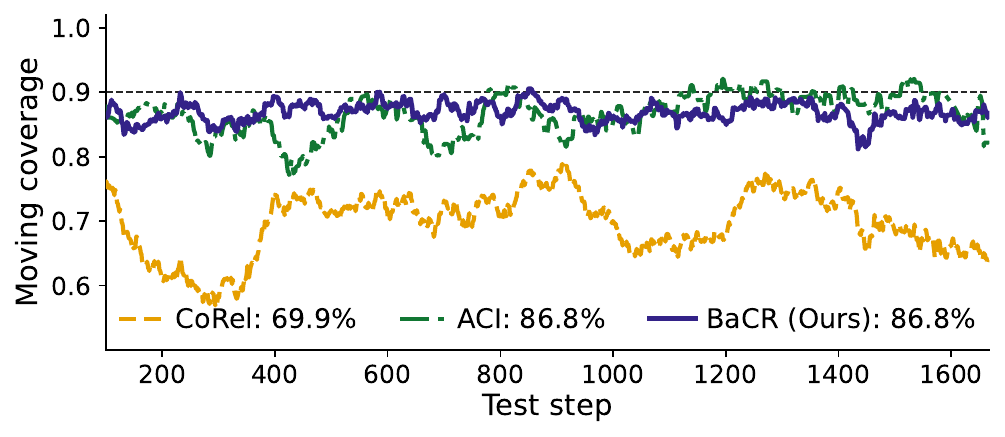}
        \vspace{-3mm}
        \caption{Worst-covered Component (per method)}
        \label{fig:IE_ownworst}
    \end{subfigure}
    \vspace{-3mm}
    \caption{Component-wise moving coverage on the AIR dataset (window of 100 test steps). Fig.~\ref{fig:IE_all}(\subref{fig:IE_largeshift}) displays the results on the component with the largest shift (The shift is measured by the residuals, and how it is measured is given in the Appendix~\ref{App:shift_measure}). Legends report empirical coverage (Cov) and Winkler score (W, $\downarrow$). Fig.~\ref{fig:IE_all}(\subref{fig:IE_ownworst}) shows the worst-covered component of each method with coverage reported in the legends (Winkler score is not reported because they are from different components). The black dashed line denotes the nominal level $1-\alpha=0.9$.}
    \label{fig:IE_all}
\end{figure*}

However, exchangeability often fails to hold in sequential data and the validity of CP may be compromised because of distributional changes~\citep{tibshirani2019conformal}. To address this challenge, conformal methods for non-exchangeable sequential data commonly model the conditional residual distribution or adapt calibration levels using online feedback. A representative method for MTSF is CoRel~\citep{cini2025relational}, which learns conditional residual quantiles from temporal and cross-component information. Despite its effectiveness, CoRel has an important practical \textit{limitation}: repeatedly retraining the underlying models can be computationally prohibitive in high-dimensional multivariate settings. As a result, coverage may degrade when the estimated conditional quantiles fail to adapt sufficiently to changes in the test-time distribution. This issue is further exacerbated by the heterogeneous nature of distribution shifts across components. In particular, components subject to severe shifts may remain persistently undercovered, even when the aggregate coverage across all components is close to the nominal level. Such persistent component-wise undercoverage may conceal substantial risks, thereby undermining the reliability of downstream decision-making.
Fig.~\ref{fig:IE_all} illustrates this limitation on the AIR dataset. CoRel experiences repeated coverage degradation on the component exhibiting the largest shift, while the worst-covered component reveals a substantially larger coverage gap. The reason is not the learned quantile estimates itself but the absence of test-time adaptation: once the distribution shifts, the quantile model lacks a mechanism to correct the resulting undercoverage.

Online conformal methods supply exactly this missing adaptation. Adaptive Conformal Inference (ACI)~\citep{gibbs2021adaptive} adjusts, after each revealed observation, the effective level at which the empirical residual distribution is queried, and thereby controls the long-run empirical coverage rate. A component-wise extension to MTSF maintains an independent calibration state for each variable, so every component receives its own feedback. Under heterogeneous shifts, however, different components may require different learning rates, making a common learning rate difficult to select, while component-specific tuning introduces a substantial burden. Moreover, online methods may produce inflated intervals to achieve desired coverage, particularly when the component is under large shift. Notably, the largest-shift component in the illustrative example (Fig.~\ref{fig:IE_all}(~\subref{fig:IE_largeshift})) is also ACI's worst-covered component (Fig.~\ref{fig:IE_all}(~\subref{fig:IE_ownworst})), suggesting that direct online level adjustment remains challenged by heterogeneous shifts. Online methods are therefore not sufficient either: they adapt a scalar, symmetric radius that carries no conditional residual information, and there might be lags on the components whose shifts are larger than others.

Motivated by these limitations, we propose \emph{Boundary-aware Conformal Recalibration} (\textbf{BaCR}), which combines a unified recalibrator with component-wise trackers without retraining the underlying models. The recalibrator updates the learned conditional quantile estimates periodically using recent residuals, while the trackers provide immediate online interval correction within the finite range supported by these estimates. When the trackers persistently use the available widening boundaries, BaCR feeds this observable saturation signal back to the recalibrator to request component-specific expansion. This signal directs additional expansion to components requiring greater tail reach without uniformly inflating all intervals.

Our contributions are summarized as follows:

\begin{itemize}
    \item We propose \textbf{BaCR}, an online conformal method that combines a unified recalibrator with component-wise trackers. The recalibrator periodically adapts the conditional quantile estimates, while the trackers provide immediate online correction and report a signal when additional expansion of quantile estimates is needed.

    \item Theoretically, we derive an exact decomposition of component-wise empirical coverage error that characterizes tracker correction and the boundary limitations arising from the finite range of the quantile estimates.

    \item We conduct a comprehensive evaluation across a synthetic benchmark and four real-world datasets, which shows that BaCR achieve better coverage--efficiency tradeoff among baselines. Component ablations further demonstrate the complementary roles of the two mechanisms and the intended response to boundary limitations.
\end{itemize}

\section{Related Work}
\vspace{-3mm}
\paragraph{Conformal Prediction.} The task of uncertainty quantification for unobserved data has been widely studied~\citep{abdar2021review, smith2024uncertainty}. Conformal inference is a significant branch of uncertainty quantification methods~\citep{vovk2005algorithmic}. The power of conformal methods stems largely from its flexibility, simplicity and theoretical guarantee. Multiple variants of conformal methods and score functions have been developed to improve the adaptivity and efficiency~\citep{vovk2015cross, lei2018distribution, romano2019conformalized, angelopoulos2020uncertainty, papadopoulos2002inductive, barber2021predictive} and have been applied to many areas~\citep{vovk2021retrain, stanton2023bayesian, cresswell2024conformal, lekeufack2024conformal}. A detailed introduction of conformal inference is provided by~\citet{angelopoulos2023conformal}.

\vspace{-3mm}
\paragraph{Conformal Prediction under Non-exchangeability.}

Conformal methods highly rely on the exchangeability, but it is often violated when they are applied to practical problems (e.g., sequential data). Recent works of developing conformal methods beyond exchangeability can be summarized into three categories. The first strategy reweights past observations to reduce the influence of calibration samples that are less relevant to the current test distribution~\citep{tibshirani2019conformal,barber2023conformal}. HopCPT~\citep{auer2023conformal} learns to retrieve and weight past residuals that are informative for the current prediction. The second strategy updates prediction intervals directly using revealed coverage errors. ACI~\citep{gibbs2021adaptive} adjusts the effective level at which the empirical residual distribution is queried, while conformal PID~\citep{angelopoulos2023pid} updates an interval threshold through control theory. Related methods develop alternative online updates and learning-rate schedules~\citep{zaffran2022adaptive,
bhatnagar2023improved,gibbs2024conformal,angelopoulos2024online}. More recent methods refine the feedback signal itself. \textcolor{black}{Error-quantified Conformal Inference (ECI)~\citep{wu2025error}} adds a smooth term to the binary coverage error, which measures how far the score lies from the threshold. \textcolor{black}{Linear Quantile Tracking (LQT)~\citep{areces2025online}} predicts the threshold with a linear model of recent scores and trains it by online gradient descent on the quantile loss. \textcolor{black}{Conformal Optimistic Prediction (COP)~\citep{hu2026distribution}} uses an estimated distribution of the scores to guide the update. For cross-sectional time series, \textcolor{black}{Temporal Quantile Adjustment (TQA)~\citep{lin2022conformal}} adjusts the quantile level of each series over time according to its past errors. Since these approaches construct or update interval sizes from past residual scores, they have a relatively broad adjustment range. The third strategy estimates future residual quantiles from historical information. SPCI~\citep{xu2023sequential} predicts residual quantiles from past window. There are also some very recent works ~\citep{liu2026online, liu2026black, du2026dynamic}. CoRel~\citep{cini2025relational} extends this direction to MTSF by learning a shared relational quantile model from temporal and cross-component information. Nevertheless, under heterogeneous shifts, the learned quantile estimates may still provide insufficient adjustment for particular components, even when coverage aggregated across components remains close to the target.
\vspace{-3mm}
\paragraph{\textcolor{black}{Recalibration of Predictive Quantiles.}} Another line of work corrects the output of a probabilistic model instead of residual scores. \citet{kuleshov2018accurate} fit a calibration map on held-out data after training, and \citet{dheur2023large} compare such post-hoc methods with conformal prediction and regularization in a large-scale empirical study. \citet{deshpande2024online} perform this recalibration online and provide guarantees for arbitrary sequences. However, an offline map remains fixed after it is fitted, while online level adjustment, as in TQA-E and \citet{deshpande2024online}, may return unbounded intervals when the required level falls outside $[0,1]$. \textcolor{black}{In contrast, BaCR tracks quantile levels within a finite range, so its intervals are always finite.} It also measures how often each tracker reaches the boundary of this range, and uses this saturation signal to guide a component-wise recalibration of the quantile values.
\vspace{-3mm}
\section{Problem Setup}
\vspace{-3mm}
\paragraph{Online Multivariate Forecasting.}

Let $X_t=(X_{1,t},\ldots,X_{N,t})\in\mathbb R^N$ denote an observation of an $N$-component multivariate time series. Given forecast origin $t$ and horizon $h\in\{1,\ldots,H\}$, the target is $Y_t^{(h)}:=X_{t+h}$. Let $\mathcal H_t$ contain all information available when this forecast is issued, before $Y_t^{(h)}$ is revealed, including historical observations and previously observed residuals. A pretrained point forecaster produces $\widehat Y_t^{(h)}=\Theta(\mathcal H_t)$.

For notational clarity, all derivations below fix the forecast horizon as $h$ and suppress the superscript $(h)$; thus every component-wise statement is to be read for a fixed component--horizon pair $(j,h)$. Feedback from a target is used only after that target has been observed. At every time $t$, we construct a collection of component-wise intervals $\{\widehat C_{j,t}\subset\mathbb R\}_{j=1}^{N}$. We do not seek simultaneous coverage of the full target vector; instead, each component is calibrated separately over time at the fixed horizon.

\paragraph{Residual Quantile Model.}

After $Y_t$ is revealed, define the point-forecast residual $R_{j,t}=Y_{j,t}-\widehat Y_{j,t}$. Before observing $Y_t$, a pretrained quantile model $\Psi$ produces an estimated conditional residual quantile $\widehat Q_{j,t}^{\tau}=[\Psi(\mathcal H_t,\tau)]_j,\, \tau\in(0,1).$ Here, $\tau$ denotes the quantile index of the conditional residual distribution: smaller and larger values of $\tau$ correspond to the lower and upper residual tails, respectively. It is distinct from the target miscoverage level $\alpha$. For a two-sided $(1-\alpha)$-interval, define the nominal endpoint indices as $\tau_{\mathrm{lo}}=\frac{\alpha}{2}, \tau_{\mathrm{hi}}=1-\frac{\alpha}{2}$.

We refer to the map $\tau\mapsto\widehat Q_{j,t}^{\tau}$, or equivalently to the arrangement of these estimates in residual value-space, as the \emph{conditional residual quantile estimates}. The corresponding true conditional quantile is $Q_{j,t}^{\tau}=\inf\left\{z\in\mathbb R: \mathbb P(R_{j,t}\le z\mid\mathcal H_t)\ge\tau\right\}$.
For a target miscoverage level $\alpha\in(0, 1)$, the pretrained residual quantile estimates give the base interval $\widehat C_{j,t}^{\mathrm{base}}
    =\left[ \widehat Y_{j,t}+\widehat Q_{j,t}^{\tau_{\mathrm{lo}}}, \; \widehat Y_{j,t}+\widehat Q_{j,t}^{\tau_{\mathrm{hi}}}\right]$.
    
These intervals provide component-specific uncertainty geometry, but they need not remain calibrated on a nonstationary test stream. The quantile model is pretrained using the pinball loss~\citep{koenker1978regression}
\begin{equation*}
    \ell_\tau(u)=u\left(\tau-\mathbf 1\{u<0\}\right),
    \qquad
    u=R_{j,t}-\widehat Q_{j,t}^{\tau}.
\end{equation*}
The point forecaster and quantile model remain frozen during online calibration.
\vspace{-2mm}
\paragraph{Component-wise Online Calibration.}

For each component $j$, define the miscoverage indicator $e_{j,t}=\mathbf 1\{Y_{j,t}\notin\widehat C_{j,t}\}.$
Its empirical coverage over $T$ steps is $
    \widehat{\mathrm{Cov}}_{j,T}
    =\frac1T\sum_{t=1}^{T}\mathbf 1\{Y_{j,t}\in\widehat C_{j,t}\}
    =1-\frac1T\sum_{t=1}^{T}e_{j,t}.
$
Our online component-wise objective is $\left|\widehat{\mathrm{Cov}}_{j,T}-(1-\alpha)\right|$ should remain small for every component $j$.
\vspace{-3mm}
\section{Methodology}
\vspace{-1mm}
\paragraph{Overview.} The proposed method BaCR consists of two modules: component-wise trackers and a unified recalibrator. Before online evaluation, the residual quantile model is trained on the calibration set and then frozen. At test time, the sequence is divided into fixed-length periods. Within each period, the trackers select component-specific endpoint levels from the available quantile range, construct prediction intervals, and update the levels after each revealed observation using coverage feedback. Tracking within learned conditional quantile estimates preserves component-specific and asymmetric residual information and can avoid the uniform interval inflation associated with directly updating a radius from past residual scores. The trade-off is that the trackers can query only the finite available quantile range. When the correction required by a component exceeds this range, an endpoint approaches an outer boundary and further updates are clipped. At the end of each period, BaCR summarizes this behavior through a saturation statistic. The unified recalibrator combines this signal with recent residuals to adjust the quantile estimates for the next period, providing targeted value-space expansion where additional correction is needed. The tracker states are then reset and replayed under the updated estimates.

\vspace{-2mm}
\paragraph{Component-wise Trackers.}

At each time step, the tracker operates in two stages: it first uses its current states to select the endpoint levels and construct a prediction interval; after the observation is revealed, it updates these states using miscoverage indicator from each endpoint. Recall that the nominal endpoint levels are $\tau_{\mathrm{lo}}=\frac{\alpha}{2}$ and $\tau_{\mathrm{hi}}=1-\frac{\alpha}{2},$ and that quantile estimates are available over $[q_{\min},q_{\max}]$, where $0<q_{\min}<\tau_{\mathrm{lo}}<\frac12 <\tau_{\mathrm{hi}}<q_{\max}<1.$

For each component $j$, the tracker maintains a lower- and an upper-endpoint adjustment state, $\delta^{\mathrm{lo}}_{j,t}$ and $\delta^{\mathrm{hi}}_{j,t}$. At the beginning of online evaluation, both states are initialized at zero, $\delta^{\mathrm{lo}}_{j,0}=
\delta^{\mathrm{hi}}_{j,0}=0,$ so that the first prediction interval uses the nominal endpoint levels. 

Before prediction at time $t$, the current states determine the effective endpoint levels $\tau^{\mathrm{lo}}_{j,t} = \tau_{\mathrm{lo}}+\delta^{\mathrm{lo}}_{j,t-1}, \tau^{\mathrm{hi}}_{j,t} = \tau_{\mathrm{hi}}+\delta^{\mathrm{hi}}_{j,t-1}$.

To keep these levels within the available quantile range and preserve the ordering of the interval endpoints, we require $\tau^{\mathrm{lo}}_{j,t}\in[q_{\min},1/2], \tau^{\mathrm{hi}}_{j,t}\in[1/2,q_{\max}].$ Equivalently, the adjustment states are constrained to
$
I_{\mathrm{lo}}
=
[q_{\min}-\tau_{\mathrm{lo}},\,
 1/2-\tau_{\mathrm{lo}}],
I_{\mathrm{hi}}
=
[1/2-\tau_{\mathrm{hi}},\,
 q_{\max}-\tau_{\mathrm{hi}}].
$

Using the effective levels, the tracker constructs the component-wise prediction interval
\begin{equation}
\widehat C_{j,t}
=
\left[
\widehat Y_{j,t}
+\widetilde Q^{\,\tau^{\mathrm{lo}}_{j,t}}_{j,t},
\;
\widehat Y_{j,t}
+\widetilde Q^{\,\tau^{\mathrm{hi}}_{j,t}}_{j,t}
\right],
\label{eqa:final_interval}
\end{equation}
where $\widetilde Q^\tau_{j,t}$ denotes the recalibrated quantile estimates.

After $Y_{j,t}$ is revealed, the tracker determines whether the observed residual falls below the lower endpoint or above the upper endpoint and updates its states as
\begin{align}
\delta^{\mathrm{lo}}_{j,t}
&:=
\delta^{\mathrm{lo}}_{j,t-1}
+\eta\left(
\frac{\alpha}{2}
-
\mathbf 1\!\left\{
R_{j,t}
<
\widetilde Q^{\,\tau^{\mathrm{lo}}_{j,t}}_{j,t}
\right\}
\right),
\nonumber\\
\delta^{\mathrm{hi}}_{j,t}
&:=
\delta^{\mathrm{hi}}_{j,t-1}
+\eta\left(
\mathbf 1\!\left\{
R_{j,t}
>
\widetilde Q^{\,\tau^{\mathrm{hi}}_{j,t}}_{j,t}
\right\}
-
\frac{\alpha}{2}
\right).
\label{eqa:level_update}
\end{align}
Here, $\eta>0$ is the tracker learning rate. After each update, the states are clipped when necessary so that $\delta^{\mathrm{lo}}_{j,t}\in I_{\mathrm{lo}}$ and $\delta^{\mathrm{hi}}_{j,t}\in I_{\mathrm{hi}}$.

A lower-side miscoverage decreases the lower endpoint level, while an upper-side miscoverage increases the upper endpoint level; both updates widen the prediction interval. Conversely, when no miscoverage occurs on a given side, the associated endpoint level moves inward: the lower level increases, whereas the upper level decreases.
Since the available quantile estimates cover only the finite grid $[q_{\min},q_{\max}]$, neither endpoint can move outward indefinitely.

When the conditional residual distribution changes in scale or shape, the current quantile estimates may no longer extend sufficiently far into one or both tails~\citep{koenker2006quantile}. Since the tracker operates within the finite grid $[q_{\min},q_{\max}]$, repeated outward corrections may bring an endpoint close to its outer boundary. This behavior is directly observable from the tracker states.

We summarize the boundary use of component $j$ during period $\mathcal T_k$ by the saturation signal
\begin{equation}
\mathrm{sat}_{j,k}
=
\frac{1}{|\mathcal T_k|}
\sum_{t\in\mathcal T_k}
\max\left\{
\frac{(-\delta^{\mathrm{lo}}_{j,t})_+}
     {\tau_{\mathrm{lo}}-q_{\min}},
\;
\frac{(\delta^{\mathrm{hi}}_{j,t})_+}
     {q_{\max}-\tau_{\mathrm{hi}}}
\right\} \in[0,1],
\label{eqa:saturation}
\end{equation}
where $(x)_+=\max\{x,0\}$.

The two normalized terms within Eq.~\ref{eqa:saturation} measure the fractions of the available outward adjustment ranges used by the lower and upper endpoints, respectively. Taking their maximum captures the endpoint closer to its outer boundary, while averaging over the period distinguishes persistent boundary use from a temporary displacement. A value close to one indicates that at least one endpoint remained close to its outer boundary for much of the period, suggesting that the component may require additional value-space expansion. A value close to zero indicates little use of the available outward adjustment range. At the end of each period, this signal is passed to the unified recalibrator.

\begin{algorithm}[h]
\caption{BaCR}
\label{alg:main}
\begin{algorithmic}[1]
\REQUIRE frozen models $\Theta$ and $\Psi$; quantile grid $\mathcal Q$; residual scales $\{\mathrm{mad}_j\}$ from the calibration split; period length $P$; recalibration buffer size $B$; parameters $\eta,\lambda,\kappa$
\STATE For every component $j$, initialize $s_{j,1}\leftarrow1$, $b_{j,1}\leftarrow0$, and $\delta^{\mathrm{lo}}_{j,0}, \delta^{\mathrm{hi}}_{j,0}\leftarrow0$
\STATE Initialize an empty rolling recalibration buffer $\mathcal B$
\FOR{period $k=1,\ldots,K$}
    \FOR{$t\in\mathcal T_k$}
        \STATE Obtain $\widehat Y_{j,t}$ and
        $\{\widehat Q^\tau_{j,t}:\tau\in\mathcal Q\}$ from
        $\Theta$ and $\Psi$ for every component $j$
        \STATE Apply $(s_{j,k},b_{j,k})$ to obtain the adjusted quantile estimates using Eq.~\ref{eqa:affine_quantile_output}
        \STATE Select the effective endpoint levels and construct $\widehat C_{j,t}$ using Eq.~\ref{eqa:final_interval}
        \STATE After $Y_{j,t}$ is revealed, update the component-wise trackers using Eq.~\ref{eqa:level_update}
        \STATE Append the revealed residuals and corresponding quantile estimates to $\mathcal B$, retaining its most recent $B$ steps
    \ENDFOR
    \STATE For every component $j$, compute $\mathrm{sat}_{j,k}$ from its tracker states using Eq.~\ref{eqa:saturation}
    \STATE For every component $j$, update $(s_{j,k+1},b_{j,k+1})$ by minimizing
    Eq.~\ref{eqa:recalibration_objective}
    \STATE Reset the tracker states and replay the observations from $\mathcal T_k$ using the updated quantile estimates
\ENDFOR
\end{algorithmic}
\end{algorithm}

\paragraph{Unified Recalibrator.}

The unified recalibrator applies a component-specific affine transformation to all quantile estimates. During period $\mathcal T_k$, the adjusted estimate at level $\tau$ is
\begin{equation}
\widetilde Q^{\,\tau}_{j,t}
=
\widehat Q^{\,1/2}_{j,t}
+
s_{j,k}
\left(
\widehat Q^{\,\tau}_{j,t}
-
\widehat Q^{\,1/2}_{j,t}
\right)
+
b_{j,k},
\ \ \  s_{j,k}>0,
\label{eqa:affine_quantile_output}
\end{equation}
where $s_{j,k}$ controls the scale around the estimated median and $b_{j,k}$ controls the location. The positive scale preserves the ordering of the pretrained quantile estimates. The recalibrator is initialized with $s_{j,1}=1$ and $b_{j,1}=0$, so the first period uses the pretrained estimates unchanged. Its parameters remain fixed within each period.

At the end of period $\mathcal T_k$, the recalibrator updates these parameters using recent residuals from a rolling recalibration buffer and the saturation signals produced by the trackers. Let $\mathrm{mad}_j>0$ be the mean absolute deviation of the point-forecast residuals of component $j$ around their median, computed on a held-out part of the calibration split and fixed before online evaluation. At the end of period $\mathcal T_k$, the scale-normalized multi-quantile pinball loss over the buffer $\mathcal B$ is
\begin{equation}
\overline{\mathcal L}^{\mathrm{pin}}_{j,k}(s_j,b_j)
=
\frac{1}{\mathrm{mad}_j\,|\mathcal Q|\,|\mathcal B|}
\sum_{t\in\mathcal B}\sum_{\tau\in\mathcal Q}
\ell_\tau\!\left(R_{j,t}-\widetilde Q^{\,\tau}_{j,t}(s_j,b_j)\right),
\label{eqa:normalized_pinball}
\end{equation}
where $\mathcal Q$ is the quantile grid and $\widetilde Q^{\,\tau}_{j,t}(s_j,b_j)$ is given by Eq.~\ref{eqa:affine_quantile_output} with parameters $(s_j,b_j)$. The recalibration objective is
\begin{equation}
\mathcal L_{j,k}(s_j,b_j)
=
\overline{\mathcal L}^{\mathrm{pin}}_{j,k}(s_j,b_j)+
\lambda
\left(
\log s_j-\kappa\,\mathrm{sat}_{j,k}
\right)^2,
\label{eqa:recalibration_objective}
\end{equation}
and the parameters for the next period are obtained by minimizing this objective over $s_j>0$ and $b_j\in\mathbb R$. The parameter $\lambda>0$ controls the strength of this penalty, while $\kappa>0$ determines how strongly the observed saturation is passed to scale expansion. Since $\ell_\tau(u)/\mathrm{mad}_j=\ell_\tau(u/\mathrm{mad}_j)$, the pinball term does not depend on the units of component $j$. The two terms are therefore on comparable scales, and one pair $(\lambda,\kappa)$ can be shared across components and datasets with different residual magnitudes.

The pinball term adapts the location and scale of the quantile estimates to the recent residual distribution. The second term is a boundary-aware penalty that encourages the log-scale to follow the saturation-dependent target $\kappa\,\mathrm{sat}_{j,k}$. 
Since the affine transformation is centered at the estimated median, increasing $s_j$ moves lower quantile estimates downward and upper quantile estimates upward, thereby expanding the estimates in value-space. A larger saturation value therefore encourages additional expansion for a component whose tracker persistently approaches an outer boundary. When $\mathrm{sat}_{j,k}=0$, the scale target is $s_j=1$, while the pinball term can still adjust both $s_j$ and $b_j$ according to the recent residuals.

After the recalibrator is updated, the tracker states are reset and replayed over the observations from the completed period using the new quantile estimates. The resulting states initialize the trackers for period $\mathcal T_{k+1}$. The complete procedure is summarized in Algorithm~\ref{alg:main}.

\section{Theoretical Analysis}

We analyze the component-wise coverage of BaCR. Since the endpoint levels are restricted to the finite conditional quantile levels $[q_{\min},q_{\max}]$, some tracker updates may be clipped at the boundaries. Theorem~\ref{thm:coverage-decomp} decomposes the resulting coverage gap into the tracker state changes and the clipping at the outer and inner boundaries. This decomposition holds for every realized sequence and requires neither exchangeability nor accurate quantile estimates. Formal definitions and proofs are provided in Appendix~\ref{app:coverage-analysis}.

\begin{theorem}[Component-wise coverage decomposition]
\label{thm:coverage-decomp}
For every component $j$ and every realized sequence of $T=KP$ online
steps,
\begin{equation}
\widehat{\mathrm{Cov}}_{j,T}-(1-\alpha)
=
-\mathcal G_{j,T}
-\left(1-\frac{\alpha}{2}\right)
 \bar\pi^{\mathrm{wid}}_{j,T}
+\frac{\alpha}{2}
 \bar\pi^{\mathrm{nar}}_{j,T}.
\label{eq:coverage-decomp}
\end{equation}
Consequently,
\begin{equation}
\begin{aligned}
-|\mathcal G_{j,T}|
-\left(1-\frac{\alpha}{2}\right)
 \bar\pi^{\mathrm{wid}}_{j,T}
&\le
\widehat{\mathrm{Cov}}_{j,T}-(1-\alpha)
\le
|\mathcal G_{j,T}|
+\frac{\alpha}{2}
 \bar\pi^{\mathrm{nar}}_{j,T}.
\end{aligned}
\label{eq:coverage-bounds}
\end{equation}
Here, $\mathcal G_{j,T}$ is the sum of the within-period upper-state changes minus the lower-state changes, divided by $\eta T$, while $\bar\pi^{\mathrm{wid}}_{j,T}$ and $\bar\pi^{\mathrm{nar}}_{j,T}$ are the average normalized update amounts clipped at the outer grid boundaries and the median boundaries, respectively. Their complete definitions are given in Appendix~\ref{app:coverage-analysis}.
\end{theorem}

The proof follows the telescoping argument underlying the long-run coverage analysis of ACI~\citep{gibbs2021adaptive}. Theorem~\ref{thm:coverage-decomp} extends this argument to separate lower- and upper-endpoint trackers. Restricting the trackers to a finite quantile grid produces the two explicit boundary clipping terms in Eq.~\ref{eq:coverage-decomp}. The first term in Eq.~\ref{eq:coverage-decomp} records the difference between the accumulated changes of the tracker states. The second term represents outward updates clipped at $q_{\min}$ or $q_{\max}$ and therefore contributes directly to undercoverage. The third represents inward updates clipped at the median boundaries and contributes in the opposite direction. Accordingly, the bounds in Eq.~\ref{eq:coverage-bounds} are asymmetric: widening clipping appears only in the lower bound with coefficient $1-\alpha/2$, whereas narrowing clipping appears only in the upper bound with coefficient $\alpha/2$. Since widening clipping is the boundary term that lowers coverage, BaCR defines saturation using outward boundary use. Let $\overline{\mathrm{sat}}_{j,T}=\frac{1}{K}\sum_{k=1}^{K}\mathrm{sat}_{j,k}$. Then $\bar\pi^{\mathrm{wid}}_{j,T} \le \overline{\mathrm{sat}}_{j,T}$. Thus, the observed period-averaged saturation provides an upper bound on the widening-clipping term. Narrowing clipping is retained in the exact decomposition but is not used as a recalibration signal. The corresponding definitions and proof are given in Appendix~\ref{app:coverage-analysis}.

A complementary telescoping argument bounds $|\mathcal G_{j,T}|$ by a bounded initial-to-final endpoint term plus the cumulative magnitude of the period-boundary state changes, divided by $\eta T$. Consequently, continuous state carry-over yields an $O((\eta T)^{-1})$ term. Under reset and replay, the term still vanishes when the cumulative period-boundary variation is $o(\eta T)$. The proof is provided in Appendix~\ref{app:coverage-analysis}.

\begin{remark}[Vanishing and boundary-limited cases]
\label{rem:coverage-cases}
Suppose the conditional residual distribution is continuous and the adjusted quantile estimates equal the true conditional residual quantiles over the feasible levels. The nominal tracker state is then a common interior restoring point, and the expected clipping terms are of order $O((\eta P)^{-1}+\eta)$. Therefore, along a sequence of designs indexed by $P$, with $\eta=\eta_P$, $\eta_P\to0$, and $\eta_P P\to\infty$, all three terms in Eq.~\ref{eq:coverage-decomp} vanish and $\widehat{\mathrm{Cov}}_{j,T}\to1-\alpha$ in $L^1$. Exact quantile accuracy is sufficient but not necessary. The same conclusion extends to misspecified quantiles when, for each endpoint within each period, the conditional expected updates are zero at a common point separated from the feasible boundaries by a uniform positive margin and consistently direct the tracker state toward that point, and when the approximation and replay errors across periods vanish at the required rates. Requiring the same point at every step is stronger than requiring it only for the period-average update. If no interior restoring point exists, widening clipping may persist and quantile-level adjustment alone cannot attain the target tail frequency. BaCR therefore uses the saturation signal to encourage additional value-space expansion. The formal conditions, finite-time bounds, and limitations are given in Appendix~\ref{app:coverage-analysis}. 
\end{remark}

\paragraph{\textcolor{black}{A concrete shift class and scope.}}
\textcolor{black}{The pathwise decomposition above does not by itself ensure a vanishing coverage error. Appendix~\ref{app:location-scale} provides sufficient conditions under slowly varying location--scale shifts with a correctly specified symmetric residual shape. For the immediate-feedback setting, Corollary~\ref{cor:A-ls} establishes the convergence of the component-wise time-averaged coverage to $1-\alpha$, subject to the stated restriction on the shift magnitude, a vanishing optimization gap of the recalibrator, and asymptotic conditions on the step size, the period length, the buffer size and the jump frequency. These results do not establish an end-to-end coverage guarantee for the complete algorithm under arbitrary distribution shifts. Unlike ACI, which can issue unbounded intervals, BaCR tracks a finite quantile range and relies on recalibration when this range is insufficient.}
\vspace{-5mm}
\section{Experiments}
\vspace{-1mm}
\subsection{Setup}

\paragraph{Underlying Algorithms.} We use two point forecasters $\Theta$: a recurrent network (RNN)~\citep{cho2014properties} and a Transformer~\citep{vaswani2017attention}. On top of each, we train a quantile neural network $\Psi$~\citep{cini2023taming} that outputs quantile estimates on a fixed grid $\tau\in\{0.01,\dots,0.99\}$ (step $0.01$). Each series is split chronologically into training, calibration, and test sets of $48\%$, $32\%$, and $20\%$, respectively. $\Theta$ is trained on the training set and $\Psi$ on $\Theta$'s residuals over the calibration set. Both $\Theta$ and $\Psi$ are fit once and then frozen. The evaluation is performed on the test set.
\vspace{-2mm}
\paragraph{Baselines.} We compare against eight conformal baselines spanning methods from the Related Work. \textbf{Traditional}: Split Conformal Prediction (SCP)~\citep{papadopoulos2002inductive}, a static calibration-quantile baseline under exchangeability. \textbf{Weighted}: NexCP~\citep{barber2023conformal}, which reweights calibration scores toward recent observations, and HopCPT~\citep{auer2023conformal}, which retrieves and weights relevant past residuals with a modern Hopfield network. \textbf{Quantile regression}: SPCI~\citep{xu2023sequential} and CoRel~\citep{cini2025relational}, which fit a quantile random forest and neural network on past residuals. \textbf{Online adaptive methods}: ACI~\citep{gibbs2021adaptive}, \textcolor{black}{LQT~\citep{areces2025online} and COP~\citep{hu2026distribution}}, which update the interval threshold or quantile level online from coverage feedback. \textcolor{black}{The results of ECI~\citep{wu2025error} and conformal PID~\citep{angelopoulos2023pid} are reported in the appendix (Tab.~\ref{tab:syn_het}, \ref{tab:syn_sev}, \ref{tab:full} and~\ref{tab:horizon}).}
\vspace{-2mm}
\paragraph{Implementation and Settings.} Baseline configurations follow the recommended settings in their original papers and available public implementations. Repository sources and any implementation-specific adaptations are reported in Appendix~\ref{App:implementation}. BaCR uses a common configuration across all datasets and backbones. \textcolor{black}{In the multi-step experiments, all online methods use causal multi-step feedback: the target of horizon $h$ updates a method only after it has been observed}, which is $h-1$ steps later than for $h=1$. This protocol is identical across methods (Appendix~\ref{App:implementation}). A complete sensitivity analysis is provided in Appendix~\ref{App:sens}.
\vspace{-2mm}
\paragraph{Evaluation Metrics.} We use three metrics: the \emph{coverage deviation}, \textcolor{black}{interval width} and the \emph{Winkler score}~\citep{winkler1972decision}. At the target coverage $1-\alpha=0.9$, the \emph{coverage deviation} is computed as $\Delta\mathrm{Cov}=100(\overline{\mathrm{Cov}}-0.9)$ percentage points (pp). Coverage is considered empirically acceptable if \(|\Delta\mathrm{Cov}| \leq 1\) pp (this tolerance is an evaluation convention rather than a formal definition). 
For the main comparison, we report metrics over all components and over the $S^{+}$ slice (the top 10\% components with the largest shifts). For component ablations, we additionally stratify by the \emph{local tail pressure} $\chi$ of a component within a window (defined in Appendix~\ref{app:chi-strata}), which compares the outward reach that window requires for nominal coverage against the reference radius given by the calibration residual tails.

\vspace{-2mm}

\subsection{Synthetic Datasets}

\begin{wraptable}{r}{0.58\textwidth}
\centering
\vspace{-4mm}
\caption{Synthetic results over 10 seeds (RNN, mean$_{\pm\text{std}}$). \textbf{Bold}: lowest value among methods that maintain acceptable coverage  ($|\Delta$Cov$|\le1$). \textit{Oracle} is not a competing method but the interval from the known generative scale.}
\label{tab:synth}

\scriptsize
\setlength{\tabcolsep}{5pt}

\resizebox{\linewidth}{!}{%
\begin{tabular}{lcccc}
\toprule
Method & $\Delta$Cov(\%) & Winkler $\downarrow$ 
& $\Delta$Cov$_{S^+}(\%)$ & Winkler$_{S^+}\downarrow$ \\
\midrule
\textit{Oracle} 
& \textit{$+0.0_{\pm0.1}$} 
& \textit{$3.91_{\pm0.52}$} 
& \textit{$+0.0_{\pm0.2}$} 
& \textit{$3.46_{\pm0.84}$} \\
\midrule
SCP & $-4.9_{\pm1.4}$ & $6.21_{\pm0.74}$ & $-21.4_{\pm4.4}$ & $6.91_{\pm1.62}$ \\
NexCP & $+0.5_{\pm0.0}$ & $4.83_{\pm0.61}$ & $+0.3_{\pm0.1}$ & $4.41_{\pm1.05}$ \\
HopCPT & $-0.5_{\pm1.1}$ & $5.21_{\pm0.62}$ & $-5.7_{\pm2.4}$ & $5.26_{\pm1.37}$ \\
SPCI & $-4.6_{\pm1.2}$ & $6.02_{\pm0.72}$ & $-17.4_{\pm3.3}$ & $6.29_{\pm1.44}$ \\
CoRel & $-0.6_{\pm0.8}$ & $4.35_{\pm0.55}$ & $-2.1_{\pm0.8}$ & $3.81_{\pm0.88}$ \\
ACI & $-0.1_{\pm0.0}$ & $4.69_{\pm0.61}$ & $-0.1_{\pm0.1}$ & $4.23_{\pm1.02}$ \\
\textcolor{black}{LQT} & \textcolor{black}{$+0.1_{\pm0.0}$} & \textcolor{black}{$4.57_{\pm0.60}$} & \textcolor{black}{$+0.1_{\pm0.0}$} & \textcolor{black}{$4.08_{\pm0.97}$} \\
\textcolor{black}{COP} & \textcolor{black}{$-0.8_{\pm0.0}$} & \textcolor{black}{$4.83_{\pm0.64}$} & \textcolor{black}{$-0.9_{\pm0.1}$} & \textcolor{black}{$4.33_{\pm1.04}$} \\
\textbf{BaCR} 
& $-0.4_{\pm0.2}$ 
& $\mathbf{4.18_{\pm0.54}}$ 
& $-0.9_{\pm0.3}$ 
& $\mathbf{3.75_{\pm0.89}}$ \\
\bottomrule
\end{tabular}%
}

\vspace{-2mm}
\end{wraptable}
\vspace{-2mm}

\paragraph{Description.} We construct a multivariate time series by introducing fully controlled heterogeneous distribution shifts. 
For $N=100$ components over $T=12000$ steps, each component follows a heterogeneous AR(1) process $y_{i,t}=a_i\,y_{i,t-1}+\sigma_{i,t}\,\varepsilon_{i,t}, a_i\sim\mathcal U(0.3,0.8).$ The innovation scale composes three independent per-component stresses on a base level $\sigma_0=0.4$, $\sigma_{i,t}=\sigma_0\,A_i\,B_i(t)\,C_{i,t},$ clipped to $[0.05,10]$, where: (1) cross-component heteroscedasticity $A_i=e^{Z_i}$, $Z_i\sim\mathcal N(0,1.3^2)$, so some components are an order of magnitude noisier than others; (2) per-component cyclic volatility $B_i(t)=1+0.95\sin(2\pi t/200+\phi_i)$, $\phi_i\sim\mathcal U(0,2\pi)$, each component peaking at a different phase; and (3) per-component volatility regimes $C_{i,t}$, in which each component's time axis is split into $8$ contiguous segments at random change-points, each segment receiving an independent level $e^{\zeta}$, $\zeta\sim\mathcal N(0,0.96^2)$, yielding a non-stationary piecewise-constant scale. The innovations $\varepsilon_{i,t}$ are heavy-tailed, drawn from a Student-$t$ with per-component degrees of freedom $\nu_i\in\{3,4,5\}$. 

\paragraph{Results.} 
Tab.~\ref{tab:synth} reports the results on the controlled synthetic dataset. Several baselines (NexCP, HopCPT, CoRel and the online adaptive methods) are coverage-acceptable (\(|\Delta\mathrm{Cov}| \leq 1\)) across all components, and BaCR stays close to the nominal coverage level. This confirms that marginal coverage alone does not reveal the hard-component failure targeted in this work. The difference becomes clear on $S^+$ slice. Several baselines lose coverage on this slice. SCP and SPCI fail by a large margin ($-21.4$ and $-17.4$ pp). HopCPT and CoRel are acceptable on all components, but fall outside the band here ($-5.7$ and $-2.1$ pp). In contrast, only NexCP, the online adaptive methods (ACI, LQT and COP) and BaCR remain within the coverage-acceptable band on both the full population and $S^+$ slice. The key difference among these methods is efficiency. The four baselines maintain coverage by producing wider intervals, whereas BaCR remains sharper. (Tab.~\ref{tab:synth} omits the interval widths, which are reported in Appendix~\ref{App:exp_full_synthetic} (Tab.~\ref{tab:syn_sev}, $d=1.6$).) On $S^+$ slice, \textcolor{black}{BaCR achieves a lower Winkler score than all of them (3.75, compared with 4.08 for LQT, the best of the four)}, and stays close to the oracle reference. Thus, among the methods lying within the coverage-acceptable band on both views, BaCR attains the lowest Winkler score. \textcolor{black}{We further evaluated the performance of the proposed method under varying levels of heterogeneity and shift severity, with the corresponding results and analyses presented in Appendix~\ref{App:exp_full_synthetic} (Tab.~\ref{tab:syn_het} and Tab.~\ref{tab:syn_sev}).}

\vspace{-2mm}
\subsection{Real Datasets}

\paragraph{Description.} 
Four real MTSF datasets are used. \textbf{AIR}~\citep{zheng2015forecasting} is hourly air-quality monitoring from $437$ stations across different Chinese cities ($H=3$). \textbf{LA} and \textbf{BAY}~\citep{li2017diffusion} are traffic-speed readings in Los Angeles ($H=12$) and the Bay Area ($H=6$), respectively; \textbf{SD}~\citep{liu2023largest} is the San Diego subset of LargeST ($H=6$). We follow the preprocessing steps of works~\citep{Cini_Torch_Spatiotemporal_2022}. \textcolor{black}{The shifts in these datasets are heterogeneous across components: the test coverage of a per-component SCP interval ranges from under-coverage to over-coverage within each dataset (Appendix~\ref{App:real_het}, Tab.~\ref{tab:real_het}).}

\paragraph{Results.} Tab.~\ref{tab:real} reports the results under causal multi-step feedback. On all components, \textcolor{black}{BaCR remains within the coverage band on all four datasets ($+0.2$ to $+0.4$ pp) and attains the lowest Winkler score among coverage-acceptable methods in every case.} Under this protocol, ACI and CoRel under-cover on all four datasets, and only NexCP and LQT stay within the band everywhere. \textcolor{black}{LQT is the strongest of the recent online baselines, but its Winkler score is still 13--32\% higher than that of BaCR.} In terms of width, BaCR is the narrowest coverage-acceptable method on AIR and LA. On BAY and SD, LQT and HopCPT are slightly narrower (6.5 vs.\ 6.6 and 90.1 vs.\ 97.4), but their Winkler scores are higher, which means that their misses are larger. The $S^+$ slice shows the failures on the components with the largest shifts. ACI and CoRel fall outside the band on all four datasets. \textcolor{black}{BaCR stays within the band on AIR, LA and SD, where it has both the narrowest intervals and the lowest Winkler score among coverage-acceptable methods.} BAY is the only case where BaCR falls just outside the band ($-1.2$ pp), although its Winkler score is still the lowest of all methods (12.8). This gap comes from five of the 32 $S^+$ components, whose required expansion exceeds the bounded correction of BaCR. The complete results, including the RNN backbone, are reported in Tab.~\ref{tab:full} in Appendix~\ref{App:exp_full_main}. \textcolor{black}{The results for individual forecast horizons are reported in Tab.~\ref{tab:horizon} in Appendix~\ref{App:horizon}.}

\begin{table*}[h]
\centering
\caption{\textcolor{black}{Performance on real datasets under causal multi-step feedback} (Transformer, mean$_{\pm\text{std}}$ over 10 seeds). \textbf{Bold}: lowest value among methods with $|\Delta$Cov$|\le1$ ($|\Delta$Cov$_{S^+}|\le1$ for $S^+$ rows).}
\vspace{-2mm}
\scriptsize
\setlength{\tabcolsep}{3pt}
\resizebox{\textwidth}{!}{%
\begin{tabular}{llccccccccc}
\toprule
 & & SCP & NexCP & HopCPT & SPCI & CoRel & ACI & LQT & COP & \textbf{BaCR} \\
\midrule
\multirow{6}{*}{\rotatebox{90}{AIR}} & $\Delta$Cov(\%) & $+3.3_{\pm0.1}$ & $+0.8_{\pm0.0}$ & $+2.3_{\pm0.3}$ & $-1.4_{\pm0.2}$ & $-2.2_{\pm0.4}$ & $-1.2_{\pm0.0}$ & $-0.1_{\pm0.0}$ & $-0.7_{\pm0.0}$ & $+0.3_{\pm0.2}$ \\
 & Width$\downarrow$ & $75.4_{\pm0.3}$ & $66.7_{\pm0.5}$ & $73.7_{\pm2.0}$ & $67.3_{\pm0.6}$ & $54.3_{\pm0.6}$ & $75.0_{\pm0.5}$ & $70.9_{\pm0.4}$ & $97.1_{\pm0.7}$ & $\mathbf{62.7_{\pm0.5}}$ \\
 & Winkler$\downarrow$ & $111.8_{\pm1.0}$ & $105.3_{\pm0.9}$ & $113.4_{\pm4.9}$ & $118.4_{\pm0.8}$ & $89.7_{\pm0.7}$ & $112.3_{\pm0.8}$ & $104.2_{\pm0.6}$ & $130.7_{\pm0.9}$ & $\mathbf{91.4_{\pm0.8}}$ \\
 & $\Delta$Cov$_{S^+}$(\%) & $-1.4_{\pm0.2}$ & $+0.7_{\pm0.0}$ & $-0.1_{\pm0.4}$ & $-4.3_{\pm0.3}$ & $-5.7_{\pm0.6}$ & $-1.6_{\pm0.0}$ & $-0.0_{\pm0.0}$ & $-0.7_{\pm0.0}$ & $-0.6_{\pm0.3}$ \\
 & Width$_{S^+}\downarrow$ & $53.0_{\pm1.6}$ & $61.5_{\pm1.5}$ & $68.7_{\pm2.5}$ & $54.8_{\pm1.5}$ & $44.7_{\pm0.7}$ & $69.9_{\pm1.4}$ & $64.7_{\pm1.3}$ & $95.5_{\pm2.4}$ & $\mathbf{54.4_{\pm1.3}}$ \\
 & Winkler$_{S^+}\downarrow$ & $110.4_{\pm2.2}$ & $105.5_{\pm2.4}$ & $153.6_{\pm29.2}$ & $116.2_{\pm2.2}$ & $91.0_{\pm2.4}$ & $111.5_{\pm2.4}$ & $100.9_{\pm2.3}$ & $131.0_{\pm3.2}$ & $\mathbf{88.7_{\pm2.1}}$ \\
\midrule
\multirow{6}{*}{\rotatebox{90}{LA}} & $\Delta$Cov(\%) & $-2.3_{\pm0.1}$ & $-0.0_{\pm0.0}$ & $-0.1_{\pm0.5}$ & $-5.4_{\pm0.1}$ & $-1.1_{\pm0.1}$ & $-1.9_{\pm0.0}$ & $-0.2_{\pm0.1}$ & $-0.5_{\pm0.1}$ & $+0.4_{\pm0.1}$ \\
 & Width$\downarrow$ & $14.7_{\pm0.2}$ & $18.0_{\pm0.2}$ & $15.6_{\pm0.6}$ & $12.6_{\pm0.1}$ & $14.4_{\pm0.2}$ & $16.7_{\pm0.2}$ & $16.7_{\pm0.5}$ & $19.3_{\pm0.8}$ & $\mathbf{15.0_{\pm0.3}}$ \\
 & Winkler$\downarrow$ & $32.3_{\pm0.4}$ & $31.7_{\pm0.3}$ & $27.6_{\pm0.7}$ & $34.2_{\pm0.5}$ & $22.6_{\pm0.2}$ & $30.2_{\pm0.3}$ & $29.6_{\pm0.5}$ & $32.0_{\pm0.5}$ & $\mathbf{22.4_{\pm0.3}}$ \\
 & $\Delta$Cov$_{S^+}$(\%) & $-6.0_{\pm0.4}$ & $-0.3_{\pm0.1}$ & $-1.5_{\pm0.6}$ & $-6.2_{\pm0.2}$ & $-1.5_{\pm0.2}$ & $-2.4_{\pm0.0}$ & $-0.2_{\pm0.1}$ & $-0.3_{\pm0.1}$ & $-0.1_{\pm0.2}$ \\
 & Width$_{S^+}\downarrow$ & $12.6_{\pm1.0}$ & $21.1_{\pm0.7}$ & $16.4_{\pm1.1}$ & $13.1_{\pm0.3}$ & $15.3_{\pm0.4}$ & $18.9_{\pm0.5}$ & $18.8_{\pm1.1}$ & $23.3_{\pm1.3}$ & $\mathbf{15.7_{\pm0.5}}$ \\
 & Winkler$_{S^+}\downarrow$ & $41.7_{\pm1.2}$ & $39.7_{\pm1.2}$ & $34.4_{\pm1.2}$ & $42.8_{\pm1.3}$ & $26.5_{\pm0.8}$ & $37.1_{\pm0.9}$ & $36.5_{\pm1.4}$ & $40.0_{\pm1.2}$ & $\mathbf{26.0_{\pm0.8}}$ \\
\midrule
\multirow{6}{*}{\rotatebox{90}{BAY}} & $\Delta$Cov(\%) & $-0.6_{\pm0.0}$ & $+0.3_{\pm0.0}$ & $+0.1_{\pm0.4}$ & $-0.5_{\pm0.1}$ & $-1.1_{\pm0.1}$ & $-1.3_{\pm0.0}$ & $+0.3_{\pm0.0}$ & $+1.6_{\pm0.0}$ & $+0.4_{\pm0.1}$ \\
 & Width$\downarrow$ & $7.1_{\pm0.1}$ & $7.4_{\pm0.1}$ & $6.7_{\pm0.3}$ & $6.9_{\pm0.1}$ & $6.3_{\pm0.0}$ & $7.1_{\pm0.0}$ & $\mathbf{6.5_{\pm0.0}}$ & $8.4_{\pm0.1}$ & $6.6_{\pm0.1}$ \\
 & Winkler$\downarrow$ & $17.1_{\pm0.1}$ & $13.2_{\pm0.1}$ & $10.4_{\pm0.6}$ & $13.7_{\pm0.1}$ & $9.7_{\pm0.1}$ & $11.6_{\pm0.1}$ & $11.2_{\pm0.1}$ & $14.4_{\pm0.1}$ & $\mathbf{9.4_{\pm0.1}}$ \\
 & $\Delta$Cov$_{S^+}$(\%) & $-2.9_{\pm0.3}$ & $+0.3_{\pm0.0}$ & $-0.8_{\pm0.5}$ & $-2.7_{\pm0.2}$ & $-4.5_{\pm0.2}$ & $-1.3_{\pm0.0}$ & $+0.2_{\pm0.0}$ & $+1.3_{\pm0.1}$ & $-1.2_{\pm0.2}$ \\
 & Width$_{S^+}\downarrow$ & $7.7_{\pm0.2}$ & $10.2_{\pm0.1}$ & $\mathbf{8.3_{\pm0.3}}$ & $7.8_{\pm0.1}$ & $7.4_{\pm0.1}$ & $9.4_{\pm0.1}$ & $8.6_{\pm0.1}$ & $11.9_{\pm0.1}$ & $8.6_{\pm0.1}$ \\
 & Winkler$_{S^+}\downarrow$ & $24.6_{\pm0.1}$ & $17.8_{\pm0.1}$ & $\mathbf{14.5_{\pm0.9}}$ & $19.1_{\pm0.2}$ & $13.4_{\pm0.2}$ & $15.7_{\pm0.2}$ & $15.2_{\pm0.2}$ & $19.5_{\pm0.1}$ & $12.8_{\pm0.2}$ \\
\midrule
\multirow{6}{*}{\rotatebox{90}{SD}} & $\Delta$Cov(\%) & $-2.4_{\pm0.2}$ & $+0.6_{\pm0.0}$ & $-0.1_{\pm0.2}$ & $-4.4_{\pm0.2}$ & $-2.8_{\pm0.5}$ & $-1.2_{\pm0.0}$ & $+0.1_{\pm0.0}$ & $-0.4_{\pm0.0}$ & $+0.2_{\pm0.3}$ \\
 & Width$\downarrow$ & $96.3_{\pm2.4}$ & $106.9_{\pm2.3}$ & $\mathbf{90.1_{\pm1.7}}$ & $86.9_{\pm1.9}$ & $96.1_{\pm2.1}$ & $103.9_{\pm2.0}$ & $99.9_{\pm2.0}$ & $104.7_{\pm2.3}$ & $97.4_{\pm2.5}$ \\
 & Winkler$\downarrow$ & $174.9_{\pm3.3}$ & $160.1_{\pm3.3}$ & $132.3_{\pm2.5}$ & $165.0_{\pm3.8}$ & $141.1_{\pm2.3}$ & $161.0_{\pm3.3}$ & $148.1_{\pm3.0}$ & $162.4_{\pm3.4}$ & $\mathbf{130.6_{\pm2.7}}$ \\
 & $\Delta$Cov$_{S^+}$(\%) & $-4.7_{\pm0.5}$ & $+0.6_{\pm0.1}$ & $-0.4_{\pm0.3}$ & $-5.3_{\pm0.5}$ & $-4.7_{\pm0.5}$ & $-1.3_{\pm0.1}$ & $+0.1_{\pm0.0}$ & $-0.2_{\pm0.1}$ & $-0.5_{\pm0.3}$ \\
 & Width$_{S^+}\downarrow$ & $98.4_{\pm3.8}$ & $122.3_{\pm3.6}$ & $111.7_{\pm2.7}$ & $91.6_{\pm3.1}$ & $98.6_{\pm3.0}$ & $116.8_{\pm3.2}$ & $111.2_{\pm3.1}$ & $123.6_{\pm3.5}$ & $\mathbf{105.0_{\pm3.2}}$ \\
 & Winkler$_{S^+}\downarrow$ & $220.6_{\pm6.2}$ & $189.4_{\pm6.4}$ & $153.9_{\pm4.1}$ & $197.4_{\pm5.5}$ & $166.2_{\pm4.7}$ & $188.8_{\pm6.5}$ & $171.7_{\pm5.1}$ & $194.4_{\pm6.4}$ & $\mathbf{150.3_{\pm4.2}}$ \\
\bottomrule
\end{tabular}%
}
\vspace{-2mm}
\label{tab:real}
\end{table*}

\subsection{Ablation Study}
\vspace{-1mm}
\begin{figure}[h]
    \centering
    \includegraphics[width=\textwidth]{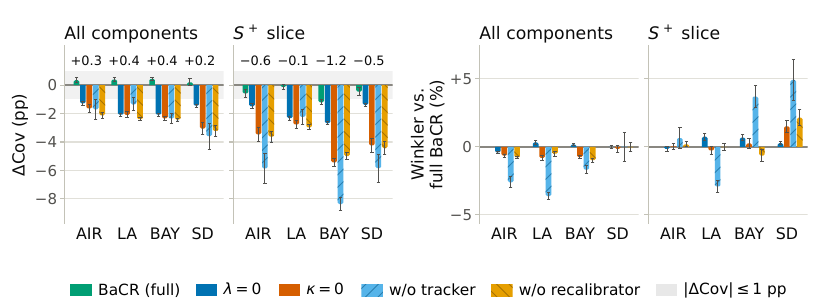}
    \vspace{-6mm}
    \caption{\textcolor{black}{Ablation under causal feedback} (Transformer, 10 seeds). Left: coverage deviation; the shaded band is $|\Delta\mathrm{Cov}|\le1$ pp. Right: Winkler score relative to the full BaCR (positive is worse). Error bars: $\pm1$ std over seeds.}
    \label{fig:ablation_coupling}
\end{figure}

Fig.~\ref{fig:ablation_coupling} compares BaCR with four variants. Two of them remove one module (\emph{w/o tracker} and \emph{w/o recalibrator}). The other two keep both modules but remove the saturation coupling: $\lambda=0$ removes the penalty, while $\kappa=0$ keeps the penalty but anchors the scale at $s=1$, so that it no longer depends on the saturation. \textcolor{black}{First, every variant under-covers on all four datasets, by $1.3$ to $3.6$ pp on all components, while BaCR stays within the band.} Second, the coupling itself is necessary. Compared with $\lambda=0$, BaCR improves coverage by $1.6$--$2.5$ pp on all components and by $0.9$--$2.2$ pp on the $S^+$ slice. Compared with $\kappa=0$, the gains are $1.9$--$3.3$ pp and $2.7$--$4.2$ pp. On the $S^+$ slice, a penalty without saturation dependence ($\kappa=0$) is $0.5$--$2.8$ pp worse than no penalty, \textcolor{black}{so the gain comes from the saturation signal rather than from regularizing the scale}. Third, the cost in efficiency is small. \textcolor{black}{BaCR reaches its coverage with wider intervals, but the Winkler scores of BaCR, $\lambda=0$ and $\kappa=0$ differ by at most $1.5\%$}. The complete numbers on all components and on the $S^{+}$ slice, including the interval widths, are in Tab.~\ref{tab:ablation_coupling} (Appendix~\ref{app:coupling}). The ablation stratified by local tail pressure $\chi$ is in Appendix~\ref{app:chi-strata}. We further examine whether saturation signals reflect the boundary limitation they are designed to identify in Appendix~\ref{App:mechanism-diagnostics}.

\vspace{-2mm}

\section{Conclusion}
\vspace{-1mm}

This work introduced \textbf{BaCR}, an online method that couples component-wise trackers with a unified recalibrator while keeping the pretrained models frozen. An observable saturation statistic converts a tracker's persistent widening against its adjustment limit into targeted expansion of component-specific quantile estimates. Experiments on four real datasets show that BaCR achieves a coverage--efficiency trade-off while substantially reducing undercoverage on large-shift components. 

\subsection*{AI use statement}

In this work, we used generative AI tools solely for language editing and polishing, including improving grammar, clarity, readability, and phrasing. We did not use generative AI tools to generate research ideas, formulate hypotheses, design the methodology, conduct experiments, analyze data, produce results, or draw scientific conclusions. All AI-assisted edits were reviewed by the authors to ensure that they accurately reflected the intended meaning and did not alter the technical content or scientific claims. We take full responsibility for the final content of this work, including all text, claims, and artifacts.

\bibliography{iclr2027_conference}
\bibliographystyle{iclr2027_conference}

\newpage
\appendix

\section{Theoretical Analysis}
\label{app:coverage-analysis}

Fix a component $j$ and suppress the fixed forecast horizon. Let
$0<\alpha\le1/2$ and
\[
\tau_{\mathrm{lo}}=\frac{\alpha}{2},
\qquad
\tau_{\mathrm{hi}}=1-\frac{\alpha}{2}.
\]
We consider $T=KP$ online steps divided into periods $\mathcal T_k=\{t_k+1,\ldots,t_k+P\}$, where $t_k=(k-1)P$, and write $R_{j,t}=Y_{j,t}-\widehat Y_{j,t}$.

Assume
\[
0<q_{\min}<\tau_{\mathrm{lo}}<\frac12
<\tau_{\mathrm{hi}}<q_{\max}<1,
\]
that $p\mapsto\widehat Q^p_{j,t}$ is nondecreasing, and that $s_{j,k}>0$. The tracker states satisfy
\[
\tau_{\mathrm{lo}}+\delta^{\mathrm{lo}}_{j,t}
\in[q_{\min},1/2],
\qquad
\tau_{\mathrm{hi}}+\delta^{\mathrm{hi}}_{j,t}
\in[1/2,q_{\max}].
\]
Hence the adjusted quantile estimates remain nondecreasing and the two interval endpoints remain ordered. The strict lower- and upper-side miscoverage events used below are therefore disjoint and exactly describe miscoverage of the closed prediction interval. All coverage statements are component-wise and averaged over time; they do not imply conditional coverage or simultaneous coverage of the multivariate vector.




\paragraph{Endpoint-wise Tracker Identities.}

We first derive exact identities for the lower- and upper-endpoint tracker updates within a period. During $\mathcal T_k$, the recalibrator parameters $(s_{j,k},b_{j,k})$ remain fixed, while the two tracker states are updated after each observation.

Define the lower- and upper-side miscoverage indicators as
\[
e^{\mathrm{lo}}_{j,t}
=
\mathbf 1\!\left\{
R_{j,t}
<
\widetilde Q^{
\,\tau_{\mathrm{lo}}+\delta^{\mathrm{lo}}_{j,t-1}
}_{j,t}
\right\},
e^{\mathrm{hi}}_{j,t}
=
\mathbf 1\!\left\{
R_{j,t}
>
\widetilde Q^{
\,\tau_{\mathrm{hi}}+\delta^{\mathrm{hi}}_{j,t-1}
}_{j,t}
\right\}.
\]
The clipped tracker updates are
\begin{align}
\delta^{\mathrm{lo}}_{j,t}
&=
\Pi_{I_{\mathrm{lo}}}
\left[
\delta^{\mathrm{lo}}_{j,t-1}
+\eta\left(
\frac{\alpha}{2}-e^{\mathrm{lo}}_{j,t}
\right)
\right],
\nonumber\\
\delta^{\mathrm{hi}}_{j,t}
&=
\Pi_{I_{\mathrm{hi}}}
\left[
\delta^{\mathrm{hi}}_{j,t-1}
+\eta\left(
e^{\mathrm{hi}}_{j,t}-\frac{\alpha}{2}
\right)
\right],
\label{eq:A-endpoint-updates}
\end{align}
where
\[
I_{\mathrm{lo}}
=
\left[
q_{\min}-\tau_{\mathrm{lo}},
\frac12-\tau_{\mathrm{lo}}
\right],
I_{\mathrm{hi}}
=
\left[
\frac12-\tau_{\mathrm{hi}},
q_{\max}-\tau_{\mathrm{hi}}
\right],
\]
and $\Pi_I$ denotes clipping to $I$.

For each endpoint, define the amount removed by clipping as
\begin{align}
\upsilon^{\mathrm{lo}}_{j,t}
&=
\delta^{\mathrm{lo}}_{j,t-1}
+\eta\left(
\frac{\alpha}{2}-e^{\mathrm{lo}}_{j,t}
\right)
-\delta^{\mathrm{lo}}_{j,t},
\nonumber\\
\upsilon^{\mathrm{hi}}_{j,t}
&=
\delta^{\mathrm{hi}}_{j,t-1}
+\eta\left(
e^{\mathrm{hi}}_{j,t}-\frac{\alpha}{2}
\right)
-\delta^{\mathrm{hi}}_{j,t}.
\label{eq:A-clipping-residuals}
\end{align}
For $x\in\mathbb R$, write $(x)_+=\max\{x,0\}$ and $(x)_-=\max\{-x,0\}$. The normalized endpoint-specific clipping masses are
\begin{align}
\pi^{\mathrm{lo},+}_{j,k}
&=
\frac{
\sum_{t\in\mathcal T_k}
(\upsilon^{\mathrm{lo}}_{j,t})_+
}{
\eta P(\alpha/2)
},
&
\pi^{\mathrm{lo},-}_{j,k}
&=
\frac{
\sum_{t\in\mathcal T_k}
(\upsilon^{\mathrm{lo}}_{j,t})_-
}{
\eta P(1-\alpha/2)
},
\nonumber\\
\pi^{\mathrm{hi},+}_{j,k}
&=
\frac{
\sum_{t\in\mathcal T_k}
(\upsilon^{\mathrm{hi}}_{j,t})_+
}{
\eta P(1-\alpha/2)
},
&
\pi^{\mathrm{hi},-}_{j,k}
&=
\frac{
\sum_{t\in\mathcal T_k}
(\upsilon^{\mathrm{hi}}_{j,t})_-
}{
\eta P(\alpha/2)
}.
\label{eq:A-endpoint-clipping}
\end{align}
For the lower endpoint, the positive mass records inward clipping at the median boundary, while the negative mass records outward clipping at $q_{\min}$. For the upper endpoint, the positive mass records outward clipping at $q_{\max}$, while the negative mass records inward clipping at the median boundary.

\begin{lemma}[Endpoint-wise clipped-update identities]
\label{lem:A-tele}
For every realized sequence and every period $\mathcal T_k$,
\begin{align}
\frac1P\sum_{t\in\mathcal T_k}e^{\mathrm{hi}}_{j,t}
&=
\frac{\alpha}{2}
+
\frac{
\delta^{\mathrm{hi}}_{j,t_k+P}
-\delta^{\mathrm{hi}}_{j,t_k}
}{
\eta P
}
+
\left(1-\frac{\alpha}{2}\right)
\pi^{\mathrm{hi},+}_{j,k}
-
\frac{\alpha}{2}
\pi^{\mathrm{hi},-}_{j,k},
\nonumber\\
\frac1P\sum_{t\in\mathcal T_k}e^{\mathrm{lo}}_{j,t}
&=
\frac{\alpha}{2}
-
\frac{
\delta^{\mathrm{lo}}_{j,t_k+P}
-\delta^{\mathrm{lo}}_{j,t_k}
}{
\eta P
}
-
\frac{\alpha}{2}
\pi^{\mathrm{lo},+}_{j,k}
+
\left(1-\frac{\alpha}{2}\right)
\pi^{\mathrm{lo},-}_{j,k}.
\label{eq:A-endpoint-identities}
\end{align}
All four endpoint-specific clipping masses lie in $[0,1]$.
\end{lemma}

\begin{proof}
Equations~\ref{eq:A-endpoint-updates} and
\ref{eq:A-clipping-residuals} imply
\begin{align*}
\delta^{\mathrm{hi}}_{j,t}
-\delta^{\mathrm{hi}}_{j,t-1}
&=
\eta\left(
e^{\mathrm{hi}}_{j,t}-\frac{\alpha}{2}
\right)
-\upsilon^{\mathrm{hi}}_{j,t},
\\
\delta^{\mathrm{lo}}_{j,t}
-\delta^{\mathrm{lo}}_{j,t-1}
&=
\eta\left(
\frac{\alpha}{2}-e^{\mathrm{lo}}_{j,t}
\right)
-\upsilon^{\mathrm{lo}}_{j,t}.
\end{align*}
Summing these identities over $\mathcal T_k$, using $\upsilon=(\upsilon)_+-(\upsilon)_-$, and applying Eq.~\ref{eq:A-endpoint-clipping} gives Eq.~\ref{eq:A-endpoint-identities}.

For the upper endpoint, an outward clip requires $e^{\mathrm{hi}}_{j,t}=1$ and removes at most $\eta(1-\alpha/2)$, while an inward clip requires $e^{\mathrm{hi}}_{j,t}=0$ and removes at most
$\eta\alpha/2$. For the lower endpoint, an inward clip requires $e^{\mathrm{lo}}_{j,t}=0$ and removes at most $\eta\alpha/2$, while an outward clip requires $e^{\mathrm{lo}}_{j,t}=1$ and removes at most $\eta(1-\alpha/2)$. The normalizations in Eq.~\ref{eq:A-endpoint-clipping} therefore place all four clipping masses in $[0,1]$.
\end{proof}

\paragraph{Coverage Decomposition Across Periods.}

For each endpoint $e\in\{\mathrm{lo},\mathrm{hi}\}$, define its
within-period state change as
\[
\Delta^e_{j,k}
=
\delta^e_{j,t_k+P}-\delta^e_{j,t_k},
\]
and define the empirical miscoverage in period $\mathcal T_k$ as
\[
\mathrm{err}_{j,k}
=
\frac1P\sum_{t\in\mathcal T_k}
\mathbf 1\{Y_{j,t}\notin\widehat C_{j,t}\}.
\]
The endpoint-specific clipping masses are grouped according to their
directions:
\[
\pi^{\mathrm{wid}}_{j,k}
=
\pi^{\mathrm{hi},+}_{j,k}
+
\pi^{\mathrm{lo},-}_{j,k},
\qquad
\pi^{\mathrm{nar}}_{j,k}
=
\pi^{\mathrm{hi},-}_{j,k}
+
\pi^{\mathrm{lo},+}_{j,k}.
\]

\begin{proposition}[Period-wise miscoverage decomposition]
\label{prop:A-identity}
For every component $j$ and period $\mathcal T_k$,
\begin{equation}
\mathrm{err}_{j,k}-\alpha
=
\frac{
\Delta^{\mathrm{hi}}_{j,k}
-\Delta^{\mathrm{lo}}_{j,k}
}{
\eta P
}
+
\left(1-\frac{\alpha}{2}\right)
\pi^{\mathrm{wid}}_{j,k}
-
\frac{\alpha}{2}
\pi^{\mathrm{nar}}_{j,k}.
\label{eq:A-period-decomp}
\end{equation}
\end{proposition}

\begin{proof}
Because the adjusted quantile estimates are nondecreasing and the two endpoint levels are separated by the median boundaries,
\[
\mathbf 1\{Y_{j,t}\notin\widehat C_{j,t}\}
=
e^{\mathrm{lo}}_{j,t}
+
e^{\mathrm{hi}}_{j,t}.
\]
Adding the two identities in Lemma~\ref{lem:A-tele}, the two target terms sum to $\alpha$, the tracker-state terms give $(\Delta^{\mathrm{hi}}_{j,k}-\Delta^{\mathrm{lo}}_{j,k})/(\eta P)$, and the endpoint-specific clipping masses combine according to their widening and narrowing directions. This gives Eq.~\ref{eq:A-period-decomp}.
\end{proof}

The decomposition is exact for every realized sequence and does not require exchangeability, stationarity, or accurate quantile estimates. Averaging over the $K$ periods, define
\[
\bar\pi^d_{j,T}
=
\frac1K\sum_{k=1}^{K}\pi^d_{j,k},
\qquad
d\in\{\mathrm{wid},\mathrm{nar}\},
\]
and
\[
\mathcal G_{j,T}
=
\frac1{\eta T}
\sum_{k=1}^{K}
\left(
\Delta^{\mathrm{hi}}_{j,k}
-
\Delta^{\mathrm{lo}}_{j,k}
\right).
\]

\begin{theorem}[
Component-wise coverage decomposition
(restatement of Theorem~\ref{thm:coverage-decomp})
]
\label{thm:A-coverage-decomp}
For every component $j$ and every realized sequence of $T=KP$ online steps,
\begin{equation}
\widehat{\mathrm{Cov}}_{j,T}-(1-\alpha)
=
-\mathcal G_{j,T}
-\left(1-\frac{\alpha}{2}\right)
\bar\pi^{\mathrm{wid}}_{j,T}
+\frac{\alpha}{2}
\bar\pi^{\mathrm{nar}}_{j,T}.
\label{eq:A-coverage-decomp}
\end{equation}
Consequently,
\begin{equation}
\begin{aligned}
-|\mathcal G_{j,T}|
-\left(1-\frac{\alpha}{2}\right)
\bar\pi^{\mathrm{wid}}_{j,T}
&\le
\widehat{\mathrm{Cov}}_{j,T}-(1-\alpha)
\le
|\mathcal G_{j,T}|
+\frac{\alpha}{2}
\bar\pi^{\mathrm{nar}}_{j,T},
\end{aligned}
\label{eq:A-coverage-bounds}
\end{equation}
where
\[
\widehat{\mathrm{Cov}}_{j,T}
=
\frac1T\sum_{t=1}^{T}
\mathbf 1\{Y_{j,t}\in\widehat C_{j,t}\}.
\]
\end{theorem}

\begin{proof}
Averaging Eq.~\ref{eq:A-period-decomp} over the $K$ periods gives
\[
\frac1T\sum_{t=1}^{T}
\mathbf 1\{Y_{j,t}\notin\widehat C_{j,t}\}
-\alpha
=
\mathcal G_{j,T}
+
\left(1-\frac{\alpha}{2}\right)
\bar\pi^{\mathrm{wid}}_{j,T}
-
\frac{\alpha}{2}
\bar\pi^{\mathrm{nar}}_{j,T}.
\]
Taking the complement gives Eq.~\ref{eq:A-coverage-decomp}. Since the two clipping masses are nonnegative and
\[
-|\mathcal G_{j,T}|
\le
\mathcal G_{j,T}
\le
|\mathcal G_{j,T}|,
\]
dropping the favorable clipping term on each side gives Eq.~\ref{eq:A-coverage-bounds}.
\end{proof}

We next express $\mathcal G_{j,T}$ in terms of the tracker states at the period boundaries. Define
\[
\delta^{e,\mathrm{start}}_{j,k}
=
\delta^e_{j,t_k},
\qquad
\delta^{e,\mathrm{end}}_{j,k}
=
\delta^e_{j,t_k+P},
\]
and let
\[
J^e_{j,k}
=
\delta^{e,\mathrm{start}}_{j,k+1}
-
\delta^{e,\mathrm{end}}_{j,k}
\]
be the state change between periods $k$ and $k+1$. Telescoping the within-period state changes gives
\begin{equation}
\begin{aligned}
\eta T\,\mathcal G_{j,T}
={}&
\left(
\delta^{\mathrm{hi},\mathrm{end}}_{j,K}
-\delta^{\mathrm{hi},\mathrm{start}}_{j,1}
\right)-
\left(
\delta^{\mathrm{lo},\mathrm{end}}_{j,K}
-\delta^{\mathrm{lo},\mathrm{start}}_{j,1}
\right)-
\sum_{k=1}^{K-1}
\left(
J^{\mathrm{hi}}_{j,k}
-
J^{\mathrm{lo}}_{j,k}
\right).
\end{aligned}
\label{eq:A-reset-identity}
\end{equation}

Let $|I_e|=\operatorname{diam}(I_e)$ and define
\[
\mathcal D_{j,T}
=
\frac1K\sum_{k=1}^{K}
\left(
|\Delta^{\mathrm{lo}}_{j,k}|
+
|\Delta^{\mathrm{hi}}_{j,k}|
\right).
\]
Then
\begin{equation}
|\mathcal G_{j,T}|
\le
\min\left\{
\frac{\mathcal D_{j,T}}{\eta P},
\,
\frac{
|I_{\mathrm{hi}}|
+
|I_{\mathrm{lo}}|
+
\sum_{k=1}^{K-1}
\left(
|J^{\mathrm{hi}}_{j,k}|
+
|J^{\mathrm{lo}}_{j,k}|
\right)
}{
\eta T
}
\right\}.
\label{eq:A-G-bound}
\end{equation}

With continuous state carry-over, $J^e_{j,k}=0$, so $|\mathcal G_{j,T}|=O((\eta T)^{-1})$. Under reset and replay, $\mathcal G_{j,T}$ still vanishes when $\eta T\to\infty$ and the cumulative period-boundary state changes are $o(\eta T)$. Fixed-frequency resets alone do not guarantee this condition. This completes the pathwise analysis of the coverage decomposition. Equation~\ref{eq:A-G-bound} characterizes when the tracker-state term is small. The remaining question is when the widening and narrowing clipping terms become small. We first study this question under accurate quantile estimates and then extend the analysis to misspecified estimates.

\paragraph{Accurate Quantile Estimates.}

For the stochastic results below, let $\mathcal H_t$ denote the information available before $Y_{j,t}$ is revealed. We assume that the adjusted quantile estimates and the pre-update tracker states used at time $t$ are $\mathcal H_t$-measurable. Define the conditional expected tracker updates as
\begin{align}
g^{\mathrm{hi}}_{j,t}(\delta)
&=
\Pr\!\left(
R_{j,t}>
\widetilde Q^{\,\tau_{\mathrm{hi}}+\delta}_{j,t}
\mid\mathcal H_t
\right)
-\frac{\alpha}{2},
\nonumber\\
g^{\mathrm{lo}}_{j,t}(\delta)
&=
\frac{\alpha}{2}
-
\Pr\!\left(
R_{j,t}<
\widetilde Q^{\,\tau_{\mathrm{lo}}+\delta}_{j,t}
\mid\mathcal H_t
\right).
\label{eq:A-expected-updates}
\end{align}

Suppose the conditional residual distribution given $\mathcal H_t$ is continuous and the adjusted quantile estimates equal the true conditional residual quantiles over the feasible levels:
\[
\widetilde Q^p_{j,t}
=
Q_{R_{j,t}\mid\mathcal H_t}(p),
\qquad
p\in[q_{\min},q_{\max}].
\]
Then, for every feasible adjustment $\delta$,
\[
g^{\mathrm{hi}}_{j,t}(\delta)
=
g^{\mathrm{lo}}_{j,t}(\delta)
=
-\delta.
\]
Thus, $\delta=0$ is a common interior restoring point for the expected updates at every step. Conditional on the deployed tracker states,
\[
\Pr\!\left(
Y_{j,t}\in\widehat C_{j,t}
\mid\mathcal H_t
\right)
=
1-\alpha
+\delta^{\mathrm{hi}}_{j,t-1}
-\delta^{\mathrm{lo}}_{j,t-1}.
\]
Therefore, the interval is conditionally calibrated when both tracker states are zero. Accurate quantile estimates do not make an interval with arbitrary nonzero tracker states conditionally calibrated, nor do they prevent random updates from reaching a boundary.

Define the minimum distance from the zero state to a tracker boundary as
\[
m_0
=
\min\left\{
\tau_{\mathrm{lo}}-q_{\min},
\frac12-\tau_{\mathrm{lo}},
q_{\max}-\tau_{\mathrm{hi}},
\tau_{\mathrm{hi}}-\frac12
\right\}
>0,
\]
and let
\[
D_I
=
\max\{|I_{\mathrm{lo}}|,|I_{\mathrm{hi}}|\}.
\]

\begin{lemma}[Clipping under accurate quantile estimates]
\label{lem:A-accurate-clip}
Suppose the accurate-quantile condition above holds. If
\[
2\eta\le1,
\qquad
\eta\left(1-\frac{\alpha}{2}\right)\le\frac{m_0}{2},
\]
then, for every period $k$ and $d\in\{\mathrm{wid},\mathrm{nar}\}$,
\begin{equation}
\mathbb E\!\left[\pi^d_{j,k}\right]
\le
\frac{8}{m_0^2}
\left(
\frac{D_I^2}{2\eta P}
+\frac{\eta}{2}
\right).
\label{eq:A-accurate-clip}
\end{equation}
The same bound holds for
$\mathbb E[\bar\pi^d_{j,T}]$.
\end{lemma}

\begin{proof}
For an endpoint $e\in\{\mathrm{lo},\mathrm{hi}\}$, let
\[
V^e_t
=
\mathbb E\!\left[
\left(\delta^e_{j,t}\right)^2
\right].
\]
The clipping operation is non-expansive, and $g^e_{j,t}(\delta)=-\delta$, so
\[
V^e_t
\le
(1-2\eta)V^e_{t-1}
+\eta^2.
\]
Summing this recursion over a period and using $V^e_{t_k}\le D_I^2$ gives
\[
\frac1P\sum_{t\in\mathcal T_k}V^e_{t-1}
\le
\frac{D_I^2}{2\eta P}
+\frac{\eta}{2}.
\]

A clipped update requires the pre-update state to lie within $\eta(1-\alpha/2)$ of a boundary. Under the stated step-size condition, the state must therefore be at least $m_0/2$ away from the restoring point. Markov's inequality gives
\[
\Pr(\text{endpoint $e$ is clipped at time $t$})
\le
\frac{4V^e_{t-1}}{m_0^2}.
\]
Each normalized clip contributes at most $1/P$ to its directional clipping mass. Summing over the two endpoints and the period gives Eq.~\ref{eq:A-accurate-clip}. Averaging the period-wise bound over $k=1,\ldots,K$ gives the result for $\bar\pi^d_{j,T}$.
\end{proof}

\begin{remark}[Long-run component-wise coverage]
\label{rem:A-longrun}
Theorem~\ref{thm:A-coverage-decomp} first gives the model-free implication
\[
\mathcal G_{j,T}\to0,\ \ 
\bar\pi^{\mathrm{wid}}_{j,T}\to0,
\ \ 
\bar\pi^{\mathrm{nar}}_{j,T}\to0
\quad\Longrightarrow\quad
\widehat{\mathrm{Cov}}_{j,T}\to1-\alpha.
\]

Under accurate quantile estimates, the clipping conditions need not be assumed separately. Consider a sequence of designs in which $\eta$ is constant within each design. Combining Lemma~\ref{lem:A-accurate-clip} with
\[
|\mathcal G_{j,T}|
\le
\frac{|I_{\mathrm{hi}}|+|I_{\mathrm{lo}}|}
{\eta P}
\]
gives
\begin{align}
\mathbb E\!\left|
\widehat{\mathrm{Cov}}_{j,T}-(1-\alpha)
\right|
\le{}&
\frac{|I_{\mathrm{hi}}|+|I_{\mathrm{lo}}|}
{\eta P}
\nonumber+
\frac{8}{m_0^2}
\left(
\frac{D_I^2}{2\eta P}
+\frac{\eta}{2}
\right).
\label{eq:A-accurate-coverage}
\end{align}
Hence,
\[
\eta\to0,
\qquad
\eta P\to\infty
\]
imply convergence to component-wise nominal coverage in $L^1$. For example, $\eta=P^{-1/2}$ satisfies both conditions. Increasing $P$ with fixed $\eta$ removes the $1/(\eta P)$ terms but leaves the $O(\eta)$ fluctuation term.

\end{remark}

\paragraph{Misspecified Quantile Estimates.}

Exact conditional quantile accuracy is sufficient but not necessary. We now give conditions under which the tracker can compensate for misspecified quantile estimates.

For each endpoint $e\in\{\mathrm{lo},\mathrm{hi}\}$, define the period-average conditional expected update as
\[
g^e_{j,k}(\delta)
=
\frac1P
\sum_{t\in\mathcal T_k}
g^e_{j,t}(\delta).
\]
For $k\ge2$, replay the observations from $\mathcal T_{k-1}$ using the recalibrator parameters $(s_{j,k},b_{j,k})$ deployed in period $k$, and denote the resulting empirical signed update by $\widehat g^e_{\mathcal T_{k-1}}(\delta)$.

\begin{assumption}[Within-period tracker stability]
\label{ass:stability}
There exist constants $c,m>0$ such that, for every period $k$ and endpoint $e\in\{\mathrm{lo},\mathrm{hi}\}$, the following conditions hold.

\emph{(i) Common restoring point.}
There is an $\mathcal H_{t_k}$-measurable point $\delta^{e,\star}_{j,k}\in I_e$ satisfying
\[
\operatorname{dist}
\left(
\delta^{e,\star}_{j,k},
\partial I_e
\right)
\ge m
\]
and
\begin{equation}
\left(
\delta-\delta^{e,\star}_{j,k}
\right)
g^e_{j,t}(\delta)
\le
-c
\left(
\delta-\delta^{e,\star}_{j,k}
\right)^2
\label{eq:A-restoring}
\end{equation}
for every $t\in\mathcal T_k$ and $\delta\in I_e$.

\emph{(ii) Approximation across periods.} For $k\ge2$, there is a point $\delta^{e,\star}_{\mathcal T_{k-1}}\in I_e$ satisfying
\[
\left|
\widehat g^e_{\mathcal T_{k-1}}
\left(
\delta^{e,\star}_{\mathcal T_{k-1}}
\right)
\right|
\le
\varepsilon^{\mathrm{emp}}_{e,k}.
\]
The discrepancy between the replayed and current expected updates is
\[
\Delta_{P,k}
=
\max_{e\in\{\mathrm{lo},\mathrm{hi}\}}
\sup_{\delta\in I_e}
\left|
\widehat g^e_{\mathcal T_{k-1}}(\delta)
-
g^e_{j,k}(\delta)
\right|.
\]

\emph{(iii) Replay error.} After reset and replay, the period-start tracker state satisfies
\[
\varepsilon^{\mathrm{rep}}_{e,k}
=
\mathbb E\left|
\delta^{e,\star}_{\mathcal T_{k-1}}
-
\delta^{e,\mathrm{start}}_{j,k}
\right|.
\]
For the first period, define
\[
\varepsilon^{\mathrm{init}}_e
=
\mathbb E\left|
\delta^{e,\star}_{j,1}
-
\delta^{e,\mathrm{start}}_{j,1}
\right|
\le |I_e|.
\]
No vanishing rate is imposed on
$\Delta_{P,k}$,
$\varepsilon^{\mathrm{emp}}_{e,k}$, or
$\varepsilon^{\mathrm{rep}}_{e,k}$.
\end{assumption}

Condition~(i) requires the same restoring point at every step within a period and is therefore stronger than requiring a zero only for the period-average expected update. Under accurate quantile estimates, it holds with $\delta^{e,\star}_{j,k}=0$, $c=1$, and $m=m_0$. The tolerance $\varepsilon^{\mathrm{emp}}_{e,k}$ is included because $\widehat g^e_{\mathcal T_{k-1}}$ is a step function and need not have an exact zero.

For later use, define the distances between the period-boundary states and the restoring point:
\[
E^{e,\mathrm{start}}_{j,k}
=
\left|
\delta^{e,\mathrm{start}}_{j,k}
-
\delta^{e,\star}_{j,k}
\right|,
\qquad
E^{e,\mathrm{end}}_{j,k}
=
\left|
\delta^{e,\mathrm{end}}_{j,k}
-
\delta^{e,\star}_{j,k}
\right|.
\]
They satisfy
\[
|\Delta^e_{j,k}|
\le
E^{e,\mathrm{start}}_{j,k}
+
E^{e,\mathrm{end}}_{j,k}.
\]

\begin{lemma}[One-step contraction of the clipped tracker]
\label{lem:A-sa}
Suppose Assumption~\ref{ass:stability}(i) holds and $2c\eta\le1$. For $t\in\mathcal T_k$, let
\[
V^e_t
=
\mathbb E\left[
\left(
\delta^e_{j,t}
-
\delta^{e,\star}_{j,k}
\right)^2
\right].
\]
Then
\begin{equation}
V^e_t
\le
(1-2c\eta)V^e_{t-1}
+\eta^2,
\label{eq:A-contraction}
\end{equation}
and consequently
\[
V^e_t
\le
(1-2c\eta)^{t-t_k}V^e_{t_k}
+\frac{\eta}{2c}.
\]
\end{lemma}

\begin{proof}
For the two endpoints, define the signed feedback
\[
Z^{\mathrm{lo}}_{j,t}
=
\frac{\alpha}{2}-e^{\mathrm{lo}}_{j,t},
\qquad
Z^{\mathrm{hi}}_{j,t}
=
e^{\mathrm{hi}}_{j,t}-\frac{\alpha}{2}.
\]
Then
\[
\mathbb E\left[
Z^e_{j,t}\mid\mathcal H_t
\right]
=
g^e_{j,t}
\left(
\delta^e_{j,t-1}
\right),
\qquad
|Z^e_{j,t}|\le1.
\]
Because clipping is non-expansive and $\delta^{e,\star}_{j,k}\in I_e$,
\begin{align*}
\mathbb E\left[
\left(
\delta^e_{j,t}
-
\delta^{e,\star}_{j,k}
\right)^2
\mid\mathcal H_t
\right]
\le{}
\left(
\delta^e_{j,t-1}
-
\delta^{e,\star}_{j,k}
\right)^2+
2\eta
\left(
\delta^e_{j,t-1}
-
\delta^{e,\star}_{j,k}
\right)
g^e_{j,t}
\left(
\delta^e_{j,t-1}
\right)
+\eta^2.
\end{align*}
Applying Eq.~\ref{eq:A-restoring} and taking expectations gives Eq.~\ref{eq:A-contraction}. Unrolling the recursion gives the second bound.
\end{proof}

Lemma~\ref{lem:A-sa} gives
\begin{align}
\mathbb E\left[
E^{e,\mathrm{end}}_{j,k}
\right]
&\le
\sqrt{V^e_{t_k+P}}
\nonumber\le
(1-c\eta)^P
\left(
\mathbb E\left[
\left|
\delta^{e,\mathrm{start}}_{j,k}
-
\delta^{e,\star}_{j,k}
\right|^2
\right]
\right)^{1/2}
+
\sqrt{\frac{\eta}{2c}}.
\label{eq:A-end-distance}
\end{align}

For $k\ge2$, Eq.~\ref{eq:A-restoring} and Assumption~\ref{ass:stability}(ii) imply
\[
\left|
\delta^{e,\star}_{j,k}
-
\delta^{e,\star}_{\mathcal T_{k-1}}
\right|
\le
\frac{
\Delta_{P,k}
+
\varepsilon^{\mathrm{emp}}_{e,k}
}{c}.
\]
Combining this inequality with the replay error gives
\[
\mathbb E\left[
E^{e,\mathrm{start}}_{j,k}
\right]
\le
\frac{
\mathbb E[\Delta_{P,k}]
+
\mathbb E[\varepsilon^{\mathrm{emp}}_{e,k}]
}{c}
+
\varepsilon^{\mathrm{rep}}_{e,k}.
\]

Therefore, for $k\ge2$,
\begin{equation}
\begin{aligned}
\mathbb E\left[
|\Delta^e_{j,k}|
\right]
\le{}&
(1-c\eta)^P|I_e|
+
\sqrt{\frac{\eta}{2c}}
\\
&+
\frac{
\mathbb E[\Delta_{P,k}]
+
\mathbb E[\varepsilon^{\mathrm{emp}}_{e,k}]
}{c}
+
\varepsilon^{\mathrm{rep}}_{e,k}.
\end{aligned}
\label{eq:A-transient}
\end{equation}
For the first period,
\begin{equation}
\mathbb E\left[
|\Delta^e_{j,1}|
\right]
\le
(1-c\eta)^P|I_e|
+
\sqrt{\frac{\eta}{2c}}
+
\varepsilon^{\mathrm{init}}_e.
\label{eq:A-initial-transient}
\end{equation}

These bounds retain the approximation and replay errors explicitly. Even with an accurate period start, a constant tracker learning rate leaves an $O(\sqrt{\eta})$ fluctuation term.

\paragraph{Saturation and Boundary Clipping.}

We first connect the observable saturation statistic to the boundary clipping terms in Theorem~\ref{thm:A-coverage-decomp}. Recall that $\mathrm{sat}_{j,k}$ measures the use of the available outward adjustment range during period $k$. For notational clarity, write
\[
\mathrm{sat}^{\mathrm{wid}}_{j,k}
:=
\mathrm{sat}_{j,k}.
\]
For the inward direction, define the auxiliary quantity
\begin{equation}
\mathrm{sat}^{\mathrm{nar}}_{j,k}
=
\frac{1}{P}
\sum_{t\in\mathcal T_k}
\max\left\{
\frac{(\delta^{\mathrm{lo}}_{j,t})_+}
     {1/2-\tau_{\mathrm{lo}}},
\frac{(-\delta^{\mathrm{hi}}_{j,t})_+}
     {\tau_{\mathrm{hi}}-1/2}
\right\}.
\label{eq:A-narrowing-saturation}
\end{equation}
Their averages over the evaluation horizon are
\[
\overline{\mathrm{sat}}^{\,d}_{j,T}
=
\frac{1}{K}\sum_{k=1}^K
\mathrm{sat}^{d}_{j,k},
\qquad
d\in\{\mathrm{wid},\mathrm{nar}\}.
\]
We abbreviate
$\overline{\mathrm{sat}}_{j,T}
:=
\overline{\mathrm{sat}}^{\,\mathrm{wid}}_{j,T}$.
The narrowing quantity is introduced only for the theoretical upper coverage bound; BaCR does not use it as a recalibration signal.

\begin{lemma}[Saturation bounds boundary clipping]
\label{lem:A-satclip}
For every component $j$ and period $k$,
\[
\pi^{\mathrm{wid}}_{j,k}
\le
\mathrm{sat}^{\mathrm{wid}}_{j,k},
\qquad
\pi^{\mathrm{nar}}_{j,k}
\le
2\,\mathrm{sat}^{\mathrm{nar}}_{j,k}.
\]
Consequently,
\[
\bar\pi^{\mathrm{wid}}_{j,T}
\le
\overline{\mathrm{sat}}_{j,T},
\qquad
\bar\pi^{\mathrm{nar}}_{j,T}
\le
2\,\overline{\mathrm{sat}}^{\,\mathrm{nar}}_{j,T}.
\]
\end{lemma}

\begin{proof}
Whenever an endpoint update is clipped in a given direction, the post-update state lies on the corresponding boundary, so the associated normalized displacement equals one. Widening clips at the two endpoints cannot occur simultaneously, which gives the first inequality. Narrowing clips may occur at both endpoints at the same time, producing the factor two in the second inequality. Averaging over periods gives the remaining statements.
\end{proof}

Lemma~\ref{lem:A-satclip} shows that the saturation statistic directly upper-bounds the widening clipping term responsible for undercoverage in Theorem~\ref{thm:A-coverage-decomp}. In particular,
\[
\widehat{\mathrm{Cov}}_{j,T}
\ge
1-\alpha
-
|\mathcal G_{j,T}|
-
\left(1-\frac{\alpha}{2}\right)
\overline{\mathrm{sat}}_{j,T}.
\]
Thus, once the tracker-state term is small, low widening saturation implies a small component-wise coverage deficit.

We next give the conditional finite-time specialization used in the second case of Remark~\ref{rem:coverage-cases}. For each endpoint $e\in \{\mathrm{lo},\mathrm{hi}\}$, define
\begin{align*}
\bar\Delta_K
&=
\frac{1}{K}
\sum_{k=2}^K
\mathbb E[\Delta_{P,k}],\\
\bar\varepsilon^{\mathrm{emp}}_{e,K}
&=
\frac{1}{K}
\sum_{k=2}^K
\mathbb E\left[
\varepsilon^{\mathrm{emp}}_{e,k}
\right],\\
\bar\varepsilon^{\mathrm{rep}}_{e,K}
&=
\frac{1}{K}
\sum_{k=2}^K
\varepsilon^{\mathrm{rep}}_{e,k}.
\end{align*}
Under Assumption~\ref{ass:stability}, define
\begin{align}
r_K(\eta,P)
=
\sum_{e\in\{\mathrm{lo},\mathrm{hi}\}}
\Bigg[
&
\frac{(1-c\eta)^P |I_e|}{\eta P}
+
\frac{1}{\sqrt{2c\eta}\,P}
\nonumber
+
\frac{
\bar\Delta_K
+
\bar\varepsilon^{\mathrm{emp}}_{e,K}
}{
c\eta P
}
+
\frac{
\bar\varepsilon^{\mathrm{rep}}_{e,K}
}{
\eta P
}
+
\frac{
\varepsilon^{\mathrm{init}}_e
}{
\eta T
}
\Bigg].
\label{eq:A-drift-rate}
\end{align}

\begin{proposition}[Finite-time tracker-state bound]
\label{prop:A-drift-rate}
Under Assumption~\ref{ass:stability},
\[
\mathbb E\!\left[
|\mathcal G_{j,T}|
\right]
\le
r_K(\eta,P).
\]
\end{proposition}

\begin{proof}
The first inequality in Eq.~\ref{eq:A-G-bound} gives
\[
\mathbb E\left[
|\mathcal G_{j,T}|
\right]
\le
\frac{1}{\eta PK}
\sum_{e\in\{\mathrm{lo},\mathrm{hi}\}}
\sum_{k=1}^K
\mathbb E\left[
|\Delta^e_{j,k}|
\right].
\]
Apply Eq.~\ref{eq:A-initial-transient} to the first period and
Eq.~\ref{eq:A-transient} to periods $k=2,\ldots,K$. Summing the
resulting bounds and using the definitions of
$\bar\Delta_K$,
$\bar\varepsilon^{\mathrm{emp}}_{e,K}$, and
$\bar\varepsilon^{\mathrm{rep}}_{e,K}$
gives $r_K(\eta,P)$.
\end{proof}

The same interior margin also limits how often projection can alter an endpoint update.

\begin{lemma}[Boundary-clipping bound under interior stability]
\label{lem:A-interior-clip}
Suppose Assumption~\ref{ass:stability} holds. If
\[
2\eta\left(1-\frac{\alpha}{2}\right)
\le m,
\]
then, for every period $k$ and every clipping direction $d$,
\begin{equation}
\mathbb E[\pi^d_{j,k}]
\le
\frac{8}{m^2}
\left(
\frac{D_I^2}{2c\eta P}
+
\frac{\eta}{2c}
\right),
\label{eq:A-interior-clip}
\end{equation}
where
\[
D_I
=
\max_{e\in\{\mathrm{lo},\mathrm{hi}\}} |I_e|,
\]
\end{lemma}

\begin{proof}
A clipped update requires the pre-update state to lie within one update step of the corresponding boundary. Under the stated margin condition, this implies that the state is at least $m/2$ from the restoring point. Markov's inequality, followed by the within-period contraction bound, then yields Eq.~\ref{eq:A-interior-clip}.
\end{proof}

\begin{remark}[Conditional finite-time specialization]
\label{rem:A-conditional-rate}
Combining Theorem~\ref{thm:A-coverage-decomp}, Proposition~\ref{prop:A-drift-rate}, and Lemma~\ref{lem:A-interior-clip} gives
\[
\mathbb E\!\left[
\left|
\widehat{\mathrm{Cov}}_{j,T}-(1-\alpha)
\right|
\right]
\le
r_K(\eta,P)
+
\frac{8}{m^2}
\left(
\frac{D_I^2}{2c\eta P}
+
\frac{\eta}{2c}
\right).
\]
Hence the expected component-wise coverage error vanishes when the right-hand side tends to zero. For example, the stochastic terms vanish under $\eta\to0$ and $\eta P\to\infty$, while the averaged approximation, replay, and initialization errors must vanish at the corresponding rates.
\end{remark}

The margin and step-size conditions above are additional requirements for this conditional finite-time specialization. They are not required for the exact pathwise decomposition in Theorem~\ref{thm:A-coverage-decomp} or the saturation bounds in Lemma~\ref{lem:A-satclip}, and they are not used to justify the fixed experimental hyperparameters.

\subsection{Conditional Role of the Unified Recalibrator.}

The preceding results show that widening clipping is the boundary term
that lowers the component-wise coverage bound, while
Lemma~\ref{lem:A-satclip} shows that the observable saturation statistic
upper-bounds this term. BaCR passes the saturation signal to the unified
recalibrator through Eq.~\ref{eqa:recalibration_objective}. The
following result gives a conditional interpretation of how the
resulting scale expansion can make an interior restoring point
attainable after one recalibration step.

\begin{lemma}[Conditional reachability of an interior restoring point]
\label{lem:A-recalibrator}
Fix component $j$ and period $k{+}1$, and abbreviate the returned bias
$b_{j,k+1}$ by $b$. For $s>0$, define
\[
\widetilde Q^p_{j,t}(s,b)
=
\widehat Q^{1/2}_{j,t}
+
s\left(
\widehat Q^p_{j,t}
-
\widehat Q^{1/2}_{j,t}
\right)
+
b.
\]
Suppose the pretrained quantile estimates are nondecreasing in $p$ and,
almost surely, the period-average conditional exceedance probability is
continuous in the effective level. Assume that
\begin{equation}
\frac1P
\sum_{t\in\mathcal T_{k+1}}
\Pr\!\left(
R_{j,t}
>
\widetilde Q^{1/2}_{j,t}(s,b)
\mid
\mathcal H_t
\right)
>
\frac{\alpha}{2}.
\label{eq:A-inner-sign}
\end{equation}
The left-hand side is independent of $s$. For
$\varepsilon_0\in(0,\alpha/2)$, define the ex-post required scale by
\begin{equation}
\begin{aligned}
s^{\mathrm{req}}_{j,k+1}(b)
=
\inf\Bigg\{
s>0:\;&
\frac1P
\sum_{t\in\mathcal T_{k+1}}
\Pr\!\left(
R_{j,t}
>
\widetilde Q^{q_{\max}}_{j,t}(s,b)
\mid
\mathcal H_t
\right)
\le
\frac{\alpha}{2}
-
\varepsilon_0
\Bigg\}.
\end{aligned}
\label{eq:A-required-scale}
\end{equation}
Suppose this value is finite and the defining inequality holds at
$s=s^{\mathrm{req}}_{j,k+1}(b)$. If the recalibrator returns
\[
s_{j,k+1}
\ge
s^{\mathrm{req}}_{j,k+1}(b),
\]
then, with $g^{\mathrm{hi}}_{j,k+1}$ evaluated using the returned
parameters,
\[
g^{\mathrm{hi}}_{j,k+1}
\left(
\frac12-\tau_{\mathrm{hi}}
\right)
>
0,
\qquad
g^{\mathrm{hi}}_{j,k+1}
\left(
q_{\max}-\tau_{\mathrm{hi}}
\right)
\le
-\varepsilon_0.
\]
Consequently, there exists
\[
\delta^{\mathrm{hi},\star}_{j,k+1}
\in
\left(
\frac12-\tau_{\mathrm{hi}},
q_{\max}-\tau_{\mathrm{hi}}
\right)
\]
such that
\[
g^{\mathrm{hi}}_{j,k+1}
\left(
\delta^{\mathrm{hi},\star}_{j,k+1}
\right)
=
0.
\]

Moreover, let $x=\log s$ and suppose the pinball term in
Eq.~\ref{eqa:recalibration_objective}, viewed as a function of $x$ at
the returned bias, has subgradients bounded in magnitude by
$G_{\mathrm{pin}}$. At any minimizer,
\begin{equation}
\left|
\log s_{j,k+1}
-
\kappa\,\mathrm{sat}_{j,k}
\right|
\le
\frac{G_{\mathrm{pin}}}{2\lambda}.
\label{eq:A-scale-deviation}
\end{equation}
Therefore, the sufficient condition
\[
\kappa\,\mathrm{sat}_{j,k}
-
\frac{G_{\mathrm{pin}}}{2\lambda}
\ge
\log s^{\mathrm{req}}_{j,k+1}(b)
\]
ensures that the returned scale reaches the required value. The lower
endpoint follows under analogous conditions.
\end{lemma}

\begin{proof}
Because $\widehat Q^{q_{\max}}_{j,t}-\widehat Q^{1/2}_{j,t}\ge0,$ the adjusted estimate at $q_{\max}$ is nondecreasing in $s$, and its
conditional exceedance probability is therefore nonincreasing. The
required-scale condition gives a nonpositive expected update at the
outer boundary, whereas Eq.~\ref{eq:A-inner-sign} gives a positive
expected update at the inner boundary. Continuity and the intermediate
value theorem then give an interior zero.

For the optimization statement, first-order subgradient optimality in
$x=\log s$ gives
\[
0
\in
\partial_x
\overline{\mathcal L}^{\mathrm{pin}}_{j,k}(e^x,b)
+
2\lambda
\left(
x-\kappa\,\mathrm{sat}_{j,k}
\right).
\]
The assumed subgradient bound yields
Eq.~\ref{eq:A-scale-deviation}.
\end{proof}

Lemma~\ref{lem:A-recalibrator} is a conditional single-refit result.
The quantity $s^{\mathrm{req}}_{j,k+1}(b)$ depends on the next-period
conditional distribution and is not available when the recalibrator is
fitted. The lemma also establishes only a zero of the period-average
expected update. It does not imply the common restoring point,
quantitative restoring condition, or positive margin required by
Assumption~\ref{ass:stability}(i), and it does not establish convergence
of the complete tracker--recalibrator procedure. Its role is to explain
why saturation-dependent scale expansion is directed at the boundary
limitation identified by Theorem~\ref{thm:A-coverage-decomp}; its
realized effect is examined in the mechanism diagnostics.

\paragraph{Conditional distribution-shift interpretation.}
Because the threshold varies with time and covariates, total variation must compare conditional residual laws rather than residual marginals alone. Let $P^0_{j,t}(\cdot\mid\mathcal H_t)$ be a reference law and $P_{j,t}(\cdot\mid\mathcal H_t)$ the test law. Suppose, almost surely,
\[
d_{\rm TV}\!\left(
P_{j,t}(\cdot\mid\mathcal H_t),
P^0_{j,t}(\cdot\mid\mathcal H_t)\right)\le\rho_{j,t},
\]
and the predictable outer threshold is reference-calibrated:
\[
P^0_{j,t}\!\left(
R_{j,t}>\widetilde Q^{q_{\max}}_{j,t}\mid\mathcal H_t
\right)\le1-q_{\max}.
\]
With $\bar\rho_{j,k}=P^{-1}\sum_{t\in\mathcal T_k}\rho_{j,t}$, averaging the event-wise TV inequality gives

\begin{align*}
    \left[
\frac1P\sum_{t\in\mathcal T_k}
P_{j,t}\!\left(
R_{j,t}>\widetilde Q^{q_{\max}}_{j,t}\mid\mathcal H_t
\right)-\frac\alpha2
\right]_+
\le
\left[\bar\rho_{j,k}-(q_{\max}-\tau_{\mathrm{hi}})\right]_+ .
\end{align*}

The lower-tail statement is analogous.

\begin{remark}[Shift regime for the two clipping floors]\label{rem:A-shift}
If both reference outer quantiles are conditionally calibrated and $\bar\rho_{j,k}\le\delta_{\max}-\varepsilon_0$, the period-average outer tail maps have the required outer-wall signs. Establishing value-space reach additionally requires the corresponding opposite signs at the inner walls and continuity of the update maps. These conditions do not imply the common-root or restoring-slope condition used in the stochastic bound. Conversely, observed clipping does not identify or lower-bound total variation: initialization, replay, finite-step noise, and quantile sensitivity can also produce clips. Total variation alone does not determine the value-space scale required by the affine head without additional density or quantile-sensitivity assumptions.
\end{remark}

\subsection{\textcolor{black}{A Concrete Shift Class: Location--Scale Shifts}}
\label{app:location-scale}

The results above are conditional: Theorem~\ref{thm:A-coverage-decomp} is an exact decomposition, but it does not ensure that its three terms are small, and Assumption~\ref{ass:stability} is stated in terms of the tracker updates rather than in terms of the data. This subsection gives a concrete class of distribution shifts under which the required interior restoring points exist and the coverage error vanishes. As in the rest of this appendix, we fix a component $j$ and one forecast horizon. The stochastic convergence results in this subsection concern the immediate-feedback recursion, as in one-step forecasting, in which the feedback processed at step $t$ is produced by the tracker state $\delta^{e}_{j,t-1}$. The delayed feedback used in the multi-step experiments is not covered by these contraction arguments.

For each period $k$, let $\mathcal F_k=\mathcal H_{t_k+1}$ denote the information available at the start of period $k$, after the feedback of period $k-1$ has been processed. The recalibrator parameters $(s_{j,k},b_{j,k})$ and the tracker states at the start of the period, after reset and replay, are $\mathcal F_k$-measurable, and $\mathcal F_k\subseteq\mathcal H_t$ for every $t\in\mathcal T_k$.

\begin{assumption}[Location--scale shifts]
\label{ass:ls}
Let $F$ be a distribution function that is symmetric around zero and has a continuous, bounded and strictly positive density $f$ with a finite first moment. Write $f_{\max}=\sup_x f(x)$, $z_p=F^{-1}(p)$, $z_\alpha=z_{\tau_{\mathrm{hi}}}$ and $z_{\max}=z_{q_{\max}}$, and assume that the quantile grid is symmetric, so that $q_{\min}=1-q_{\max}$.

\emph{(i) Pretrained quantiles.} There is an $\mathcal H_t$-measurable width $\hat\sigma_{j,t}\in[\sigma_-,\sigma_+]$ with $0<\sigma_-\le\sigma_+<\infty$ such that
\[
\widehat Q^{p}_{j,t}
=
\widehat Q^{1/2}_{j,t}
+\hat\sigma_{j,t}\,z_p,
\qquad
p\in[q_{\min},q_{\max}].
\]

\emph{(ii) Residuals.} There are deterministic sequences $\nu_{j,t}\in\mathbb R$ and $\rho_{j,t}\in[\rho_-,\rho_+]$ with $0<\rho_-\le\rho_+<\infty$ such that
\[
R_{j,t}
=
\widehat Q^{1/2}_{j,t}
+\nu_{j,t}
+\rho_{j,t}\,\hat\sigma_{j,t}\,\varepsilon_{j,t},
\]
where $\varepsilon_{j,t}$ has distribution $F$ and is independent of $\mathcal H_t$.
\end{assumption}

Under Assumption~\ref{ass:ls}, the pretrained quantile estimates have the correct shape, but possibly the wrong centre and the wrong width: $\nu_{j,t}$ is the location shift and $\rho_{j,t}$ is the scale shift, i.e., the ratio of the true width to the predicted width. When $\nu_{j,t}=0$ and $\rho_{j,t}=1$, the pretrained quantile estimates are accurate. With identity recalibration ($s_{j,k}=1$ and $b_{j,k}=0$), this recovers the setting of Lemma~\ref{lem:A-accurate-clip}. Define the reach of the trackers as
\[
r=\frac{z_{\max}}{z_\alpha}>1 .
\]
It is the largest scale mismatch that the trackers alone can absorb once the centre is correct.

\paragraph{Expected updates.}
During period $k$, the recalibrator parameters $(s_{j,k},b_{j,k})$ are fixed and $\mathcal F_k$-measurable. By Eq.~\ref{eqa:affine_quantile_output} and Assumption~\ref{ass:ls}, for $t\in\mathcal T_k$ and a feasible level $p$,
\[
\Pr\!\left(
R_{j,t}>\widetilde Q^{\,p}_{j,t}\mid\mathcal H_t
\right)
=
1-F\!\left(a_{j,t}+u_{j,t}\,z_p\right),
\qquad
a_{j,t}=\frac{b_{j,k}-\nu_{j,t}}{\rho_{j,t}\hat\sigma_{j,t}},
\quad
u_{j,t}=\frac{s_{j,k}}{\rho_{j,t}} .
\]
Hence the expected updates in Eq.~\ref{eq:A-expected-updates} are
\begin{equation}
g^{\mathrm{hi}}_{j,t}(\delta)
=
1-\frac{\alpha}{2}-F\!\left(a_{j,t}+u_{j,t}\,z_{\tau_{\mathrm{hi}}+\delta}\right),
\qquad
g^{\mathrm{lo}}_{j,t}(\delta)
=
\frac{\alpha}{2}-F\!\left(a_{j,t}+u_{j,t}\,z_{\tau_{\mathrm{lo}}+\delta}\right).
\label{eq:A-ls-updates}
\end{equation}
Let $\bar\rho_{j,k}=\rho_{j,t_k+1}$ and $\bar u_{j,k}=s_{j,k}/\bar\rho_{j,k}$, and define the reference updates $\bar g^{e}_{j,k}$ by replacing $(a_{j,t},u_{j,t})$ with $(0,\bar u_{j,k})$ in Eq.~\ref{eq:A-ls-updates}. Since $F$ is $f_{\max}$-Lipschitz, $|z_p|\le z_{\max}$ for feasible levels, and two expected updates never differ by more than one,
\begin{equation}
\sup_{t\in\mathcal T_k}\,
\sup_{\delta\in I_e}
\left|
g^{e}_{j,t}(\delta)-\bar g^{e}_{j,k}(\delta)
\right|
\le
\xi_{j,k}
:=
\min\left\{1,\;
f_{\max}
\left(
\sup_{t\in\mathcal T_k}
\frac{|b_{j,k}-\nu_{j,t}|}{\rho_-\sigma_-}
+
z_{\max}\,s_{j,k}
\sup_{t\in\mathcal T_k}
\left|
\frac{1}{\rho_{j,t}}-\frac{1}{\bar\rho_{j,k}}
\right|
\right)
\right\}.
\label{eq:A-ls-xi}
\end{equation}
The quantity $\xi_{j,k}$ is $\mathcal F_k$-measurable. It is small when the location is fitted well and the scale shift changes little within the period.

\begin{lemma}[Restoring point under location--scale shifts]
\label{lem:A-ls-restoring}
Suppose Assumption~\ref{ass:ls} holds, and fix constants $0<\theta_-\le1\le\theta_+<r$. Define
\[
m=\min\left\{F(z_\alpha\theta_-)-\frac12,\; q_{\max}-F(z_\alpha\theta_+)\right\}>0,
\qquad
c=\inf\left\{\frac{u\,f(uz)}{f(z)}:\ |z|\le z_{\max},\ \frac{1}{\theta_+}\le u\le\frac{1}{\theta_-}\right\}>0 .
\]
On the event
\[
\mathcal E_{j,k}
=
\left\{
\theta_-\le\frac{\bar\rho_{j,k}}{s_{j,k}}\le\theta_+
\right\},
\]
the points
\[
\delta^{\mathrm{hi},\star}_{j,k}
=
F\!\left(z_\alpha\,\frac{\bar\rho_{j,k}}{s_{j,k}}\right)-\tau_{\mathrm{hi}},
\qquad
\delta^{\mathrm{lo},\star}_{j,k}
=
-\delta^{\mathrm{hi},\star}_{j,k}
\]
are $\mathcal F_k$-measurable, satisfy $\operatorname{dist}(\delta^{e,\star}_{j,k},\partial I_e)\ge m$, and, for every $t\in\mathcal T_k$ and $\delta\in I_e$,
\begin{equation}
\left(\delta-\delta^{e,\star}_{j,k}\right)g^{e}_{j,t}(\delta)
\le
-c\left(\delta-\delta^{e,\star}_{j,k}\right)^2
+\xi_{j,k}\left|\delta-\delta^{e,\star}_{j,k}\right| .
\label{eq:A-ls-restoring}
\end{equation}
\end{lemma}

\begin{proof}
Consider the upper endpoint. By definition, $\bar g^{\mathrm{hi}}_{j,k}(\delta)=1-\alpha/2-F(\bar u_{j,k}\,z_{\tau_{\mathrm{hi}}+\delta})$, which vanishes when $z_{\tau_{\mathrm{hi}}+\delta}=z_\alpha/\bar u_{j,k}$, that is, at $\delta^{\mathrm{hi},\star}_{j,k}$. On $\mathcal E_{j,k}$, $z_\alpha/\bar u_{j,k}\in[z_\alpha\theta_-,z_\alpha\theta_+]$ and $z_\alpha\theta_+<z_{\max}$, so $\tau_{\mathrm{hi}}+\delta^{\mathrm{hi},\star}_{j,k}\in[F(z_\alpha\theta_-),F(z_\alpha\theta_+)]\subset(1/2,q_{\max})$, which gives the margin $m$. The map $\delta\mapsto F(\bar u_{j,k}\,z_{\tau_{\mathrm{hi}}+\delta})$ is differentiable on $I_{\mathrm{hi}}$ with derivative $\bar u_{j,k}f(\bar u_{j,k}z)/f(z)$ at $z=z_{\tau_{\mathrm{hi}}+\delta}\in[0,z_{\max}]$, which is at least $c$ on $\mathcal E_{j,k}$. Therefore $(\delta-\delta^{\mathrm{hi},\star}_{j,k})\,\bar g^{\mathrm{hi}}_{j,k}(\delta)\le-c(\delta-\delta^{\mathrm{hi},\star}_{j,k})^2$. Adding the perturbation bound in Eq.~\ref{eq:A-ls-xi} gives Eq.~\ref{eq:A-ls-restoring}. The lower endpoint follows from the symmetry of $F$ and of the grid, which give $I_{\mathrm{lo}}=-I_{\mathrm{hi}}$ and $\bar g^{\mathrm{lo}}_{j,k}(\delta)=-\bar g^{\mathrm{hi}}_{j,k}(-\delta)$, so the lower reference update is also decreasing with slope at most $-c$ and vanishes at $-\delta^{\mathrm{hi},\star}_{j,k}$.
\end{proof}

For the centred, frozen reference updates $\bar g^{e}_{j,k}$, an interior restoring point exists if and only if $0<\bar\rho_{j,k}/s_{j,k}<r$, that is, if and only if the scale mismatch that remains after recalibration is below the reach. The bounds $\theta_-$ and $\theta_+$ ensure a uniform positive margin from the feasible boundaries. For the actual updates, the scale condition alone is not sufficient, because a large location error can move the zero of the update outside the feasible range; Eq.~\ref{eq:A-ls-restoring} therefore provides a perturbed restoring condition, which is informative only when $\xi_{j,k}$ is small. Compared with Assumption~\ref{ass:stability}(i), the restoring inequality holds up to this perturbation. The next lemma shows that the contraction of Lemma~\ref{lem:A-sa} is stable under this perturbation.

\begin{lemma}[Contraction under a perturbed restoring condition]
\label{lem:A-ls-contraction}
Suppose Eq.~\ref{eq:A-ls-restoring} holds on an $\mathcal F_k$-measurable event $\mathcal E_{j,k}$ and $c\eta\le1$. Then, on $\mathcal E_{j,k}$ and for every $t\in\mathcal T_k$,
\[
\mathbb E\!\left[
\left(\delta^{e}_{j,t}-\delta^{e,\star}_{j,k}\right)^2
\mid\mathcal F_k
\right]
\le
(1-c\eta)^{t-t_k}\,D_I^2
+\frac{\xi_{j,k}^2}{c^2}
+\frac{\eta}{c} .
\]
\end{lemma}

\begin{proof}
Write $D_{t}=\delta^{e}_{j,t}-\delta^{e,\star}_{j,k}$. As in the proof of Lemma~\ref{lem:A-sa}, clipping is non-expansive, $\delta^{e,\star}_{j,k}\in I_e$, and the signed feedback has conditional mean $g^{e}_{j,t}(\delta^{e}_{j,t-1})$ and magnitude at most one, so
\[
\mathbb E\!\left[D_t^2\mid\mathcal H_t\right]
\le
D_{t-1}^2
+2\eta\,D_{t-1}\,g^{e}_{j,t}(\delta^{e}_{j,t-1})
+\eta^2
\le
(1-2c\eta)D_{t-1}^2
+2\eta\,\xi_{j,k}|D_{t-1}|
+\eta^2 .
\]
Using $2\xi_{j,k}|D_{t-1}|\le cD_{t-1}^2+\xi_{j,k}^2/c$ gives $\mathbb E[D_t^2\mid\mathcal H_t]\le(1-c\eta)D_{t-1}^2+\eta\,\xi_{j,k}^2/c+\eta^2$. Taking the conditional expectation given $\mathcal F_k$, iterating from the period start, where $D_{t_k}^2\le D_I^2$ for any reset and replay rule, and summing the geometric series gives the claim.
\end{proof}

\begin{proposition}[Finite-time bound under location--scale shifts]
\label{prop:A-ls}
Suppose Assumption~\ref{ass:ls} holds, and let $\theta_\pm$, $m$, $c$, $\mathcal E_{j,k}$ and $\xi_{j,k}$ be as above. If $2\eta(1-\alpha/2)\le m$ and $c\eta\le1$, then, for any recalibration rule that produces $\mathcal F_k$-measurable parameters $(s_{j,k},b_{j,k})$,
\begin{equation}
\mathbb E\left[
\left|\widehat{\mathrm{Cov}}_{j,T}-(1-\alpha)\right|
\right]
\le
\frac{2D_I}{\eta P}
+\frac{8}{m^2}
\left(
\frac{D_I^2}{c\,\eta P}
+\frac{\eta}{c}
+\frac{1}{c^2K}\sum_{k=1}^{K}
\mathbb E\!\left[\xi_{j,k}^2\,\mathbf 1_{\mathcal E_{j,k}}\right]
\right)
+\frac{2}{K}\sum_{k=1}^{K}
\Pr\!\left(\mathcal E_{j,k}^{c}\right).
\label{eq:A-ls-bound}
\end{equation}
\end{proposition}

\begin{proof}
By Theorem~\ref{thm:A-coverage-decomp},
$|\widehat{\mathrm{Cov}}_{j,T}-(1-\alpha)|\le|\mathcal G_{j,T}|+(1-\alpha/2)\bar\pi^{\mathrm{wid}}_{j,T}+(\alpha/2)\bar\pi^{\mathrm{nar}}_{j,T}$.
For the first term, each within-period state change satisfies $|\Delta^{e}_{j,k}|\le|I_e|$, so the first bound in Eq.~\ref{eq:A-G-bound} gives $|\mathcal G_{j,T}|\le(|I_{\mathrm{lo}}|+|I_{\mathrm{hi}}|)/(\eta P)\le2D_I/(\eta P)$ for every realized sequence and every reset and replay rule.

For the clipping terms, fix a period $k$. On $\mathcal E_{j,k}^{c}$ we use $\pi^{\mathrm{wid}}_{j,k}\le1$ and $\pi^{\mathrm{nar}}_{j,k}\le2$ from Lemma~\ref{lem:A-satclip}, so the period contributes at most $(1-\alpha/2)+\alpha\le2$. On $\mathcal E_{j,k}$ we argue as in the proof of Lemma~\ref{lem:A-interior-clip}: a clipped update at step $t$ requires the pre-update state to lie within $\eta(1-\alpha/2)\le m/2$ of a boundary of $I_e$, and hence at a distance of at least $m/2$ from $\delta^{e,\star}_{j,k}$ by Lemma~\ref{lem:A-ls-restoring}. By Markov's inequality and Lemma~\ref{lem:A-ls-contraction}, for each direction $d$,
\[
\mathbb E\!\left[\pi^{d}_{j,k}\mid\mathcal F_k\right]
\le
\frac{8}{m^2}\cdot\frac1P\sum_{t\in\mathcal T_k}
\max_{e}\,
\mathbb E\!\left[
\left(\delta^{e}_{j,t-1}-\delta^{e,\star}_{j,k}\right)^2
\mid\mathcal F_k
\right]
\le
\frac{8}{m^2}
\left(
\frac{D_I^2}{c\,\eta P}
+\frac{\xi_{j,k}^2}{c^2}
+\frac{\eta}{c}
\right).
\]
Since $(1-\alpha/2)+\alpha/2=1$, averaging over periods and taking expectations gives Eq.~\ref{eq:A-ls-bound}.
\end{proof}

Proposition~\ref{prop:A-ls} does not assume anything about the recalibrator. The terms involving $1/(\eta P)$ and $\eta$ vanish when $\eta\to0$ and $\eta P\to\infty$. Unlike the replay-accuracy condition in Assumption~\ref{ass:stability}, this bound allows any reset and replay rule whose initial state lies in the feasible interval; the effect of the initialization vanishes as $\eta P\to\infty$. The remaining terms quantify the required control of the recalibration error and of the drift within a period: the location must be fitted well and the scale shift must change little within a period (small $\xi_{j,k}$), and the scale mismatch left after recalibration must stay within the reach of the trackers in most periods (small $\Pr(\mathcal E_{j,k}^{c})$). We now show that a minimizer of the population version of the recalibration objective has these two properties, and that an approximate minimizer of the empirical objective inherits them when the buffer is large.

\paragraph{Population refit.}
We state the results conditionally on the calibration split, so that $\mathrm{mad}_j$ is a fixed positive constant. Dividing $R_{j,t}$, $\widehat Q^{p}_{j,t}$, $b_{j,k}$, $\nu_{j,t}$ and $\hat\sigma_{j,t}$ by $\mathrm{mad}_j$ leaves $s_{j,k}$, $\rho_{j,t}$, the tracker states and the coverage unchanged, and preserves Assumption~\ref{ass:ls} with rescaled constants. We therefore set $\mathrm{mad}_j=1$ without loss of generality; in the original units, $\sigma_-$ in $\gamma_j$ below is replaced by $\sigma_-/\mathrm{mad}_j$. Fix a refit and freeze the shifts at $(\nu,\rho)$. Let $\bar\sigma\in[\sigma_-,\sigma_+]$ be the average of $\hat\sigma_{j,t}$ over the recalibration buffer, and let $\mathcal Q$ denote the set of levels in the pinball term, which is symmetric around $1/2$ and contains at least one level different from $1/2$. Under Assumption~\ref{ass:ls}, the expected pinball term of Eq.~\ref{eqa:recalibration_objective} is
\[
\Phi(b,s)
=
\frac{1}{|\mathcal Q|}\sum_{\tau\in\mathcal Q}
\frac1B\sum_{t}
\mathbb E\!\left[
\ell_\tau\!\left(
\nu+\rho\,\hat\sigma_{j,t}\,\varepsilon-b-s\,\hat\sigma_{j,t}\,z_\tau
\right)
\right],
\]
where $\ell_\tau$ is the pinball loss, the sum over $t$ runs over the buffer, and the expectation is taken over $\varepsilon\sim F$. Define
\[
\psi(u)=\frac{1}{|\mathcal Q|}\sum_{\tau\in\mathcal Q}z_\tau\left(F(u\,z_\tau)-\tau\right),
\
\gamma_j
=
\rho_-\sigma_-\,
\inf_{u\in[1/\max\{\rho_+,2\},\,1)}
\frac{u\,\psi(u)}{\log u}
>0,
\
\omega_j=\frac{2\lambda}{2\lambda+\gamma_j}\in(0,1).
\]
The function $\psi$ is increasing with $\psi(1)=0$, so $u\psi(u)/\log u$ is positive and continuous on $(0,1)$ with a positive limit at $u=1$; this gives $\gamma_j>0$. The constant $\gamma_j$ is a lower bound on how strongly the pinball term pulls $\log s$ towards $\log\rho$, and $\omega_j$ is the fraction of an upward log-scale shift that the penalty can leave uncorrected.

\begin{lemma}[Population refit under location--scale shifts]
\label{lem:A-ls-refit}
Suppose Assumption~\ref{ass:ls} holds, and let $(b^\circ,s^\circ)$ be any minimizer of $\Phi(b,s)+\lambda(\log s-\kappa\,\mathrm{sat})^2$ for some $\mathrm{sat}\in[0,1]$. Then $b^\circ=\nu$, $\log s^\circ$ lies between $\log\rho$ and $\kappa\,\mathrm{sat}$, and
\begin{equation}
\min\left\{1,\rho_-e^{-\kappa}\right\}
\le
\frac{\rho}{s^\circ}
\le
\max\left\{1,\left(\rho\,e^{-\kappa\,\mathrm{sat}}\right)^{\omega_j}\right\}
\le
\max\left\{1,\rho_+^{\,\omega_j}\right\}.
\label{eq:A-ls-refit}
\end{equation}
In particular, if $\rho_+<r^{1/\omega_j}$, the scale mismatch after the population refit is below the reach $r$.
\end{lemma}

\begin{proof}
For a fixed $s$, the map $b\mapsto\Phi(b,s)$ is strictly convex, because $f$ is positive. It is also symmetric around $b=\nu$: replacing $(\varepsilon,\tau)$ by $(-\varepsilon,1-\tau)$ leaves the distribution of $\varepsilon$ and the set $\mathcal Q$ unchanged, $z_{1-\tau}=-z_\tau$, and $\ell_{1-\tau}(-y)=\ell_\tau(y)$. Hence $b^\circ=\nu$ for every minimizer. At $b=\nu$, the derivative of the expected pinball loss with respect to its threshold is $F-\tau$, which gives
\[
\frac{\partial}{\partial x}\Phi(\nu,e^{x})
=
\rho\,\bar\sigma\,u\,\psi(u),
\qquad
u=\frac{e^{x}}{\rho}.
\]
This derivative has the sign of $x-\log\rho$, and the derivative of the penalty has the sign of $x-\kappa\,\mathrm{sat}$. The objective is therefore decreasing in $x$ below $\min\{\log\rho,\kappa\,\mathrm{sat}\}$ and increasing above $\max\{\log\rho,\kappa\,\mathrm{sat}\}$, so $x^\circ=\log s^\circ$ lies between the two values. If $\log\rho\le\kappa\,\mathrm{sat}$, this gives $1\ge\rho/s^\circ\ge\rho\,e^{-\kappa\,\mathrm{sat}}\ge\rho_-e^{-\kappa}$. If $\log\rho>\kappa\,\mathrm{sat}$, then $u^\circ=s^\circ/\rho\in[1/\rho_+,1]$, and the first-order condition together with the definition of $\gamma_j$ gives
\[
2\lambda\left(x^\circ-\kappa\,\mathrm{sat}\right)
=
-\rho\,\bar\sigma\,u^\circ\psi(u^\circ)
\ge
\gamma_j\left(\log\rho-x^\circ\right),
\]
that is, $\log(\rho/s^\circ)\le\omega_j(\log\rho-\kappa\,\mathrm{sat})$. Combining the two cases gives Eq.~\ref{eq:A-ls-refit}.
\end{proof}

\paragraph{Empirical refit.}
For $k\ge2$, the parameters $(s_{j,k},b_{j,k})$ are produced by the refit at the end of period $k-1$, which approximately minimizes the empirical objective $\mathcal L_{j,k-1}$ of Eq.~\ref{eqa:recalibration_objective}, computed on the buffer of the $B_k=\min\{B,t_k\}$ most recent steps $t_k-B_k<t\le t_k$ and with the saturation $\mathrm{sat}_{j,k-1}$. The empirical pinball term is averaged over these $B_k$ steps. We measure the quality of this fit by its optimization gap
\[
\Delta^{\mathrm{opt}}_{j,k}
=
\mathcal L_{j,k-1}(s_{j,k},b_{j,k})
-\inf_{s>0,\,b\in\mathbb R}\mathcal L_{j,k-1}(s,b)
\;\ge0 .
\]
Let $\nu_{j,t}=\nu_j(t/T)$ and $\rho_{j,t}=\rho_j(t/T)$, where $\nu_j$ and $\rho_j$ are Lipschitz on $[0,1]$ with constant $L$, except for at most $N_T$ jumps. Call a period \emph{regular} if $t_k\ge B$ and the shifts have no jump over the combined span of its refit buffer and the period. Thus, every regular period uses a full buffer of $B$ steps; all initial periods with $t_k<B$, including the first period, are treated as irregular. Write $\bar\nu_{j,k}=\nu_{j,t_k+1}$, and let
\[
\theta^\circ_-=\min\{1,\rho_-e^{-\kappa}\},
\qquad
\theta^\circ_+=\max\{1,\rho_+^{\,\omega_j}\}
\]
be the two bounds of Lemma~\ref{lem:A-ls-refit}. For $\iota>0$, define the event
\[
\mathcal A_{j,k}(\iota)
=
\left\{
\left|b_{j,k}-\bar\nu_{j,k}\right|\le\iota,
\quad
\theta^\circ_-e^{-\iota}\le\frac{\bar\rho_{j,k}}{s_{j,k}}\le\theta^\circ_+e^{\iota}
\right\},
\]
on which the fitted location is close to the location shift and the scale mismatch left by the fit is close to the range guaranteed for the population refit.

\begin{lemma}[Empirical refit under location--scale shifts]
\label{lem:A-ls-empirical}
Suppose Assumption~\ref{ass:ls} holds with shifts of the above form, and that the feedback is immediate. For every $\iota>0$ and $\epsilon>0$ there are constants $B_0<\infty$, $\varrho_0>0$ and $\epsilon_0>0$, which depend only on $\iota$, $\epsilon$, the constants of Assumption~\ref{ass:ls}, $L$, $\lambda$, $\kappa$ and $\mathcal Q$, such that, whenever $B\ge B_0$ and $B/T\le\varrho_0$, every regular period $k$ satisfies
\[
\Pr\!\left(\mathcal A_{j,k}(\iota)^{c}\right)
\le
\epsilon+2\Pr\!\left(\Delta^{\mathrm{opt}}_{j,k}>\epsilon_0\right).
\]
\end{lemma}

\begin{proof}
Fix a regular period $k$ and write $\bar\nu=\bar\nu_{j,k}$ and $\bar\rho=\bar\rho_{j,k}$. All sums and averages over $t$ run over the buffer. Let $z_*=\max_{\tau\in\mathcal Q}|z_\tau|$, $m_1=\mathbb E|\varepsilon|$ for $\varepsilon\sim F$, and $\bar E=B^{-1}\sum_t|\varepsilon_{j,t}|$, so that $\mathbb E[\bar E]=m_1$. Let $\mathrm{pen}(s)=\lambda(\log s-\kappa\,\mathrm{sat}_{j,k-1})^2$ denote the penalty of this refit.

\emph{Step 1 (freezing the shifts).} Define the frozen empirical pinball term
\[
\widetilde L(b,s)
=
\frac{1}{|\mathcal Q|}\sum_{\tau\in\mathcal Q}\frac1B\sum_t
\ell_\tau\!\left(\bar\nu+\bar\rho\,\hat\sigma_{j,t}\,\varepsilon_{j,t}-b-s\,\hat\sigma_{j,t}\,z_\tau\right).
\]
Since the period is regular, $|\nu_{j,t}-\bar\nu|\le LB/T$ and $|\rho_{j,t}-\bar\rho|\le LB/T$ for every $t$ in the buffer. The pinball loss is $1$-Lipschitz, so the pinball term of $\mathcal L_{j,k-1}$ differs from $\widetilde L$ by at most $(LB/T)(1+\sigma_+\bar E)$, uniformly in $(b,s)$.

\emph{Step 2 (law of large numbers).} Let $\Phi_k$ be the function $\Phi$ of the population refit with $(\nu,\rho)=(\bar\nu,\bar\rho)$ and with the widths $\hat\sigma_{j,t}$ of the buffer, and for $M>0$ let $K_M=\{(b,s):|b-\bar\nu|\le M,\ |\log s|\le M\}$. Fix $(b,s)\in K_M$ and $\tau\in\mathcal Q$, and let $X_t$ be the $t$-th summand of $\widetilde L$ minus the $t$-th summand of $\Phi_k$. Because $\hat\sigma_{j,t}$ is $\mathcal H_t$-measurable and $\varepsilon_{j,t}$ is independent of $\mathcal H_t$ with distribution $F$, the summand of $\Phi_k$ is the conditional expectation of the summand of $\widetilde L$ given $\mathcal H_t$. Under immediate feedback, $\varepsilon_{j,t}$ is $\mathcal H_{t+1}$-measurable, so $(X_t)$ is a martingale difference sequence. For $c>0$, replacing $\varepsilon_{j,t}$ by its truncation to $[-c,c]$ in both summands changes $X_t$ by at most $\rho_+\sigma_+\{(|\varepsilon_{j,t}|-c)_++\mathbb E(|\varepsilon|-c)_+\}$ and gives martingale differences bounded by $2(M+\rho_+\sigma_+c+e^{M}\sigma_+z_*)$. Since martingale differences are orthogonal,
\[
\mathbb E\left|\frac1B\sum_tX_t\right|
\le
\frac{2\left(M+\rho_+\sigma_+c+e^{M}\sigma_+z_*\right)}{\sqrt B}
+2\rho_+\sigma_+\,\mathbb E\left(|\varepsilon|-c\right)_+ ,
\]
and the last term vanishes as $c\to\infty$ because $F$ has a finite first moment. Both $\widetilde L$ and $\Phi_k$ are Lipschitz in $(b,s)$ with constant $1+\sigma_+z_*$, so a finite net of $K_M$ extends this bound to the supremum: there is a function $\varpi_M(B)$, which does not depend on $k$ and tends to zero as $B\to\infty$, with $\mathbb E\sup_{K_M}|\widetilde L-\Phi_k|\le\varpi_M(B)$.

\emph{Step 3 (the fit stays in a compact set).} Assume $B\le T$. At the point $(b,s)=(\bar\nu,1)$, each residual of the pinball term is at most $L+\rho_+\sigma_+|\varepsilon_{j,t}|+\sigma_+z_*$ in absolute value and the penalty is at most $\lambda\kappa^2$, so
\[
\mathcal L_{j,k-1}(s_{j,k},b_{j,k})
\le
V+\Delta^{\mathrm{opt}}_{j,k},
\qquad
V=L+\sigma_+\left(\rho_+\bar E+z_*\right)+\lambda\kappa^2 .
\]
Both terms of the objective are nonnegative. The penalty therefore gives $|\log s_{j,k}|\le\kappa+\{(V+\Delta^{\mathrm{opt}}_{j,k})/\lambda\}^{1/2}$. For the location, fix $\tau_0\in\mathcal Q$ and let $a_0=\min\{\tau_0,1-\tau_0\}/|\mathcal Q|$. Since $\ell_\tau(u)\ge\min\{\tau,1-\tau\}|u|$,
\[
V+\Delta^{\mathrm{opt}}_{j,k}
\ge
a_0\left(
\left|b_{j,k}-\bar\nu\right|-L-\rho_+\sigma_+\bar E-s_{j,k}\,\sigma_+z_*
\right).
\]
On the event $\{\bar E\le3m_1/\epsilon\}\cap\{\Delta^{\mathrm{opt}}_{j,k}\le1\}$, these two inequalities bound $|\log s_{j,k}|$ and $|b_{j,k}-\bar\nu|$ by a constant. By Markov's inequality, there is therefore an $M\ge\max\{|\log\rho_-|,|\log\rho_+|,\kappa\}$, which depends only on the quantities listed in the lemma, such that $\Pr((b_{j,k},s_{j,k})\notin K_M)\le\epsilon/3+\Pr(\Delta^{\mathrm{opt}}_{j,k}>1)$.

\emph{Step 4 (near-minimizers of the population objective).} For a probability measure $\mu$ on $[\sigma_-,\sigma_+]$, $\rho\in[\rho_-,\rho_+]$ and $\mathrm{sat}\in[0,1]$, define
\[
\Psi_{\mu,\rho,\mathrm{sat}}(\beta,x)
=
\frac{1}{|\mathcal Q|}\sum_{\tau\in\mathcal Q}
\int\mathbb E\!\left[
\ell_\tau\!\left(\rho\,\sigma\,\varepsilon-\beta-e^{x}\sigma\,z_\tau\right)
\right]\mu(d\sigma)
+\lambda\left(x-\kappa\,\mathrm{sat}\right)^2 .
\]
When $\mu$ is the empirical distribution of the widths in the buffer, $\rho=\bar\rho$ and $\mathrm{sat}=\mathrm{sat}_{j,k-1}$, we have $\Psi_{\mu,\rho,\mathrm{sat}}(b-\bar\nu,\log s)=\Phi_k(b,s)+\mathrm{pen}(s)$. The proof of Lemma~\ref{lem:A-ls-refit} uses the widths only through their average, so it applies to every $\Psi_{\mu,\rho,\mathrm{sat}}$: every minimizer $(\beta^\circ,x^\circ)$ satisfies $\beta^\circ=0$, $x^\circ$ lies between $\log\rho$ and $\kappa\,\mathrm{sat}$, and $\theta^\circ_-\le\rho\,e^{-x^\circ}\le\theta^\circ_+$. A minimizer exists, because $\Psi_{\mu,\rho,\mathrm{sat}}$ is continuous and tends to infinity as $|\beta|+|x|\to\infty$, and by the choice of $M$ it satisfies $|\beta^\circ|\le M$ and $|x^\circ|\le M$. We claim that there is an $\epsilon_1>0$ such that, for every $(\mu,\rho,\mathrm{sat})$, every $(\beta,x)$ with $|\beta|\le M$, $|x|\le M$ and $\Psi_{\mu,\rho,\mathrm{sat}}(\beta,x)\le\inf\Psi_{\mu,\rho,\mathrm{sat}}+\epsilon_1$ satisfies
\begin{equation}
|\beta|\le\iota
\qquad\text{and}\qquad
\theta^\circ_-e^{-\iota}\le\rho\,e^{-x}\le\theta^\circ_+e^{\iota}.
\label{eq:A-ls-near}
\end{equation}
Suppose not. Then there are sequences $(\mu_n,\rho_n,\mathrm{sat}_n)$ and $(\beta_n,x_n)$ in these ranges that violate Eq.~\ref{eq:A-ls-near}, with $\Psi_{\mu_n,\rho_n,\mathrm{sat}_n}(\beta_n,x_n)\le\inf\Psi_{\mu_n,\rho_n,\mathrm{sat}_n}+1/n$. The probability measures on $[\sigma_-,\sigma_+]$ are weakly compact, so along a subsequence $(\mu_n,\rho_n,\mathrm{sat}_n,\beta_n,x_n)$ converges to a limit $(\mu,\rho,\mathrm{sat},\beta,x)$ in the same ranges. The integrand of $\Psi$ is continuous and bounded in $\sigma$ and locally Lipschitz in $(\rho,\beta,x)$, uniformly in $\sigma$, so $\Psi_{\mu_n,\rho_n,\mathrm{sat}_n}(\beta',x')\to\Psi_{\mu,\rho,\mathrm{sat}}(\beta',x')$ whenever $(\beta',x')$ is fixed or equal to $(\beta_n,x_n)$ with limit $(\beta,x)$. Hence, for every fixed $(\beta',x')$,
\[
\Psi_{\mu,\rho,\mathrm{sat}}(\beta,x)
=
\lim_n\Psi_{\mu_n,\rho_n,\mathrm{sat}_n}(\beta_n,x_n)
\le
\lim_n\left\{\Psi_{\mu_n,\rho_n,\mathrm{sat}_n}(\beta',x')+\frac1n\right\}
=
\Psi_{\mu,\rho,\mathrm{sat}}(\beta',x'),
\]
so $(\beta,x)$ minimizes $\Psi_{\mu,\rho,\mathrm{sat}}$, and therefore $\beta=0$ and $\theta^\circ_-\le\rho\,e^{-x}\le\theta^\circ_+$. On the other hand, the limit belongs to the closure of the set of points violating Eq.~\ref{eq:A-ls-near}, so it satisfies $|\beta|\ge\iota$ or $\rho\,e^{-x}\notin(\theta^\circ_-e^{-\iota},\theta^\circ_+e^{\iota})$. This contradicts the properties of a population minimizer.

\emph{Step 5 (conclusion).} Let $D=\sup_{K_M}|\mathcal L_{j,k-1}-\Phi_k-\mathrm{pen}|$; the penalty cancels in this difference, so Steps 1 and 2 give $\mathbb E[D]\le(LB/T)(1+\sigma_+m_1)+\varpi_M(B)$. Let $p^\circ\in K_M$ be a minimizer of $\Phi_k+\mathrm{pen}$, which exists by Step 4. On the event $\{(b_{j,k},s_{j,k})\in K_M\}\cap\{D\le\epsilon_1/3\}\cap\{\Delta^{\mathrm{opt}}_{j,k}\le\epsilon_1/3\}$,
\[
(\Phi_k+\mathrm{pen})(b_{j,k},s_{j,k})
\le
\mathcal L_{j,k-1}(s_{j,k},b_{j,k})+\frac{\epsilon_1}{3}
\le
\mathcal L_{j,k-1}(p^\circ)+\frac{2\epsilon_1}{3}
\le
(\Phi_k+\mathrm{pen})(p^\circ)+\epsilon_1 ,
\]
so Step 4 gives $\mathcal A_{j,k}(\iota)$. By Markov's inequality, $\Pr(D>\epsilon_1/3)\le2\epsilon/3$ as soon as $B\ge B_0$ and $B/T\le\varrho_0$ for suitable $B_0$ and $\varrho_0\le1$. Together with Step 3 and $\epsilon_0=\min\{1,\epsilon_1/3\}$, this gives the claim.
\end{proof}

\begin{corollary}[Coverage under slowly varying location--scale shifts, immediate feedback]
\label{cor:A-ls}
Consider one forecast horizon, with learning rate $\eta$, recalibration period $P$ and buffer size $B$. Suppose Assumption~\ref{ass:ls} holds with $\nu_{j,t}=\nu_j(t/T)$ and $\rho_{j,t}=\rho_j(t/T)$, where $\nu_j$ and $\rho_j$ are Lipschitz on $[0,1]$ with constant $L$, except for at most $N_T$ jumps, and
\[
0<\rho_-\le\rho_{j,t}\le\rho_+<r^{1/\omega_j},
\qquad
(N_T+1)(B+P)=o(T).
\]
Suppose further that the optimization gap of the recalibrator vanishes: for every $\epsilon_0>0$, $\sup_k\Pr(\Delta^{\mathrm{opt}}_{j,k}>\epsilon_0)\to0$, where the supremum is over the regular periods. Then
\[
\mathbb E\left[
\left|\widehat{\mathrm{Cov}}_{j,T}-(1-\alpha)\right|
\right]
\longrightarrow0
\]
as $T,B,P\to\infty$, $\eta\to0$ and $\eta P\to\infty$, with the constants of Assumption~\ref{ass:ls}, $L$, $\lambda$ and $\kappa$ held fixed.
\end{corollary}

That is, the scale mismatch left after recalibration must stay within the reach $r$ of the trackers, and the periods and buffers affected by jumps must be a vanishing fraction of the run.

\begin{proof}
Apply Proposition~\ref{prop:A-ls} with $\theta_-=\theta^\circ_-/2$ and $\theta_+=(\theta^\circ_++r)/2$, where $\theta^\circ_+<r$ by the condition on $\rho_+$. Let $\iota=\min\{\log2,\log(\theta_+/\theta^\circ_+)\}>0$.

\emph{Irregular periods.} There are at most $\lceil B/P\rceil$ initial periods with $t_k<B$, including the first period. Each jump lies in the combined span of the refit buffer and the period for at most $B/P+2$ periods. Hence the fraction of irregular periods is at most
\[
\frac{\lceil B/P\rceil+N_T(B/P+2)}{K}
\le
\frac{(N_T+1)(B+2P)}{T}.
\]
Since $\xi_{j,k}\le1$, their contribution to the last two terms of Eq.~\ref{eq:A-ls-bound} is bounded by a constant multiple of this fraction.

\emph{Regular periods.} Fix $\iota'\in(0,\iota]$ and $\epsilon>0$, and let $B_0$, $\varrho_0$ and $\epsilon_0$ be the constants of Lemma~\ref{lem:A-ls-empirical} for $(\iota',\epsilon)$. On $\mathcal A_{j,k}(\iota')$, the choice of $\iota$ gives $\theta_-\le\bar\rho_{j,k}/s_{j,k}\le\theta_+$, so $\mathcal E_{j,k}$ holds, $s_{j,k}\le\rho_+/\theta_-$ and $|b_{j,k}-\bar\nu_{j,k}|\le\iota'$. Within a regular period, the Lipschitz condition gives $|\nu_{j,t}-\bar\nu_{j,k}|\le LP/T$ and $|1/\rho_{j,t}-1/\bar\rho_{j,k}|\le LP/(\rho_-^2T)$. Therefore, by Eq.~\ref{eq:A-ls-xi}, $\xi_{j,k}\le C(\iota'+P/T)$ on $\mathcal A_{j,k}(\iota')$, for a constant $C$ that depends only on the constants in Assumption~\ref{ass:ls}, on $L$ and on $\theta_-$. Since $\xi_{j,k}\le1$, Lemma~\ref{lem:A-ls-empirical} gives, for $B\ge B_0$ and $B/T\le\varrho_0$,
\[
\Pr\!\left(\mathcal E_{j,k}^{c}\right)
+\mathbb E\!\left[\xi_{j,k}^2\,\mathbf 1_{\mathcal E_{j,k}}\right]
\le
C^2\left(\iota'+\frac PT\right)^2
+2\epsilon
+4\Pr\!\left(\Delta^{\mathrm{opt}}_{j,k}>\epsilon_0\right).
\]

Substituting these bounds into Eq.~\ref{eq:A-ls-bound} shows that the right-hand side is bounded by a constant multiple of
\[
\frac{1}{\eta P}+\eta+\left(\iota'+\frac PT\right)^2+\epsilon
+\sup_k\Pr\!\left(\Delta^{\mathrm{opt}}_{j,k}>\epsilon_0\right)
+\frac{(N_T+1)(B+2P)}{T},
\]
where the constant does not depend on $\iota'$ or $\epsilon$. Under the stated limits, $B\to\infty$, $B/T\to0$ and $P/T\to0$, so the limit superior of the coverage error is at most a constant multiple of $\iota'^2+\epsilon$. Since $\iota'$ and $\epsilon$ are arbitrary, the coverage error tends to zero.
\end{proof}

\begin{remark}[Scope of Corollary~\ref{cor:A-ls}]
\label{rem:A-ls-scope}
Four points limit the scope of this result. First, the corollary requires a vanishing optimization gap and a buffer that grows with the run length, so that Lemma~\ref{lem:A-ls-empirical} controls the finite-buffer error and the drift within the buffer. We do not establish a vanishing optimization gap for the one-pass Adam fit used in our experiments, and the result does not certify the fixed hyperparameters of the experiments: it describes a sequence of designs along which the constants of Assumption~\ref{ass:ls}, the margin $m$ and the restoring slope $c$ stay fixed. Second, the corollary also holds for $\kappa=0$. It therefore establishes the benefit of recalibration under this shift class, not an additional benefit of the saturation signal. The saturation enters only through Eq.~\ref{eq:A-ls-refit}: at a refit with saturation $\mathrm{sat}$, the admissible scale shift increases from $r^{1/\omega_j}$ to $r^{1/\omega_j}e^{\kappa\,\mathrm{sat}}$, provided that the constant $\gamma_j$, whose definition depends on the range of the scale shift, remains valid on the enlarged range. This holds only for the saturation observed at that refit; the result does not show that the saturation produced online is large enough, and it does not quantify the gain of the coupled feedback loop. Third, the shift class assumes that the pretrained quantiles have a correctly specified symmetric shape. It excludes changes in the shape of the residual distribution, asymmetric misspecification and fast drift. Fourth, the contraction arguments use the immediate-feedback recursion. They do not cover the delayed feedback of the multi-step experiments, where the feedback for a horizon $h>1$ comes from intervals issued by earlier tracker states and may cross a refit. Moreover, Lemma~\ref{lem:A-ls-refit} and Lemma~\ref{lem:A-ls-empirical} analyze the refit for a single horizon and do not cover the affine head shared across horizons. Outside these conditions, only the pathwise decomposition in Theorem~\ref{thm:A-coverage-decomp} and the saturation bound in Lemma~\ref{lem:A-satclip} remain available, and they do not provide an end-to-end coverage guarantee.
\end{remark}

\section{Additional Experimental Details}

\subsection{Experimental implementation}
\label{App:implementation}
The methodology and theory are presented for a single fixed forecast horizon. In the multi-step experiments, a separate endpoint tracker is maintained for each component--horizon pair, while one affine head is shared across horizons for each component. The implementation anchors this shared head using
\[
\mathrm{sat}^{\mathrm{agg}}_{j,k}
=\frac1{|\mathcal T_k|}\sum_{t\in\mathcal T_k}\max_{1\le h\le H}
\max\!\left\{
\frac{(-\delta^{\mathrm{lo}}_{j,h,t})_+}{\mathrm{hr}^{\mathrm{wid}}_{\mathrm{lo}}},\,
\frac{(\delta^{\mathrm{hi}}_{j,h,t})_+}{\mathrm{hr}^{\mathrm{wid}}_{\mathrm{hi}}}
\right\}.
\]
The head-fitting loss pools all valid residual--horizon pairs in the rolling recalibration buffer. The reported all-step metrics likewise pool valid predictions over forecast horizons, as defined in Appendix~\ref{App:metrics}.

\paragraph{Feedback timing.} \textcolor{black}{All online methods, BaCR and the online baselines alike, are evaluated with the same causal feedback protocol. The forecast issued at origin $t$ for horizon $h$ has the target $Y_t^{(h)}=X_{t+h}$, which is observed only at time $t+h$. Therefore, this target may update the state of a method only before the forecasts at origin $t+h$ are issued, and never earlier. This rule covers the tracker updates, the recalibration buffer and the replay of BaCR, as well as the score pools, model memories and state updates of the online baselines. A component--horizon pair with a missing observation does not update any state. For $h=1$ the feedback is immediate, and for $h\ge2$ it is delayed by $h-1$ steps ($H=3$ on AIR and $H=12$ on LA, BAY and SD). The last calibration origin precedes the first test origin by at least $H$ steps, so all calibration targets are observed before testing starts. SCP is static and is therefore not affected by the feedback timing. On the synthetic benchmark, $H=1$ and the feedback is always immediate.}

\paragraph{Real Datasets.} We evaluate on four standard MTSF datasets. For each, we follow the preprocessing steps of a public library \citep{Cini_Torch_Spatiotemporal_2022} and previous works \citep{cini2023taming}. We adopt a chronological $48\%/32\%/20\%$ split for training, calibration, and testing.

\begin{itemize}
    \item \textbf{AIR}~\citep{zheng2015forecasting}: This dataset consists of 8,760 hourly measurements of pollutant PM2.5 from 437 monitoring stations in China. We use window of 24 time steps as inputs and predict 3 steps observations. 
    \item \textbf{LA} (METR-LA) and \textbf{BAY} (PEMS-BAY)~\citep{li2017diffusion}: They are $5$-minute traffic-\emph{speed} readings from $207$ loop detectors on Los Angeles highways and $325$ sensors in the San Francisco Bay Area respectively. We use window of 12 steps as inputs and predict 12/6 steps.
    \item \textbf{SD}~\citep{liu2023largest}: This dataset records the $716$-sensor San Diego subset of LargeST and, being traffic flow rather than speed, has a markedly larger residual scale; it is the highest-dimensional benchmark here and exhibits the most pronounced shifted-tail ($S^{+}$) regime. We use window of 12 steps as inputs and predict 6 steps.
\end{itemize}

\paragraph{Underlying Algorithms.}  We consider two point forecasters: RNN with GRU cells (1 layer with hidden size 32) and a  decoder-only Transformer (hidden size $32$, feed-forward $64$, $2$ heads, $3$ layers, dropout $0.1$). Both are trained with masked MAE.

\paragraph{Residual Quantile Model.} We construct the signed residual sequence on the calibration split and train a residual quantile model $\Psi$ using the relational architecture of CoRel. The model encodes recent residual histories and cross-component relations and outputs conditional residual quantile estimates on the grid $\mathcal Q=\{0.01,0.02,\ldots,0.99\}$. We use a hidden size of $64$, a node-embedding size of $16$, two graph layers, and $20$ neighbors in the learned relational graph. The model is trained with the masked multi-quantile pinball loss on the calibration set. We use Adam with learning rate $0.003$, batch size $64$, and at most $100$ epochs. The selected model is then frozen throughout online evaluation. CoRel and BaCR start from the same pretrained residual quantile model and its raw quantile estimates. They then differ in what is allowed to change at test time: BaCR keeps $\Psi$ frozen and adapts only the tracker states and the component-wise affine head, whereas CoRel continues to update the regressor head of $\Psi$ online.

\paragraph{Recalibrator.} The quantile-estimate recalibrator is implemented as the component-wise affine head defined in Section Methodology. Each head contains a positive scale and a bias, is centered at the estimated residual median, and is initialized as the identity transformation. Every $P=36$ forecast origins, only the affine-head parameters are updated for one pass over a rolling buffer containing the most recent $B=128$ forecast origins. We use Adam with learning rate $0.01$ and the saturation-anchored multi-quantile objective with $\lambda=1$ and $\kappa=0.5$. After each update, the tracker states are reset and replayed over the just-completed period. The point forecaster and residual quantile model remain frozen.

\paragraph{Baselines.} We compare against \textcolor{black}{eight} conformal methods spanning the Related Work \textcolor{black}{in the main text, and additionally report ECI~\citep{wu2025error} and conformal PID~\citep{angelopoulos2023pid} in the appendix tables}. Each method is configured according to its original paper and public code. Unless noted, all baselines share the same frozen backbone, the same calibration split, and the same per-node, per-horizon protocol as our method. We report the design of each below.

\emph{Traditional.}
\textbf{SCP}~\citep{papadopoulos2002inductive} is the static floor. Using the nonconformity score (absolute value), it calibrates a per-node, per-horizon radius equal to the finite-sample-corrected empirical quantile of the calibration scores (the $\lceil(m+1)(1-\alpha)\rceil$-th smallest of the calibration scores for that node) and applies it unchanged on the test stream. It performs no online adaptation.

\emph{Weighted.}
\textbf{NexCP}~\citep{barber2023conformal} keeps SCP's score machinery but replaces the equal-weighted calibration quantile by a fixed, recency-weighted one: at step $t$ each past score $R_i$ receives a data-independent geometric weight $w_i=\rho^{t-i}$ ($\rho=0.99$) over a recency window of $300$ steps; the radius is the weighted $(1-\alpha)$ quantile of that pool. It reweights the score distribution toward recent observations. \textbf{HopCPT}~\citep{auer2023conformal} is a learned method: a modern Hopfield network associates the current step with past steps in the same error regime, where a two-layer MLP encoder is employed (hidden $32$, embedding $32$). We train for $300$ epochs (Adam, learning rate $10^{-3}$).

\emph{Quantile regression.}
\textbf{SPCI}~\citep{xu2023sequential} fits a quantile random forest ($10$ trees, maximum depth $2$) that predicts the conditional quantiles of the next residual from the last $w=100$ residuals as autoregressive features. For \textbf{CoRel}~\citep{cini2025relational}, we use the relational quantile network architecture with hidden size $64$, embedding size $16$, two graph layers, and $K=20$ neighbors in the graph-learning module. The  model is trained on the calibration split with $10\%$ of the calibration data held out for validation. We train  for at most $100$ epochs with batch size $64$ using Adam with initial learning rate $0.003$. The best checkpoint is selected by validation Winkler score.

\emph{Online adaptive.}
\textbf{ACI}~\citep{gibbs2021adaptive} uses the symmetric absolute-residual score relative to the frozen median forecast and maintains a separate state for every component--horizon pair. The rolling score window is initialized by the corresponding calibration scores and retains that initial window length, appending each newly observed score and evicting the oldest. At round $t$, its radius is the empirical $(1-\alpha_{j,h,t})$ quantile of this window and $\alpha_{j,h,t+1}=\Pi_{[0.001,0.5]}\{\alpha_{j,h,t}+\gamma(\alpha-\mathrm{err}_{j,h,t})\}$, where $\alpha=0.1$ is the nominal miscoverage level. We select dataset-specific learning rates from $\{0.005,0.01,0.03,0.05,0.1\}$; in the order AIR/LA/BAY/SD, ACI uses $(0.1,0.05,0.05,0.05)$. \textcolor{black}{\textbf{LQT}~\citep{areces2025online} and \textbf{COP}~\citep{hu2026distribution} use the same score and also keep a separate state for every component--horizon pair. Both follow the authors' public implementations. For LQT, we use the fixed-step linear quantile tracker without the optional scorecaster: the radius is a linear function of the previous one or two observed scores and a bias feature, and its coefficients are updated by online gradient descent on the quantile loss. The learning rate and the bias value are selected from the authors' grids, $\{10^{-5},10^{-4},\dots,10^{5}\}$ and $\{0.1,1,5,10,100,200,1000\}$. For COP, we use the empirical distribution of the previous $100$ scores with scale $0.5$ and the authors' proportional step size, which is a coefficient times the range of the last $100$ observed scores. The coefficient is selected from $\{0.005,0.01,0.03,0.05,0.1,0.5,1\}$. For both methods, the online state starts from the authors' default initialization at the first test origin, and the radius is truncated below at zero. One configuration is selected for each dataset, backbone and seed on the held-out segment before the test period: among the candidates within $1$ pp of the target coverage, we choose the one with the lowest pinball loss. No test labels are used in this selection.} \textcolor{black}{\textbf{ECI}~\citep{wu2025error} is run in the same way as COP: we use the authors' public implementation with the proportional step size, the logistic correction term with $c=1$ and a window of $100$ scores, and the coefficient is selected from the same set by the same rule.} \textcolor{black}{Conformal \textbf{PID}~\citep{angelopoulos2023pid} is configured as in the original submission and also uses the same score and a separate state for every component--horizon pair. The score-quantile state is initialized at the empirical calibration $(1-\alpha)$ quantile. Let $\widehat B_{j,h,t}$ be the largest observed score in a trailing window of $100$ updates. The proportional step size is $\eta_{j,h,t}=\beta\widehat B_{j,h,t}$, and we use the PI controller consisting of the quantile-tracking update $q_{j,h,t+1}=q_{j,h,t}+\eta_{j,h,t}(\mathrm{err}_{j,h,t}-\alpha)$ and the tangent integrator $\widehat B_{j,h,t}\tan\{E_{j,h,t}\log(\max\{t,2\})/[\max\{t,2\}C_{\mathrm{sat}}]\}$, where $E_{j,h,t}=\sum_{r<t}(\mathrm{err}_{j,h,r}-\alpha)$ and $C_{\mathrm{sat}}=\max\{(2/\pi)[\lceil0.1\log T\rceil-1/\log T],10^{-3}\}$. The resulting radius is truncated below at zero. We leave the scorecaster (D term) off, so the reported baseline is the PI rather than the full PID configuration. As for ACI, the coefficient $\beta$ is selected for each dataset from $\{0.005,0.01,0.03,0.05,0.1\}$; in the order AIR/LA/BAY/SD, PID uses $(0.1,0.03,0.03,0.1)$. PID is reported only in the appendix tables (Tab.~\ref{tab:syn_het}, \ref{tab:syn_sev}, \ref{tab:full} and~\ref{tab:horizon}).}

\paragraph{Evaluation Metrics.}
\label{App:metrics}

We evaluate every method using an empirical coverage metric and \textcolor{black}{two efficiency metrics}. The primary results average these metrics over all components. To diagnose heterogeneous performance under distribution shift, we report \textcolor{black}{these} evaluation metrics from three views: over all components, over $S^+$ slice (the top 10\% components with the largest shifts), and over $S^-$ slice (the top 10\% components with the smallest shifts).

\emph{Coverage deviation.} The reported all-step metrics pool all valid forecast horizons. For component $j$, let
\[
\mathcal O^{\mathrm{test}}_j
=\{(t,h):Y^{(h)}_{j,t}\text{ is observed in the test split}\}.
\]
Its empirical all-step coverage is
\[
\mathrm{Cov}_j=\frac{1}{|\mathcal O^{\mathrm{test}}_j|}
\sum_{(t,h)\in\mathcal O^{\mathrm{test}}_j}
\mathbf 1\{Y^{(h)}_{j,t}\in\widehat C^{(h)}_{j,t}\}.
\]
We report the \emph{coverage deviation} $\Delta\mathrm{Cov}=100\cdot(\overline{\mathrm{Cov}}-(1-\alpha))$ in percentage points, where $\overline{\mathrm{Cov}}$ is the mean of $\mathrm{Cov}_j$ over the component set in view (all components, $S^{+}$ and $S^{-}$).

\textcolor{black}{\emph{Interval width.} For an interval $\widehat C^{(h)}_{j,t}=[\ell^{(h)}_{j,t},u^{(h)}_{j,t}]$, the width is $u^{(h)}_{j,t}-\ell^{(h)}_{j,t}$, measured in the original units of each dataset. The mean width of component $j$ is
\[
\mathrm{Width}_j=\frac{1}{|\mathcal O^{\mathrm{test}}_j|}
\sum_{(t,h)\in\mathcal O^{\mathrm{test}}_j}
\big(u^{(h)}_{j,t}-\ell^{(h)}_{j,t}\big),
\]
and we report the mean of $\mathrm{Width}_j$ over the component set in view. A narrower interval is more informative only when its coverage is acceptable, so widths are compared among methods within the coverage-acceptable band.}

\emph{Winkler score.} For a nominal $(1-\alpha)$ interval
$\widehat C^{(h)}_{j,t}=[\ell^{(h)}_{j,t},u^{(h)}_{j,t}]$ and observation $Y^{(h)}_{j,t}$, the Winkler score~\citep{winkler1972decision} is
\begin{align*}
\mathrm{W}^{(h)}_{j,t}
={}&u^{(h)}_{j,t}-\ell^{(h)}_{j,t}
+\frac{2}{\alpha}(\ell^{(h)}_{j,t}-Y^{(h)}_{j,t})
\mathbf 1\{Y^{(h)}_{j,t}<\ell^{(h)}_{j,t}\}\\
&+\frac{2}{\alpha}(Y^{(h)}_{j,t}-u^{(h)}_{j,t})
\mathbf 1\{Y^{(h)}_{j,t}>u^{(h)}_{j,t}\}.
\end{align*}
The Winkler score jointly penalizes interval width and the magnitude of coverage misses, with lower values indicating better interval quality. Because empirical validity is our primary criterion, we use the Winkler score to compare efficiency after checking whether a method satisfies the coverage-acceptable band.

\emph{The $S^{+}$ shift slice.}\label{App:shift_measure} The $S^{+}$ slice is a secondary, method-independent stress diagnostic that identifies components exhibiting the largest increase in residual tail scale from calibration to test. Such components are expected to challenge a frozen quantile geometry. The slice is constructed solely from the frozen point-forecaster residuals
$R^{(h)}_{j,t}=Y^{(h)}_{j,t}-\widehat Y^{(h)}_{j,t}$ and is therefore independent of the subsequent calibration method. Let $\mathcal O^{\mathrm{calib}}_j$ be the calibration-split analogue of $\mathcal O^{\mathrm{test}}_j$.

For each eligible component $j$, we define the all-step tail-growth ratio
\[
\rho_j=
\frac{
q_{0.9}\!\left(\{|R^{(h)}_{j,t}|:(t,h)\in\mathcal O^{\mathrm{test}}_j\}\right)}
{
q_{0.9}\!\left(\{|R^{(h)}_{j,t}|:(t,h)\in\mathcal O^{\mathrm{calib}}_j\}\right)
+\varepsilon},
\]
where $\varepsilon>0$ is a small numerical stabilizer. A component is eligible if it has at least $20$ observed residual--horizon pairs in both the calibration and test segments and if its number of valid test pairs is at least half of the maximum across components. These conditions prevent unstable tail estimates for sparsely observed components.

We define $S^{+}$ as the top decile of eligible components ranked by $\rho_j$. The bottom decile defines $S^{-}$ and represents components with the smallest relative tail growth, which typically corresponds to a reduction in residual scale. Because the slices are defined using the realized test residuals, they are used only as descriptive, ex-post stress diagnostics and never for model selection or hyperparameter tuning. The all-component results remain our primary evaluation.

\subsection{Main results.}

\textcolor{black}{\subsubsection{Synthetic Datasets}}
\label{App:exp_full_synthetic}

\textcolor{black}{\textbf{Heterogeneity.}} We retain the synthetic benchmark's shift severity but make relative shifts common across components. In \emph{None}, components share the AR coefficient, scale, volatility-cycle phase, regime change points and levels, and tail parameters. \emph{Static} additionally retains component-specific fixed scales $A_i$. \emph{Hetero} is the default heterogeneous setting of Tab.~\ref{tab:synth}. Tab.~\ref{tab:syn_het} reports the all-component results.

\begin{table}[h]
\centering
\caption{Synthetic results with and without component heterogeneity (RNN, mean$_{\pm\text{std}}$ over 10 seeds). \emph{Hetero}: the default setting of Tab.~\ref{tab:synth}. \textbf{Bold}: lowest value among methods with $|\Delta$Cov$|\le1$. \textit{Oracle} uses the known generative scale.}
\label{tab:syn_het}
\scriptsize
\setlength{\tabcolsep}{3pt}
\resizebox{\textwidth}{!}{%
\begin{tabular}{llcccccccccccc}
\toprule
 &  & \textit{Oracle} & SCP & NexCP & HopCPT & SPCI & CoRel & ACI & PID & ECI & LQT & COP & \textbf{BaCR} \\
\midrule
\multirow{3}{*}{\rotatebox{90}{None}} 
 & $\Delta$Cov(\%)
 & \textit{$+0.0_{\pm0.0}$}
 & $-4.1_{\pm23.2}$
 & $+0.4_{\pm0.2}$
 & $-2.2_{\pm7.2}$
 & $-4.1_{\pm20.0}$
 & $-0.2_{\pm0.2}$
 & $-0.1_{\pm0.1}$
 & $-2.9_{\pm0.4}$
 & $-0.6_{\pm0.8}$
 & $-0.2_{\pm0.6}$
 & $-0.7_{\pm0.9}$
 & $-0.4_{\pm0.8}$ \\
 & Width$\downarrow$
 & \textit{$1.85_{\pm1.51}$}
 & $1.98_{\pm1.82}$
 & $2.28_{\pm1.85}$
 & $1.83_{\pm1.67}$
 & $1.95_{\pm1.62}$
 & $1.99_{\pm1.49}$
 & $2.23_{\pm1.81}$
 & $2.38_{\pm1.71}$
 & $3.09_{\pm2.40}$
 & $2.76_{\pm2.40}$
 & $2.92_{\pm1.97}$
 & $\mathbf{1.95_{\pm1.49}}$ \\
 & Winkler$\downarrow$
 & \textit{$2.78_{\pm2.25}$}
 & $4.72_{\pm5.83}$
 & $3.62_{\pm2.92}$
 & $4.14_{\pm4.38}$
 & $4.52_{\pm5.41}$
 & $2.88_{\pm2.30}$
 & $3.44_{\pm2.79}$
 & $3.66_{\pm2.61}$
 & $4.34_{\pm3.19}$
 & $4.05_{\pm3.39}$
 & $4.17_{\pm2.77}$
 & $\mathbf{2.85_{\pm2.44}}$ \\
\midrule
\multirow{3}{*}{\rotatebox{90}{Static}} & $\Delta$Cov(\%) & \textit{$+0.0_{\pm0.0}$} & $-4.5_{\pm11.4}$ & $+0.5_{\pm0.3}$ & $-1.9_{\pm6.3}$ & $-4.5_{\pm9.2}$ & $-0.4_{\pm0.3}$ & $-0.1_{\pm0.2}$ & $-2.5_{\pm0.3}$ & $-0.9_{\pm0.6}$ & $+0.0_{\pm0.2}$ & $-1.1_{\pm0.7}$ & $-0.3_{\pm0.4}$ \\
 & Width$\downarrow$ & \textit{$2.28_{\pm0.77}$} & $2.71_{\pm1.45}$ & $2.76_{\pm0.90}$ & $2.47_{\pm0.98}$ & $2.61_{\pm1.14}$ & $2.41_{\pm0.77}$ & $2.71_{\pm0.89}$ & $2.55_{\pm0.85}$ & $3.12_{\pm1.13}$ & $2.65_{\pm0.84}$ & $3.11_{\pm1.19}$ & $\mathbf{2.38_{\pm0.79}}$ \\
 & Winkler$\downarrow$ & \textit{$3.43_{\pm1.15}$} & $5.43_{\pm2.03}$ & $4.30_{\pm1.38}$ & $4.68_{\pm1.48}$ & $5.25_{\pm1.84}$ & $3.66_{\pm1.19}$ & $4.15_{\pm1.36}$ & $3.92_{\pm1.30}$ & $4.41_{\pm1.49}$ & $4.06_{\pm1.33}$ & $4.41_{\pm1.53}$ & $\mathbf{3.56_{\pm1.20}}$ \\
\midrule
\multirow{3}{*}{\rotatebox{90}{Hetero}} & $\Delta$Cov(\%) & \textit{$+0.0_{\pm0.1}$} & $-4.9_{\pm1.4}$ & $+0.5_{\pm0.0}$ & $-0.5_{\pm1.1}$ & $-4.6_{\pm1.2}$ & $-0.6_{\pm0.8}$ & $-0.1_{\pm0.0}$ & $-2.4_{\pm0.1}$ & $-0.7_{\pm0.3}$ & $+0.1_{\pm0.0}$ & $-0.8_{\pm0.0}$ & $-0.4_{\pm0.2}$ \\
 & Width$\downarrow$ & \textit{$2.56_{\pm0.35}$} & $2.99_{\pm0.36}$ & $3.08_{\pm0.41}$ & $2.99_{\pm0.48}$ & $2.98_{\pm0.37}$ & $2.91_{\pm0.36}$ & $3.03_{\pm0.40}$ & $2.88_{\pm0.38}$ & $3.68_{\pm0.86}$ & $2.95_{\pm0.38}$ & $3.42_{\pm0.46}$ & $\mathbf{2.77_{\pm0.34}}$ \\
 & Winkler$\downarrow$ & \textit{$3.91_{\pm0.52}$} & $6.21_{\pm0.74}$ & $4.83_{\pm0.61}$ & $5.21_{\pm0.62}$ & $6.02_{\pm0.72}$ & $4.35_{\pm0.55}$ & $4.69_{\pm0.61}$ & $4.46_{\pm0.58}$ & $5.27_{\pm0.78}$ & $4.57_{\pm0.60}$ & $4.83_{\pm0.64}$ & $\mathbf{4.18_{\pm0.54}}$ \\
\bottomrule
\end{tabular}%
}
\end{table}

Tab.~\ref{tab:syn_het} shows: (1) Without heterogeneous shifts (\emph{None} and \emph{Static}), BaCR stays within the coverage band ($-0.4$ and $-0.3$ pp), with widths close to the oracle (1.95 vs.\ 1.85; 2.38 vs.\ 2.28). (2) SCP, SPCI, HopCPT and PID still fall outside the band, so their failure comes from the shift, not from heterogeneity. (3) BaCR is narrower and has a lower Winkler score than ACI, NexCP and LQT in all three settings. (4) Without heterogeneous shifts, BaCR and CoRel perform similarly (Winkler 2.85 vs.\ 2.88 in \emph{None}), and the gap grows with heterogeneity (3.56 vs.\ 3.66 in \emph{Static} and 4.18 vs.\ 4.35 in \emph{Hetero}). Note that in \emph{None} and \emph{Static} all components share one regime path, so the results vary strongly across seeds, which explains the large standard deviations.

\textcolor{black}{\textbf{Shift severity.}} Keeping the default heterogeneity, we vary the strength $d$ of the volatility regimes: each regime level is $e^{\zeta}$ with $\zeta\sim\mathcal{N}(0,(0.6d)^2)$, so $d=1.6$ is the default setting of Tab.~\ref{tab:synth} and $d=0$ removes the regimes, leaving only the volatility cycle. At $d=0$ no component's scale changes from calibration to test, so $S^+$ is undefined.

\begin{table}[h]
\centering
\caption{Synthetic results under different shift severities $d$ (RNN, mean$_{\pm\text{std}}$ over 10 seeds); $d=1.6$ is the default setting of Tab.~\ref{tab:synth}. \textbf{Bold}: lowest value among methods with $|\Delta$Cov$|\le1$ ($|\Delta$Cov$_{S^+}|\le1$ for $S^+$ rows). \textit{Oracle} uses the known generative scale.}
\label{tab:syn_sev}
\scriptsize
\setlength{\tabcolsep}{3pt}
\resizebox{\textwidth}{!}{%
\begin{tabular}{llcccccccccccc}
\toprule
 &  & \textit{Oracle} & SCP & NexCP & HopCPT & SPCI & CoRel & ACI & PID & ECI & LQT & COP & \textbf{BaCR} \\
\midrule
\multirow{3}{*}{\rotatebox{90}{$d=0$}} & $\Delta$Cov(\%) & \textit{$+0.0_{\pm0.0}$} & $+0.2_{\pm0.1}$ & $+0.5_{\pm0.0}$ & $+0.4_{\pm0.2}$ & $-1.4_{\pm0.1}$ & $-0.6_{\pm1.2}$ & $+0.0_{\pm0.0}$ & $-2.6_{\pm0.1}$ & $-0.6_{\pm0.0}$ & $+0.1_{\pm0.0}$ & $-0.9_{\pm0.0}$ & $-0.3_{\pm0.3}$ \\
 & Width$\downarrow$ & \textit{$2.19_{\pm0.26}$} & $2.59_{\pm0.30}$ & $2.65_{\pm0.30}$ & $2.48_{\pm0.32}$ & $2.52_{\pm0.30}$ & $\mathbf{2.30_{\pm0.27}}$ & $2.60_{\pm0.30}$ & $2.46_{\pm0.28}$ & $3.34_{\pm0.40}$ & $2.54_{\pm0.28}$ & $2.92_{\pm0.34}$ & $2.31_{\pm0.27}$ \\
 & Winkler$\downarrow$ & \textit{$3.33_{\pm0.39}$} & $4.19_{\pm0.47}$ & $4.17_{\pm0.46}$ & $3.98_{\pm0.47}$ & $4.31_{\pm0.48}$ & $3.53_{\pm0.40}$ & $4.04_{\pm0.46}$ & $3.82_{\pm0.43}$ & $4.53_{\pm0.53}$ & $3.91_{\pm0.44}$ & $4.12_{\pm0.48}$ & $\mathbf{3.46_{\pm0.40}}$ \\
\midrule
\multirow{6}{*}{\rotatebox{90}{$d=0.8$}} & $\Delta$Cov(\%) & \textit{$+0.0_{\pm0.1}$} & $-1.8_{\pm0.9}$ & $+0.5_{\pm0.0}$ & $-0.2_{\pm0.5}$ & $-2.5_{\pm0.8}$ & $-0.2_{\pm0.9}$ & $-0.1_{\pm0.0}$ & $-2.6_{\pm0.1}$ & $-0.8_{\pm0.5}$ & $+0.1_{\pm0.0}$ & $-0.8_{\pm0.0}$ & $-0.3_{\pm0.4}$ \\
 & Width$\downarrow$ & \textit{$2.31_{\pm0.30}$} & $2.71_{\pm0.32}$ & $2.80_{\pm0.35}$ & $2.65_{\pm0.36}$ & $2.68_{\pm0.32}$ & $2.55_{\pm0.30}$ & $2.74_{\pm0.35}$ & $2.60_{\pm0.32}$ & $3.37_{\pm0.70}$ & $2.68_{\pm0.32}$ & $3.09_{\pm0.39}$ & $\mathbf{2.47_{\pm0.31}}$ \\
 & Winkler$\downarrow$ & \textit{$3.52_{\pm0.45}$} & $4.84_{\pm0.56}$ & $4.39_{\pm0.53}$ & $4.46_{\pm0.58}$ & $4.87_{\pm0.56}$ & $3.89_{\pm0.47}$ & $4.26_{\pm0.53}$ & $4.04_{\pm0.50}$ & $4.75_{\pm0.67}$ & $4.13_{\pm0.51}$ & $4.36_{\pm0.55}$ & $\mathbf{3.72_{\pm0.47}}$ \\
 & $\Delta$Cov$_{S^+}$(\%) & \textit{$+0.0_{\pm0.2}$} & $-11.7_{\pm2.9}$ & $+0.4_{\pm0.1}$ & $-3.8_{\pm1.2}$ & $-10.2_{\pm2.0}$ & $-2.7_{\pm1.3}$ & $-0.1_{\pm0.0}$ & $-2.9_{\pm0.3}$ & $-0.8_{\pm0.5}$ & $+0.1_{\pm0.0}$ & $-0.9_{\pm0.0}$ & $-0.9_{\pm0.5}$ \\
 & Width$_{S^+}\downarrow$ & \textit{$1.92_{\pm0.59}$} & $1.32_{\pm0.44}$ & $2.34_{\pm0.73}$ & $1.84_{\pm0.57}$ & $1.55_{\pm0.49}$ & $1.74_{\pm0.50}$ & $2.31_{\pm0.71}$ & $2.21_{\pm0.65}$ & $2.87_{\pm1.10}$ & $2.26_{\pm0.64}$ & $2.61_{\pm0.80}$ & $\mathbf{2.01_{\pm0.61}}$ \\
 & Winkler$_{S^+}\downarrow$ & \textit{$2.98_{\pm0.92}$} & $4.77_{\pm1.50}$ & $3.80_{\pm1.16}$ & $4.12_{\pm1.37}$ & $4.62_{\pm1.40}$ & $3.19_{\pm0.97}$ & $3.65_{\pm1.11}$ & $3.48_{\pm1.03}$ & $4.07_{\pm1.32}$ & $3.51_{\pm1.05}$ & $3.73_{\pm1.14}$ & $\mathbf{3.17_{\pm0.96}}$ \\
\midrule
\multirow{6}{*}{\rotatebox{90}{$d=1.6$}} & $\Delta$Cov(\%) & \textit{$+0.0_{\pm0.1}$} & $-4.9_{\pm1.4}$ & $+0.5_{\pm0.0}$ & $-0.5_{\pm1.1}$ & $-4.6_{\pm1.2}$ & $-0.6_{\pm0.8}$ & $-0.1_{\pm0.0}$ & $-2.4_{\pm0.1}$ & $-0.7_{\pm0.3}$ & $+0.1_{\pm0.0}$ & $-0.8_{\pm0.0}$ & $-0.4_{\pm0.2}$ \\
 & Width$\downarrow$ & \textit{$2.56_{\pm0.35}$} & $2.99_{\pm0.36}$ & $3.08_{\pm0.41}$ & $2.99_{\pm0.48}$ & $2.98_{\pm0.37}$ & $2.91_{\pm0.36}$ & $3.03_{\pm0.40}$ & $2.88_{\pm0.38}$ & $3.68_{\pm0.86}$ & $2.95_{\pm0.38}$ & $3.42_{\pm0.46}$ & $\mathbf{2.77_{\pm0.34}}$ \\
 & Winkler$\downarrow$ & \textit{$3.91_{\pm0.52}$} & $6.21_{\pm0.74}$ & $4.83_{\pm0.61}$ & $5.21_{\pm0.62}$ & $6.02_{\pm0.72}$ & $4.35_{\pm0.55}$ & $4.69_{\pm0.61}$ & $4.46_{\pm0.58}$ & $5.27_{\pm0.78}$ & $4.57_{\pm0.60}$ & $4.83_{\pm0.64}$ & $\mathbf{4.18_{\pm0.54}}$ \\
 & $\Delta$Cov$_{S^+}$(\%) & \textit{$+0.0_{\pm0.2}$} & $-21.4_{\pm4.4}$ & $+0.3_{\pm0.1}$ & $-5.7_{\pm2.4}$ & $-17.4_{\pm3.3}$ & $-2.1_{\pm0.8}$ & $-0.1_{\pm0.1}$ & $-2.9_{\pm0.3}$ & $-0.7_{\pm0.3}$ & $+0.1_{\pm0.0}$ & $-0.9_{\pm0.1}$ & $-0.9_{\pm0.3}$ \\
 & Width$_{S^+}\downarrow$ & \textit{$2.22_{\pm0.54}$} & $1.14_{\pm0.48}$ & $2.71_{\pm0.68}$ & $2.23_{\pm0.74}$ & $1.44_{\pm0.52}$ & $2.11_{\pm0.52}$ & $2.69_{\pm0.67}$ & $2.59_{\pm0.62}$ & $3.25_{\pm1.01}$ & $2.61_{\pm0.61}$ & $3.03_{\pm0.73}$ & $\mathbf{2.42_{\pm0.57}}$ \\
 & Winkler$_{S^+}\downarrow$ & \textit{$3.46_{\pm0.84}$} & $6.91_{\pm1.62}$ & $4.41_{\pm1.05}$ & $5.26_{\pm1.37}$ & $6.29_{\pm1.44}$ & $3.81_{\pm0.88}$ & $4.23_{\pm1.02}$ & $4.07_{\pm0.96}$ & $4.74_{\pm1.19}$ & $4.08_{\pm0.97}$ & $4.33_{\pm1.04}$ & $\mathbf{3.75_{\pm0.89}}$ \\
\midrule
\multirow{6}{*}{\rotatebox{90}{$d=2.4$}} & $\Delta$Cov(\%) & \textit{$+0.0_{\pm0.1}$} & $-7.5_{\pm1.8}$ & $+0.5_{\pm0.1}$ & $-2.0_{\pm2.1}$ & $-6.6_{\pm1.4}$ & $-0.2_{\pm0.3}$ & $+0.0_{\pm0.0}$ & $-2.3_{\pm0.1}$ & $-0.8_{\pm0.5}$ & $+0.1_{\pm0.0}$ & $-0.9_{\pm0.3}$ & $-0.1_{\pm0.3}$ \\
 & Width$\downarrow$ & \textit{$2.87_{\pm0.39}$} & $3.36_{\pm0.42}$ & $3.41_{\pm0.45}$ & $3.22_{\pm0.50}$ & $3.35_{\pm0.43}$ & $3.27_{\pm0.40}$ & $3.37_{\pm0.44}$ & $3.23_{\pm0.43}$ & $4.11_{\pm0.99}$ & $3.28_{\pm0.42}$ & $3.76_{\pm0.58}$ & $\mathbf{3.14_{\pm0.40}}$ \\
 & Winkler$\downarrow$ & \textit{$4.38_{\pm0.58}$} & $7.72_{\pm0.92}$ & $5.33_{\pm0.67}$ & $6.37_{\pm1.29}$ & $7.36_{\pm0.88}$ & $4.94_{\pm0.61}$ & $5.20_{\pm0.67}$ & $4.99_{\pm0.64}$ & $5.84_{\pm0.93}$ & $5.08_{\pm0.66}$ & $5.39_{\pm0.72}$ & $\mathbf{4.70_{\pm0.61}}$ \\
 & $\Delta$Cov$_{S^+}$(\%) & \textit{$+0.0_{\pm0.2}$} & $-28.3_{\pm4.0}$ & $+0.3_{\pm0.1}$ & $-10.9_{\pm5.3}$ & $-22.9_{\pm3.4}$ & $-1.6_{\pm0.6}$ & $-0.1_{\pm0.0}$ & $-2.9_{\pm0.3}$ & $-0.8_{\pm0.5}$ & $+0.1_{\pm0.0}$ & $-0.9_{\pm0.4}$ & $-0.8_{\pm0.3}$ \\
 & Width$_{S^+}\downarrow$ & \textit{$2.75_{\pm0.54}$} & $0.99_{\pm0.27}$ & $3.32_{\pm0.65}$ & $2.23_{\pm0.61}$ & $1.38_{\pm0.32}$ & $2.69_{\pm0.49}$ & $3.31_{\pm0.65}$ & $3.20_{\pm0.63}$ & $4.02_{\pm1.08}$ & $3.19_{\pm0.61}$ & $3.67_{\pm0.82}$ & $\mathbf{3.10_{\pm0.56}}$ \\
 & Winkler$_{S^+}\downarrow$ & \textit{$4.26_{\pm0.87}$} & $9.73_{\pm2.04}$ & $5.38_{\pm1.02}$ & $7.73_{\pm2.84}$ & $8.79_{\pm1.82}$ & $4.57_{\pm0.91}$ & $5.19_{\pm1.02}$ & $5.00_{\pm0.97}$ & $5.82_{\pm1.26}$ & $5.03_{\pm0.99}$ & $5.32_{\pm1.06}$ & $\mathbf{4.68_{\pm0.91}}$ \\
\bottomrule
\end{tabular}%
}
\end{table}

Tab.~\ref{tab:syn_sev} shows: BaCR stays within the band at every severity, on all components ($-0.1$ to $-0.4$ pp) and on $S^+$ ($-0.8$ to $-0.9$ pp), and its width grows with the oracle's (2.31 to 3.14 vs.\ 2.19 to 2.87). BaCR is narrower and has a lower Winkler score than ACI, NexCP and LQT at every severity, including $d=0$, where SCP is also valid. On all components, CoRel has a slightly higher Winkler score than BaCR at every severity and is wider for $d>0$ (at $d=0$ the two widths are almost equal, 2.30 vs.\ 2.31), but it under-covers $S^+$ by 1.6 to 2.7 pp at every $d>0$, while BaCR stays within the band and has the lowest $S^+$ Winkler score among coverage-valid methods.

\subsubsection{\textcolor{black}{Heterogeneity of the Real Datasets}}
\label{App:real_het}

Heterogeneity is common in spatiotemporal data. Prior work treats heterogeneity across locations as a central property of traffic data, including LA, BAY and SD~\citep{xu2026cpiri,dong2024heterogeneity}, and the source paper of AIR~\citep{zheng2015forecasting} shows that air quality differs across stations. We also measure it directly on our data. For each component, we build a $90\%$ SCP interval from its own calibration residuals and measure its coverage on the test set. Without distribution shift, every component would be covered at about $90\%$. Tab.~\ref{tab:real_het} reports the distribution of these component-level coverage rates. The components shift differently between calibration and test: some move towards under-coverage and others towards over-coverage, and the gap between the 5th and the 95th percentile is $7$ to $12$ pp on every dataset.

\begin{table}[h]
\centering
\caption{\textcolor{black}{Heterogeneous shifts in the real datasets: percentiles, across components, of the test coverage (\%) of a per-component $90\%$ SCP interval.}}
\label{tab:real_het}
\small
\begin{tabular}{lcccc}
\toprule
Component coverage (\%) & AIR & LA & BAY & SD \\
\midrule
5th percentile & 87.5 & 80.8 & 85.7 & 84.9 \\
25th percentile & 91.4 & 85.4 & 88.6 & 87.2 \\
75th percentile & 95.6 & 90.5 & 91.1 & 90.1 \\
95th percentile & 98.1 & 92.8 & 93.4 & 92.2 \\
\bottomrule
\end{tabular}
\end{table}

\subsubsection{Real Datasets}
\label{App:exp_full_main}

Tab.~\ref{tab:full} reports the complete results under causal multi-step feedback for both backbones and three views: all components, the $S^+$ slice (the top 10\% components with the largest shifts), and the $S^-$ slice (the top 10\% components with the smallest shifts). In addition to the coverage deviation and the Winkler score, it reports the interval width.

\emph{All components.} BaCR remains within the coverage band in all eight dataset--backbone combinations and attains the lowest Winkler score among coverage-acceptable methods in every case. NexCP and LQT are also within the band in all eight cells, but their Winkler scores are 15--42\% and 13--33\% higher than that of BaCR. ACI and CoRel under-cover in all eight cells. In terms of width, BaCR is the narrowest coverage-acceptable method in four cells (AIR and LA). On BAY and SD, SCP, LQT or HopCPT is slightly narrower, but has a higher Winkler score. The conclusions are the same for the two backbones.

\emph{Largest-shift components ($S^+$).} The $S^+$ slice exposes failures that are hidden by the all-component averages. SCP, SPCI, CoRel and ACI fall outside the band in all eight cells. NexCP and LQT remain within the band, but their Winkler scores are 19--53\% and 14--41\% higher than that of BaCR. BaCR is within the band in six cells and has the lowest coverage-acceptable Winkler score in all six. The exceptions are the two BAY cells, where BaCR is just outside the band ($-1.2$ pp) and HopCPT is the best coverage-acceptable method. Even there, BaCR has the lowest Winkler score of all methods.

\emph{Smallest-shift components ($S^-$).} On the least-shifted components, BaCR tends to cover slightly more than the target ($+0.2$ to $+1.1$ pp). It is within the band in six cells and just outside it on BAY ($+1.1$ pp). CoRel is the most efficient method on this slice: it has the lowest coverage-acceptable Winkler score in five cells, and BaCR in the other three. BaCR still has a lower Winkler score than NexCP, ACI and LQT in all eight cells.

Overall, BaCR is within the coverage band in 20 of the 24 dataset--view--backbone cells and attains the lowest coverage-acceptable Winkler score in 17 of them. It also has a lower Winkler score than ACI and LQT in all 24 cells. The remaining cases are BAY on the $S^+$ slice, where BaCR falls just outside the band, and the $S^-$ slice, where CoRel is more efficient.

\begin{table*}[t]
\centering
\caption{\textcolor{black}{Complete real-data results under causal multi-step feedback (both backbones, mean over 10 seeds), including the $S^-$ slice (least-shifted decile). This is the complete version of Tab.~\ref{tab:real}. \textbf{Bold}: lowest value among methods whose coverage deviation on the same view is within $\pm1$ pp.}}
\scriptsize
\setlength{\tabcolsep}{4pt}
\begin{tabular}{lllccccccccccc}
\toprule
 & & & SCP & NexCP & HopCPT & SPCI & CoRel & ACI & PID & ECI & LQT & COP & BaCR \\
\midrule
\multirow{18}{*}{\rotatebox{90}{AIR}} & \multirow{9}{*}{Tr} & $\Delta$Cov & $+3.3$ & $+0.8$ & $+2.3$ & $-1.4$ & $-2.2$ & $-1.2$ & $-0.5$ & $-0.5$ & $-0.1$ & $-0.7$ & $+0.3$ \\
 &  & Width$\downarrow$ & $75.4$ & $66.7$ & $73.7$ & $67.3$ & $54.3$ & $75.0$ & $73.6$ & $110.4$ & $70.9$ & $97.1$ & $\mathbf{62.7}$ \\
 &  & Winkler$\downarrow$ & $111.8$ & $105.3$ & $113.4$ & $118.4$ & $89.7$ & $112.3$ & $108.9$ & $143.2$ & $104.2$ & $130.7$ & $\mathbf{91.4}$ \\
 &  & $\Delta$Cov$_{S^+}$ & $-1.4$ & $+0.7$ & $-0.1$ & $-4.3$ & $-5.7$ & $-1.6$ & $-0.7$ & $-0.5$ & $-0.0$ & $-0.7$ & $-0.6$ \\
 &  & Width$_{S^+}$$\downarrow$ & $53.0$ & $61.5$ & $68.7$ & $54.8$ & $44.7$ & $69.9$ & $67.6$ & $112.7$ & $64.7$ & $95.5$ & $\mathbf{54.4}$ \\
 &  & Winkler$_{S^+}$$\downarrow$ & $110.4$ & $105.5$ & $153.6$ & $116.2$ & $91.0$ & $111.5$ & $106.8$ & $146.4$ & $100.9$ & $131.0$ & $\mathbf{88.7}$ \\
 &  & $\Delta$Cov$_{S^-}$ & $+5.1$ & $+1.0$ & $+3.9$ & $-0.3$ & $-0.6$ & $-0.9$ & $-0.4$ & $-0.5$ & $-0.1$ & $-0.7$ & $+1.0$ \\
 &  & Width$_{S^-}$$\downarrow$ & $112.4$ & $86.9$ & $100.0$ & $96.9$ & $\mathbf{71.5}$ & $98.0$ & $94.7$ & $142.1$ & $89.7$ & $125.6$ & $82.8$ \\
 &  & Winkler$_{S^-}$$\downarrow$ & $147.9$ & $133.0$ & $137.0$ & $154.7$ & $\mathbf{111.4}$ & $143.4$ & $138.0$ & $183.9$ & $132.3$ & $168.0$ & $116.6$ \\
\cmidrule(l){2-14}
 & \multirow{9}{*}{RNN} & $\Delta$Cov & $+3.2$ & $+0.8$ & $+2.5$ & $-1.4$ & $-2.2$ & $-1.2$ & $-0.5$ & $-0.6$ & $-0.1$ & $-0.7$ & $+0.2$ \\
 &  & Width$\downarrow$ & $75.7$ & $66.9$ & $74.8$ & $67.5$ & $54.3$ & $75.0$ & $73.4$ & $110.7$ & $71.0$ & $97.1$ & $\mathbf{63.0}$ \\
 &  & Winkler$\downarrow$ & $111.7$ & $105.2$ & $111.9$ & $118.3$ & $89.6$ & $112.2$ & $108.6$ & $143.4$ & $104.3$ & $130.5$ & $\mathbf{91.6}$ \\
 &  & $\Delta$Cov$_{S^+}$ & $-1.2$ & $+0.8$ & $+0.1$ & $-4.3$ & $-5.5$ & $-1.6$ & $-0.7$ & $-0.5$ & $-0.0$ & $-0.7$ & $-0.7$ \\
 &  & Width$_{S^+}$$\downarrow$ & $50.3$ & $58.2$ & $66.4$ & $51.9$ & $42.7$ & $66.1$ & $64.4$ & $108.5$ & $61.9$ & $91.4$ & $\mathbf{51.6}$ \\
 &  & Winkler$_{S^+}$$\downarrow$ & $105.3$ & $100.4$ & $135.0$ & $110.7$ & $86.5$ & $105.9$ & $101.9$ & $140.5$ & $96.4$ & $124.9$ & $\mathbf{84.4}$ \\
 &  & $\Delta$Cov$_{S^-}$ & $+5.1$ & $+1.0$ & $+4.2$ & $+0.4$ & $-1.0$ & $-0.9$ & $-0.3$ & $-0.5$ & $-0.1$ & $-0.7$ & $+0.9$ \\
 &  & Width$_{S^-}$$\downarrow$ & $121.0$ & $94.2$ & $108.9$ & $104.2$ & $\mathbf{75.9}$ & $106.1$ & $102.1$ & $153.9$ & $96.5$ & $135.7$ & $89.6$ \\
 &  & Winkler$_{S^-}$$\downarrow$ & $159.1$ & $143.2$ & $147.6$ & $165.4$ & $\mathbf{119.6}$ & $155.0$ & $148.5$ & $199.3$ & $142.7$ & $181.6$ & $126.1$ \\
\midrule
\multirow{18}{*}{\rotatebox{90}{LA}} & \multirow{9}{*}{Tr} & $\Delta$Cov & $-2.3$ & $-0.0$ & $-0.1$ & $-5.4$ & $-1.1$ & $-1.9$ & $-0.0$ & $-0.4$ & $-0.2$ & $-0.5$ & $+0.4$ \\
 &  & Width$\downarrow$ & $14.7$ & $18.0$ & $15.6$ & $12.6$ & $14.4$ & $16.7$ & $29.7$ & $19.2$ & $16.7$ & $19.3$ & $\mathbf{15.0}$ \\
 &  & Winkler$\downarrow$ & $32.3$ & $31.7$ & $27.6$ & $34.2$ & $22.6$ & $30.2$ & $41.9$ & $32.0$ & $29.6$ & $32.0$ & $\mathbf{22.4}$ \\
 &  & $\Delta$Cov$_{S^+}$ & $-6.0$ & $-0.3$ & $-1.5$ & $-6.2$ & $-1.5$ & $-2.4$ & $-0.6$ & $-0.2$ & $-0.2$ & $-0.3$ & $-0.1$ \\
 &  & Width$_{S^+}$$\downarrow$ & $12.6$ & $21.1$ & $16.4$ & $13.1$ & $15.3$ & $18.9$ & $52.3$ & $23.1$ & $18.8$ & $23.3$ & $\mathbf{15.7}$ \\
 &  & Winkler$_{S^+}$$\downarrow$ & $41.7$ & $39.7$ & $34.4$ & $42.8$ & $26.5$ & $37.1$ & $67.7$ & $39.9$ & $36.5$ & $40.0$ & $\mathbf{26.0}$ \\
 &  & $\Delta$Cov$_{S^-}$ & $+0.5$ & $+0.0$ & $+1.1$ & $-5.0$ & $-0.3$ & $-1.7$ & $-0.2$ & $-0.6$ & $-0.1$ & $-0.7$ & $+0.8$ \\
 &  & Width$_{S^-}$$\downarrow$ & $14.9$ & $15.0$ & $14.1$ & $11.3$ & $\mathbf{13.1}$ & $14.3$ & $20.9$ & $15.7$ & $14.2$ & $15.8$ & $13.7$ \\
 &  & Winkler$_{S^-}$$\downarrow$ & $25.9$ & $25.7$ & $22.4$ & $27.4$ & $\mathbf{19.4}$ & $24.7$ & $30.6$ & $25.9$ & $24.0$ & $26.0$ & $19.5$ \\
\cmidrule(l){2-14}
 & \multirow{9}{*}{RNN} & $\Delta$Cov & $-2.4$ & $-0.0$ & $-0.4$ & $-5.5$ & $-1.2$ & $-1.9$ & $+0.0$ & $-0.4$ & $-0.2$ & $-0.5$ & $+0.4$ \\
 &  & Width$\downarrow$ & $14.6$ & $18.1$ & $15.5$ & $12.6$ & $14.5$ & $16.7$ & $29.4$ & $19.3$ & $16.8$ & $19.6$ & $\mathbf{15.0}$ \\
 &  & Winkler$\downarrow$ & $32.3$ & $31.7$ & $27.5$ & $34.2$ & $22.7$ & $30.1$ & $41.4$ & $31.9$ & $29.7$ & $32.1$ & $\mathbf{22.4}$ \\
 &  & $\Delta$Cov$_{S^+}$ & $-6.0$ & $-0.2$ & $-1.7$ & $-6.5$ & $-1.7$ & $-2.4$ & $-0.5$ & $-0.2$ & $-0.2$ & $-0.3$ & $-0.2$ \\
 &  & Width$_{S^+}$$\downarrow$ & $13.0$ & $21.6$ & $16.9$ & $13.2$ & $15.7$ & $19.3$ & $49.7$ & $23.6$ & $19.3$ & $24.0$ & $\mathbf{16.1}$ \\
 &  & Winkler$_{S^+}$$\downarrow$ & $42.3$ & $40.3$ & $34.5$ & $43.8$ & $27.1$ & $37.8$ & $65.2$ & $40.6$ & $37.3$ & $40.7$ & $\mathbf{26.5}$ \\
 &  & $\Delta$Cov$_{S^-}$ & $+0.2$ & $+0.1$ & $+0.5$ & $-5.2$ & $-0.6$ & $-1.7$ & $+0.1$ & $-0.5$ & $-0.2$ & $-0.6$ & $+0.8$ \\
 &  & Width$_{S^-}$$\downarrow$ & $14.6$ & $15.2$ & $14.0$ & $11.4$ & $\mathbf{13.3}$ & $14.4$ & $22.3$ & $15.9$ & $14.4$ & $16.1$ & $13.9$ \\
 &  & Winkler$_{S^-}$$\downarrow$ & $26.0$ & $25.8$ & $22.6$ & $27.8$ & $19.9$ & $24.9$ & $32.1$ & $26.0$ & $24.3$ & $26.2$ & $\mathbf{19.8}$ \\
\midrule
\multirow{18}{*}{\rotatebox{90}{BAY}} & \multirow{9}{*}{Tr} & $\Delta$Cov & $-0.6$ & $+0.3$ & $+0.1$ & $-0.5$ & $-1.1$ & $-1.3$ & $-2.1$ & $+1.6$ & $+0.3$ & $+1.6$ & $+0.4$ \\
 &  & Width$\downarrow$ & $7.1$ & $7.4$ & $6.7$ & $6.9$ & $6.3$ & $7.1$ & $19.7$ & $8.4$ & $\mathbf{6.5}$ & $8.4$ & $6.6$ \\
 &  & Winkler$\downarrow$ & $17.1$ & $13.2$ & $10.4$ & $13.7$ & $9.7$ & $11.6$ & $24.8$ & $14.4$ & $11.2$ & $14.4$ & $\mathbf{9.4}$ \\
 &  & $\Delta$Cov$_{S^+}$ & $-2.9$ & $+0.3$ & $-0.8$ & $-2.7$ & $-4.5$ & $-1.3$ & $-2.0$ & $+1.3$ & $+0.2$ & $+1.3$ & $-1.2$ \\
 &  & Width$_{S^+}$$\downarrow$ & $7.7$ & $10.2$ & $\mathbf{8.3}$ & $7.8$ & $7.4$ & $9.4$ & $23.4$ & $11.9$ & $8.6$ & $11.9$ & $8.6$ \\
 &  & Winkler$_{S^+}$$\downarrow$ & $24.6$ & $17.8$ & $\mathbf{14.5}$ & $19.1$ & $13.4$ & $15.7$ & $30.0$ & $19.5$ & $15.2$ & $19.5$ & $12.8$ \\
 &  & $\Delta$Cov$_{S^-}$ & $+1.7$ & $+0.3$ & $+1.0$ & $+1.3$ & $+0.4$ & $-1.3$ & $-0.9$ & $+2.0$ & $+0.3$ & $+1.9$ & $+1.1$ \\
 &  & Width$_{S^-}$$\downarrow$ & $8.0$ & $6.9$ & $6.5$ & $6.7$ & $6.2$ & $6.7$ & $16.3$ & $7.9$ & $\mathbf{6.0}$ & $7.9$ & $6.2$ \\
 &  & Winkler$_{S^-}$$\downarrow$ & $14.8$ & $12.8$ & $10.0$ & $13.3$ & $\mathbf{9.1}$ & $11.2$ & $21.3$ & $14.0$ & $10.7$ & $14.0$ & $8.8$ \\
\cmidrule(l){2-14}
 & \multirow{9}{*}{RNN} & $\Delta$Cov & $-0.4$ & $+0.3$ & $+0.5$ & $-0.4$ & $-1.3$ & $-1.3$ & $-2.2$ & $+1.6$ & $+0.3$ & $+1.6$ & $+0.5$ \\
 &  & Width$\downarrow$ & $\mathbf{6.4}$ & $7.4$ & $6.7$ & $6.5$ & $6.3$ & $7.1$ & $21.0$ & $8.5$ & $6.5$ & $8.5$ & $6.7$ \\
 &  & Winkler$\downarrow$ & $14.3$ & $13.3$ & $10.3$ & $13.8$ & $9.8$ & $11.7$ & $26.0$ & $14.5$ & $11.3$ & $14.5$ & $\mathbf{9.4}$ \\
 &  & $\Delta$Cov$_{S^+}$ & $-2.8$ & $+0.3$ & $-0.5$ & $-2.7$ & $-4.8$ & $-1.3$ & $-1.9$ & $+1.4$ & $+0.2$ & $+1.4$ & $-1.2$ \\
 &  & Width$_{S^+}$$\downarrow$ & $7.7$ & $10.3$ & $\mathbf{8.5}$ & $7.9$ & $7.4$ & $9.5$ & $26.2$ & $12.0$ & $8.6$ & $12.0$ & $8.6$ \\
 &  & Winkler$_{S^+}$$\downarrow$ & $20.1$ & $17.9$ & $\mathbf{14.5}$ & $19.2$ & $13.4$ & $15.7$ & $32.8$ & $19.7$ & $15.2$ & $19.7$ & $12.9$ \\
 &  & $\Delta$Cov$_{S^-}$ & $+1.7$ & $+0.3$ & $+1.5$ & $+1.6$ & $+0.1$ & $-1.3$ & $-0.7$ & $+2.0$ & $+0.3$ & $+2.0$ & $+1.1$ \\
 &  & Width$_{S^-}$$\downarrow$ & $8.4$ & $7.1$ & $7.0$ & $7.0$ & $6.3$ & $6.8$ & $17.5$ & $8.2$ & $\mathbf{6.1}$ & $8.2$ & $6.4$ \\
 &  & Winkler$_{S^-}$$\downarrow$ & $15.5$ & $13.2$ & $10.3$ & $13.7$ & $\mathbf{9.3}$ & $11.5$ & $22.7$ & $14.5$ & $11.1$ & $14.5$ & $9.0$ \\
\midrule
\multirow{18}{*}{\rotatebox{90}{SD}} & \multirow{9}{*}{Tr} & $\Delta$Cov & $-2.4$ & $+0.6$ & $-0.1$ & $-4.4$ & $-2.8$ & $-1.2$ & $-0.1$ & $-0.4$ & $+0.1$ & $-0.4$ & $+0.2$ \\
 &  & Width$\downarrow$ & $96.3$ & $106.9$ & $\mathbf{90.1}$ & $86.9$ & $96.1$ & $103.9$ & $114.0$ & $104.7$ & $99.9$ & $104.7$ & $97.4$ \\
 &  & Winkler$\downarrow$ & $174.9$ & $160.1$ & $132.3$ & $165.0$ & $141.1$ & $161.0$ & $163.2$ & $162.4$ & $148.1$ & $162.4$ & $\mathbf{130.6}$ \\
 &  & $\Delta$Cov$_{S^+}$ & $-4.7$ & $+0.6$ & $-0.4$ & $-5.3$ & $-4.7$ & $-1.3$ & $-0.1$ & $-0.2$ & $+0.1$ & $-0.2$ & $-0.5$ \\
 &  & Width$_{S^+}$$\downarrow$ & $98.4$ & $122.3$ & $111.7$ & $91.6$ & $98.6$ & $116.8$ & $131.7$ & $123.7$ & $111.2$ & $123.6$ & $\mathbf{105.0}$ \\
 &  & Winkler$_{S^+}$$\downarrow$ & $220.6$ & $189.4$ & $153.9$ & $197.4$ & $166.2$ & $188.8$ & $191.5$ & $194.5$ & $171.7$ & $194.4$ & $\mathbf{150.3}$ \\
 &  & $\Delta$Cov$_{S^-}$ & $-1.0$ & $+0.6$ & $-0.6$ & $-5.5$ & $-2.3$ & $-1.2$ & $-0.1$ & $-0.4$ & $+0.1$ & $-0.4$ & $+0.2$ \\
 &  & Width$_{S^-}$$\downarrow$ & $103.4$ & $110.1$ & $\mathbf{92.8}$ & $88.7$ & $100.4$ & $106.4$ & $117.2$ & $106.9$ & $102.2$ & $106.9$ & $100.7$ \\
 &  & Winkler$_{S^-}$$\downarrow$ & $167.0$ & $163.2$ & $150.2$ & $173.3$ & $142.8$ & $163.8$ & $166.7$ & $165.1$ & $150.4$ & $165.1$ & $\mathbf{133.3}$ \\
\cmidrule(l){2-14}
 & \multirow{9}{*}{RNN} & $\Delta$Cov & $-1.5$ & $+0.6$ & $-0.2$ & $-4.8$ & $-2.7$ & $-1.2$ & $-0.1$ & $-0.4$ & $+0.1$ & $-0.4$ & $+0.2$ \\
 &  & Width$\downarrow$ & $97.6$ & $108.6$ & $\mathbf{91.4}$ & $87.5$ & $96.6$ & $105.2$ & $115.3$ & $106.5$ & $101.3$ & $106.5$ & $98.5$ \\
 &  & Winkler$\downarrow$ & $166.0$ & $162.4$ & $134.5$ & $168.8$ & $141.6$ & $163.0$ & $165.1$ & $164.8$ & $150.3$ & $164.8$ & $\mathbf{132.1}$ \\
 &  & $\Delta$Cov$_{S^+}$ & $-3.5$ & $+0.6$ & $-0.6$ & $-5.6$ & $-4.8$ & $-1.3$ & $-0.1$ & $-0.1$ & $+0.1$ & $-0.1$ & $-0.6$ \\
 &  & Width$_{S^+}$$\downarrow$ & $100.5$ & $126.2$ & $\mathbf{104.4}$ & $93.7$ & $100.3$ & $119.8$ & $135.3$ & $127.7$ & $114.5$ & $127.7$ & $107.9$ \\
 &  & Winkler$_{S^+}$$\downarrow$ & $208.0$ & $195.2$ & $158.8$ & $204.7$ & $169.1$ & $194.0$ & $196.9$ & $200.3$ & $177.1$ & $200.3$ & $\mathbf{154.6}$ \\
 &  & $\Delta$Cov$_{S^-}$ & $-0.9$ & $+0.6$ & $-0.7$ & $-5.8$ & $-2.5$ & $-1.2$ & $-0.1$ & $-0.4$ & $+0.1$ & $-0.4$ & $+0.2$ \\
 &  & Width$_{S^-}$$\downarrow$ & $105.8$ & $111.5$ & $\mathbf{94.6}$ & $89.8$ & $100.3$ & $107.8$ & $117.9$ & $108.3$ & $103.7$ & $108.3$ & $102.0$ \\
 &  & Winkler$_{S^-}$$\downarrow$ & $168.2$ & $164.3$ & $154.0$ & $176.2$ & $143.9$ & $165.3$ & $167.5$ & $166.4$ & $152.3$ & $166.4$ & $\mathbf{134.9}$ \\
\bottomrule
\end{tabular}
\label{tab:full}
\end{table*}

\subsubsection{\textcolor{black}{Results by Forecast Horizon}}
\label{App:horizon}

\textcolor{black}{Tab.~\ref{tab:horizon} reports the coverage deviation, the interval width and the Winkler score for AIR ($h=1,2,3$) and LA ($h=1,6,12$), under the causal feedback protocol of Appendix~\ref{App:implementation}. Three observations follow. First, the under-coverage of ACI grows from $0.6$ to $1.9$ pp on AIR and from $0.3$ to $3.5$ pp on LA between the first and last reported horizons, and SPCI and CoRel also fall outside the band at the last horizon on both datasets. PID, ECI, LQT and COP stay within the band at all six reported horizons. Second, beyond the first horizon, BaCR is within the band at all four reported horizons and has the lowest Winkler score among coverage-acceptable methods at each of them. Third, at $h=1$ BaCR over-covers by $1.1$ pp on AIR and $1.3$ pp on LA, although its Winkler score is still the lowest of all methods on both datasets. BaCR uses one recalibration scale per component, shared across horizons, so the expansion driven by the long horizons also widens the short-horizon intervals. With a separate scale per horizon on LA, the deviation at $h=1$ falls from $+1.3$ to $+0.6$ pp, but the deviation at $h=12$ moves from $-0.1$ to $-1.1$ pp. A shared scale therefore trades a mild over-coverage at short horizons for better coverage at long horizons.}

\begin{table}[h]
\centering
\caption{\textcolor{black}{Per-horizon results on AIR and LA under causal multi-step feedback (Transformer, mean over 10 seeds). \textbf{Bold}: lowest value at that horizon among methods with $|\Delta$Cov$|\le1$ pp.}}
\label{tab:horizon}
\scriptsize
\setlength{\tabcolsep}{4pt}
\begin{tabular}{lllccccccccccc}
\toprule
 & $h$ & & SCP & NexCP & HopCPT & SPCI & CoRel & ACI & PID & ECI & LQT & COP & \textbf{BaCR} \\
\midrule
\multirow{9}{*}{\rotatebox{90}{AIR}} & \multirow{3}{*}{1} & $\Delta$Cov(\%) & $+3.3$ & $+1.0$ & $+2.4$ & $+1.4$ & $-1.6$ & $-0.6$ & $-0.6$ & $-0.6$ & $+0.1$ & $-0.8$ & $+1.1$ \\
 & & Width$\downarrow$ & $54.7$ & $47.4$ & $53.5$ & $53.9$ & $41.1$ & $51.8$ & $\mathbf{48.4}$ & $65.0$ & $49.9$ & $57.2$ & $46.9$ \\
 & & Winkler$\downarrow$ & $84.1$ & $78.5$ & $84.3$ & $85.9$ & $68.7$ & $79.5$ & $76.7$ & $90.7$ & $\mathbf{74.5}$ & $83.8$ & $68.3$ \\
\cmidrule(l){2-14}
 & \multirow{3}{*}{2} & $\Delta$Cov(\%) & $+3.2$ & $+0.8$ & $+2.3$ & $-0.7$ & $-2.3$ & $-1.2$ & $-0.5$ & $-0.6$ & $-0.1$ & $-0.7$ & $+0.3$ \\
 & & Width$\downarrow$ & $77.5$ & $68.8$ & $76.1$ & $71.2$ & $55.5$ & $77.2$ & $75.7$ & $110.3$ & $72.6$ & $97.0$ & $\mathbf{64.6}$ \\
 & & Winkler$\downarrow$ & $115.5$ & $108.9$ & $118.2$ & $119.6$ & $92.2$ & $115.4$ & $112.3$ & $144.1$ & $107.1$ & $131.7$ & $\mathbf{94.0}$ \\
\cmidrule(l){2-14}
 & \multirow{3}{*}{3} & $\Delta$Cov(\%) & $+3.3$ & $+0.7$ & $+2.3$ & $-4.9$ & $-2.6$ & $-1.9$ & $-0.5$ & $-0.5$ & $-0.2$ & $-0.6$ & $-0.4$ \\
 & & Width$\downarrow$ & $94.0$ & $83.9$ & $91.6$ & $76.9$ & $66.3$ & $96.0$ & $96.6$ & $155.8$ & $90.0$ & $137.1$ & $\mathbf{76.5}$ \\
 & & Winkler$\downarrow$ & $135.7$ & $128.4$ & $137.6$ & $149.7$ & $108.1$ & $141.8$ & $137.5$ & $194.6$ & $130.9$ & $176.5$ & $\mathbf{111.8}$ \\
\midrule
\multirow{9}{*}{\rotatebox{90}{LA}} & \multirow{3}{*}{1} & $\Delta$Cov(\%) & $-2.3$ & $+0.7$ & $-0.1$ & $-2.2$ & $-0.9$ & $-0.3$ & $-0.7$ & $-0.7$ & $+0.0$ & $-0.7$ & $+1.3$ \\
 & & Width$\downarrow$ & $11.0$ & $12.8$ & $11.8$ & $11.7$ & $11.8$ & $12.0$ & $13.2$ & $11.9$ & $\mathbf{11.6}$ & $11.9$ & $12.1$ \\
 & & Winkler$\downarrow$ & $21.7$ & $20.6$ & $19.7$ & $21.6$ & $\mathbf{17.4}$ & $18.9$ & $21.0$ & $19.8$ & $18.7$ & $19.8$ & $16.5$ \\
\cmidrule(l){2-14}
 & \multirow{3}{*}{6} & $\Delta$Cov(\%) & $-2.2$ & $+0.0$ & $-0.1$ & $-5.5$ & $-1.0$ & $-1.8$ & $-0.1$ & $-0.4$ & $-0.2$ & $-0.5$ & $+0.3$ \\
 & & Width$\downarrow$ & $15.0$ & $18.4$ & $15.9$ & $12.7$ & $\mathbf{14.6}$ & $16.9$ & $26.7$ & $19.1$ & $16.6$ & $19.2$ & $15.2$ \\
 & & Winkler$\downarrow$ & $33.3$ & $32.5$ & $28.4$ & $34.6$ & $22.9$ & $30.4$ & $39.4$ & $32.5$ & $29.9$ & $32.5$ & $\mathbf{22.8}$ \\
\cmidrule(l){2-14}
 & \multirow{3}{*}{12} & $\Delta$Cov(\%) & $-2.3$ & $-0.8$ & $-0.2$ & $-7.7$ & $-1.2$ & $-3.5$ & $+0.7$ & $+0.0$ & $-0.4$ & $-0.1$ & $-0.1$ \\
 & & Width$\downarrow$ & $16.5$ & $20.7$ & $17.4$ & $12.6$ & $15.7$ & $19.4$ & $47.6$ & $24.8$ & $20.3$ & $25.0$ & $\mathbf{16.1}$ \\
 & & Winkler$\downarrow$ & $37.0$ & $37.5$ & $30.7$ & $41.7$ & $25.6$ & $37.4$ & $61.2$ & $39.2$ & $36.4$ & $39.5$ & $\mathbf{25.3}$ \\
\bottomrule
\end{tabular}
\end{table}

\subsection{Ablation Study}\label{App:exp_abla}

\subsubsection{\textcolor{black}{Ablation of the Saturation Coupling}}\label{app:coupling}

\textcolor{black}{Tab.~\ref{tab:ablation_coupling} gives the numbers behind Fig.~\ref{fig:ablation_coupling}, together with the interval widths. All variants are evaluated under causal feedback. The full BaCR is wider than every variant (by $5$--$9\%$ compared with $\lambda=0$ on all components), and this additional width is what restores the coverage. Since the Winkler scores remain almost unchanged, the wider intervals are compensated by smaller misses.}

\begin{table}[h]
\centering
\caption{\textcolor{black}{Ablation of the saturation coupling under causal feedback (Transformer, mean$_{\pm\text{std}}$ over 10 seeds). $\lambda=0$: no penalty. $\kappa=0$: penalty without saturation dependence. \emph{w/o recal.}: tracker only.}}
\label{tab:ablation_coupling}
\scriptsize
\setlength{\tabcolsep}{4pt}
\begin{tabular}{llccccc}
\toprule
 & & BaCR & $\lambda=0$ & $\kappa=0$ & w/o tracker & w/o recal. \\
\midrule
\multirow{6}{*}{\rotatebox{90}{AIR}} & $\Delta$Cov(\%) & $+0.3_{\pm0.2}$ & $-1.3_{\pm0.2}$ & $-1.6_{\pm0.3}$ & $-1.7_{\pm0.7}$ & $-2.1_{\pm0.2}$ \\
 & Width$\downarrow$ & $62.7_{\pm0.5}$ & $58.9_{\pm0.4}$ & $57.6_{\pm0.6}$ & $55.2_{\pm1.4}$ & $56.8_{\pm0.5}$ \\
 & Winkler$\downarrow$ & $91.4_{\pm0.8}$ & $91.0_{\pm0.8}$ & $90.8_{\pm0.8}$ & $89.0_{\pm0.9}$ & $90.6_{\pm0.7}$ \\
 & $\Delta$Cov$_{S^+}$(\%) & $-0.6_{\pm0.3}$ & $-1.5_{\pm0.2}$ & $-3.5_{\pm0.5}$ & $-5.9_{\pm1.1}$ & $-3.6_{\pm0.4}$ \\
 & Width$_{S^+}\downarrow$ & $54.4_{\pm1.3}$ & $52.3_{\pm1.2}$ & $48.3_{\pm1.2}$ & $43.3_{\pm1.4}$ & $47.9_{\pm1.2}$ \\
 & Winkler$_{S^+}\downarrow$ & $88.7_{\pm2.1}$ & $88.6_{\pm2.1}$ & $88.7_{\pm2.1}$ & $89.3_{\pm2.1}$ & $88.9_{\pm2.1}$ \\
\midrule
\multirow{6}{*}{\rotatebox{90}{LA}} & $\Delta$Cov(\%) & $+0.4_{\pm0.1}$ & $-2.1_{\pm0.1}$ & $-2.1_{\pm0.2}$ & $-1.3_{\pm0.4}$ & $-2.4_{\pm0.1}$ \\
 & Width$\downarrow$ & $15.0_{\pm0.3}$ & $13.8_{\pm0.2}$ & $13.5_{\pm0.3}$ & $13.3_{\pm0.4}$ & $13.3_{\pm0.3}$ \\
 & Winkler$\downarrow$ & $22.4_{\pm0.3}$ & $22.5_{\pm0.2}$ & $22.2_{\pm0.2}$ & $21.6_{\pm0.2}$ & $22.3_{\pm0.2}$ \\
 & $\Delta$Cov$_{S^+}$(\%) & $-0.1_{\pm0.2}$ & $-2.3_{\pm0.1}$ & $-2.8_{\pm0.3}$ & $-2.2_{\pm0.5}$ & $-3.0_{\pm0.2}$ \\
 & Width$_{S^+}\downarrow$ & $15.7_{\pm0.5}$ & $14.7_{\pm0.4}$ & $14.0_{\pm0.5}$ & $13.8_{\pm0.5}$ & $13.8_{\pm0.4}$ \\
 & Winkler$_{S^+}\downarrow$ & $26.0_{\pm0.8}$ & $26.2_{\pm0.8}$ & $25.9_{\pm0.8}$ & $25.2_{\pm0.8}$ & $26.0_{\pm0.8}$ \\
\midrule
\multirow{6}{*}{\rotatebox{90}{BAY}} & $\Delta$Cov(\%) & $+0.4_{\pm0.1}$ & $-2.1_{\pm0.1}$ & $-2.3_{\pm0.2}$ & $-2.3_{\pm0.4}$ & $-2.4_{\pm0.1}$ \\
 & Width$\downarrow$ & $6.6_{\pm0.1}$ & $6.1_{\pm0.0}$ & $5.9_{\pm0.1}$ & $5.8_{\pm0.1}$ & $5.8_{\pm0.1}$ \\
 & Winkler$\downarrow$ & $9.4_{\pm0.1}$ & $9.4_{\pm0.1}$ & $9.3_{\pm0.1}$ & $9.2_{\pm0.0}$ & $9.3_{\pm0.1}$ \\
 & $\Delta$Cov$_{S^+}$(\%) & $-1.2_{\pm0.2}$ & $-2.7_{\pm0.1}$ & $-5.4_{\pm0.3}$ & $-8.4_{\pm0.5}$ & $-5.0_{\pm0.2}$ \\
 & Width$_{S^+}\downarrow$ & $8.6_{\pm0.1}$ & $8.3_{\pm0.1}$ & $7.3_{\pm0.1}$ & $6.8_{\pm0.1}$ & $7.1_{\pm0.1}$ \\
 & Winkler$_{S^+}\downarrow$ & $12.8_{\pm0.2}$ & $12.9_{\pm0.1}$ & $12.9_{\pm0.1}$ & $13.3_{\pm0.1}$ & $12.8_{\pm0.2}$ \\
\midrule
\multirow{6}{*}{\rotatebox{90}{SD}} & $\Delta$Cov(\%) & $+0.2_{\pm0.3}$ & $-1.4_{\pm0.1}$ & $-3.1_{\pm0.4}$ & $-3.6_{\pm0.9}$ & $-3.2_{\pm0.4}$ \\
 & Width$\downarrow$ & $97.4_{\pm2.5}$ & $93.1_{\pm1.9}$ & $86.3_{\pm2.5}$ & $82.7_{\pm3.2}$ & $85.2_{\pm2.4}$ \\
 & Winkler$\downarrow$ & $130.6_{\pm2.7}$ & $130.6_{\pm2.7}$ & $130.4_{\pm2.6}$ & $130.6_{\pm2.2}$ & $130.5_{\pm2.5}$ \\
 & $\Delta$Cov$_{S^+}$(\%) & $-0.5_{\pm0.3}$ & $-1.4_{\pm0.1}$ & $-4.2_{\pm0.5}$ & $-5.8_{\pm1.0}$ & $-4.4_{\pm0.5}$ \\
 & Width$_{S^+}\downarrow$ & $105.0_{\pm3.2}$ & $104.4_{\pm2.8}$ & $91.2_{\pm3.0}$ & $85.3_{\pm3.4}$ & $89.7_{\pm2.9}$ \\
 & Winkler$_{S^+}\downarrow$ & $150.3_{\pm4.2}$ & $150.7_{\pm4.1}$ & $152.5_{\pm4.2}$ & $157.6_{\pm4.2}$ & $153.5_{\pm4.2}$ \\
\bottomrule
\end{tabular}
\end{table}

\subsubsection{Ablation Stratified by Local Tail Pressure}\label{app:chi-strata}

\paragraph{Definition.} Let $R_j$ denote the frozen point-forecaster
residuals of Appendix~\ref{App:shift_measure}, and let $\mathcal W_1,\dots,
\mathcal W_K$ partition the test segment along the target-time axis into
consecutive windows of $W$ steps, anchored at the first and last test target.
Using the calibration segment only, set
$c_j=\operatorname{med}(R_j^{\mathrm{calib}})$ and define the outward reference
radii at the two grid levels,
$a^{\mathrm{hi}}_j=q_{q_{\max}}(R_j^{\mathrm{calib}})-c_j$ and
$a^{\mathrm{lo}}_j=c_j-q_{q_{\min}}(R_j^{\mathrm{calib}})$. The
\emph{local tail pressure} of component $j$ in window $k$ is
\begin{equation}
\chi_{j,k}=\max\Big\{\big(q_{1-\alpha/2}(R^{\mathcal W_k}_j)-c_j\big)\big/a^{\mathrm{hi}}_j,\;
\big(c_j-q_{\alpha/2}(R^{\mathcal W_k}_j)\big)\big/a^{\mathrm{lo}}_j\Big\}.
\label{eq:chi}
\end{equation}
Each forecast--horizon pair is assigned to a window by its own target time, so
the five strata $[0,0.6)$, $[0.6,0.8)$, $[0.8,1)$, $[1,1.2)$, $[1.2,\infty)$
partition the evaluated pairs and every method is compared on an identical
support. Metrics are pooled within a seed over valid pairs and averaged with
equal weight across seeds.

\paragraph{Eligibility and support.} A component is included for a given
window when its calibration segment has at least $200$ valid residuals, both
reference radii are strictly positive, and the window itself has at least
$\max(40,\lceil W/5\rceil)$ valid residuals. Window quantiles use one
base-forecast residual per target time, whereas the reported metrics retain
every valid forecast--horizon pair, so all evaluated horizons are included. Between
$98.9\%$ and $100\%$ of valid forecast pairs fall in an eligible
component and window. The main
analysis uses $W=3P$; $W=6P$ and $W=12P$ are reported below as a sensitivity
analysis. The bin edges are the ones used during exploration and are not claimed
to be preregistered.

\paragraph{Interpretation.} $\chi$ compares a window's realised tail
against a fixed calibration reference radius. A value above one means that at
least one side of the window quantile lies outside that radius; it does not
certify that a tracker reached its grid boundary, and a value below one does not
certify that a component is calibrated. Like $S^{+}$, $\chi$ is computed from
realised test residuals and is used only as an ex-post descriptive
stratification, never for model selection or hyperparameter tuning. 

\begin{figure}[h]
    \centering
    \includegraphics[width=\textwidth]{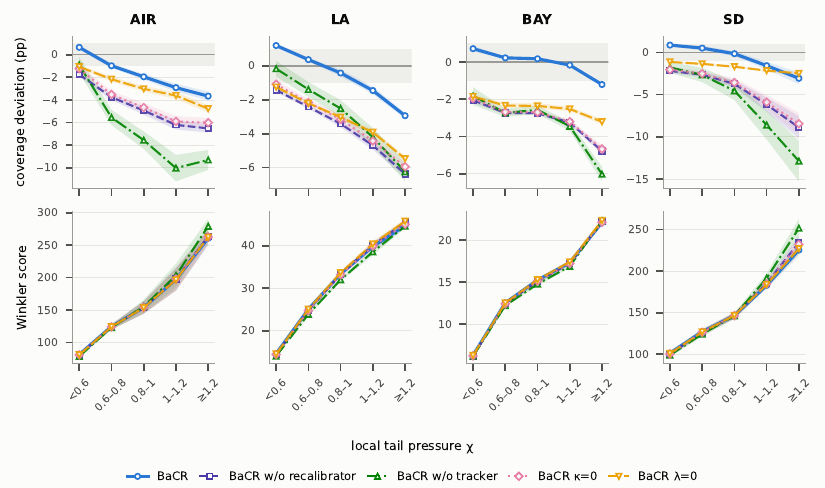}
    \caption{\textcolor{black}{Ablation stratified by local tail pressure $\chi$ under causal feedback (Transformer, 10 seeds). Top: coverage deviation, shaded band $|\Delta\mathrm{Cov}|\le1$ pp. Bottom: Winkler score. Shading is $\pm1$ standard deviation across seeds.}}
    \label{fig:ablation_chi}
\end{figure}

\textcolor{black}{The $S^{+}$ slice asks which components are most affected by shift. Stratifying by $\chi$ asks how the contribution of each mechanism changes with the local pressure it meets, which an average over the whole test segment cannot show. Fig.~\ref{fig:ablation_chi} reports the five configurations of Fig.~\ref{fig:ablation_coupling} across the five strata. The complete model has the highest coverage in every stratum on all four datasets, with one exception in the highest stratum of SD, which is discussed below. Its advantage over the two single-module variants and over $\kappa=0$ grows with $\chi$. In the highest stratum, removing the tracker costs $3.3$ to $9.8$ pp of coverage and removing the recalibrator costs $2.9$ to $5.8$ pp. The $\kappa=0$ variant behaves almost like the variant without the recalibrator, which shows that the recalibrator helps under high pressure mainly through its dependence on saturation.}


\paragraph{Results across strata.} \textcolor{black}{Tab.~\ref{tab:chi-strata-transformer} and Tab.~\ref{tab:chi-strata-rnn} give the full five-stratum breakdown for both backbones. The two backbones agree closely: across the $100$ dataset--stratum--configuration cells, the coverage deviations differ by a median of $0.07$ pp and by more than $0.3$ pp in only seven cells, and the Winkler scores differ by a median of $0.7\%$. The conclusions below therefore hold for both, and we quote the Transformer numbers.}

\textcolor{black}{Every configuration degrades as $\chi$ increases, which is expected, because the stratification is built from the realised tails of the same windows on which coverage is measured. What separates the configurations is the rate. The spread of coverage deviations across the five configurations widens from $2.4$, $2.6$, $2.8$ and $3.1$ pp in the lowest stratum, on AIR, LA, BAY and SD respectively, to $5.6$, $3.4$, $4.8$ and $10.4$ pp in the highest. The complete model moves from $+0.65$, $+1.20$, $+0.72$ and $+0.87$ in the lowest stratum to $-3.66$, $-2.94$, $-1.21$ and $-3.06$ in the highest. The variant without the recalibrator reaches $-6.51$, $-6.38$, $-4.78$ and $-8.88$, and the variant without the tracker reaches $-9.30$, $-6.25$, $-6.02$ and $-12.87$. Removing the tracker is therefore more damaging on AIR, BAY and SD, and the two ablations are comparable on LA. The $\kappa=0$ variant reaches $-6.01$, $-5.95$, $-4.67$ and $-8.45$, which is within $0.5$ pp of the variant without the recalibrator. The $\lambda=0$ variant is closer to the complete model ($-4.78$, $-5.48$, $-3.21$ and $-2.48$).}

\paragraph{Interval scores.} \textcolor{black}{The Winkler entries show that the two modules pay for coverage differently. Adding the tracker lowers the Winkler score in the highest stratum on AIR, BAY and SD (by $6.6\%$, $0.9\%$ and $10.5\%$) and leaves it unchanged on LA ($+0.2\%$). Adding the recalibrator widens the intervals by $11.6\%$, $15.9\%$, $19.1\%$ and $22.2\%$ on AIR, LA, BAY and SD in the highest stratum, and this cost is offset by a fall in the miss penalty of $7.5\%$, $14.7\%$, $19.1\%$ and $29.6\%$. The net effect on the Winkler score is a reduction of $0.4\%$ to $3.8\%$. A nearly constant Winkler score across a recalibrator ablation should therefore not be read as a nearly constant interval width.}

\paragraph{Qualifications.} \textcolor{black}{Three points qualify the picture. First, the complete model still under-covers by $1.2$ to $3.7$ pp in the highest stratum on every dataset, so the two modules reduce the limitation but do not remove it. Second, the advantage over $\lambda=0$ does not grow with the pressure. In the highest stratum of SD, the $\lambda=0$ variant is $0.6$ pp closer to the nominal level than the complete model, and the gain of the complete model over $\lambda=0$ is larger in the lowest stratum than in the highest in most comparisons (Tab.~\ref{tab:chi-window}). Third, in the lowest stratum the complete model over-covers by $0.65$ to $1.20$ pp, while the ablated variants under-cover by $0.2$ to $2.2$ pp. On LA, the variant without the tracker ($-0.16$) is closer to the nominal level than the complete model ($+1.20$), so a signed coverage gain is not automatically a calibration gain.}

\paragraph{Window length.} \textcolor{black}{Tab.~\ref{tab:chi-window} repeats the highest-minus-lowest comparison at $W=3P$, $6P$ and $12P$. For the variants without the tracker, without the recalibrator and with $\kappa=0$, all $72$ entries are positive, so the larger contribution of the two modules and of the saturation dependence under higher local pressure is not an artefact of one window length. For $\lambda=0$, $22$ of the $24$ entries are negative, which confirms the second qualification above. The sample support on AIR is limited, because its test segment is the shortest: its highest stratum holds $63$ to $79$ units per seed at $W=3P$, but only $7$ to $13$ at $6P$ and $0$ to $2$ at $12P$, with one Transformer seed empty at $12P$. We therefore read the window-length check as supported on LA, BAY and SD, and as uninformative on AIR beyond $W=3P$.}

\begin{table}[h]
\centering
\caption{Component ablation by local tail pressure $\chi$ (Transformer backbone, causal feedback, $W=3P$, 10 seeds). Each cell is $\Delta$Cov (pp) / Winkler score. \emph{Cells} is the per-seed number of component--window units in the stratum, reported as a range over seeds. $\kappa=0$ keeps the $\lambda(\log s)^2$ penalty with the anchor target set to $s=1$; $\lambda=0$ removes the anchor term.}
\label{tab:chi-strata-transformer}
\scriptsize
\setlength{\tabcolsep}{4pt}
\begin{tabular}{llccccc}
\toprule
 & & $<\!0.6$ & $0.6$--$0.8$ & $0.8$--$1$ & $1$--$1.2$ & $\ge\!1.2$ \\
\midrule
\multirow{6}{*}{\rotatebox{90}{AIR}} & Cells & 5679--5743 & 562--625 & 179--221 & 63--73 & 63--72 \\
 & BaCR w/o tracker & $-0.91$ / $78.8$ & $-5.55$ / $123.3$ & $-7.55$ / $155.6$ & $-10.03$ / $203.3$ & $-9.30$ / $279.2$ \\
 & BaCR w/o recalibrator & $-1.75$ / $80.9$ & $-3.76$ / $124.3$ & $-4.94$ / $154.0$ & $-6.21$ / $198.0$ & $-6.51$ / $263.6$ \\
 & BaCR $\kappa=0$ & $-1.24$ / $81.1$ & $-3.51$ / $124.3$ & $-4.68$ / $154.1$ & $-5.89$ / $197.9$ & $-6.01$ / $262.6$ \\
 & BaCR $\lambda=0$ & $-1.07$ / $81.3$ & $-2.16$ / $124.5$ & $-3.02$ / $153.7$ & $-3.61$ / $196.7$ & $-4.78$ / $262.3$ \\
 & \textbf{BaCR} & $+0.65$ / $81.7$ & $-0.98$ / $124.7$ & $-1.95$ / $154.1$ & $-2.91$ / $197.1$ & $-3.66$ / $260.8$ \\
\midrule
\multirow{6}{*}{\rotatebox{90}{LA}} & Cells & 6816--6919 & 1831--1965 & 1815--1894 & 849--908 & 454--513 \\
 & BaCR w/o tracker & $-0.16$ / $14.0$ & $-1.39$ / $23.9$ & $-2.52$ / $32.0$ & $-4.20$ / $38.6$ & $-6.25$ / $44.6$ \\
 & BaCR w/o recalibrator & $-1.43$ / $14.4$ & $-2.42$ / $24.8$ & $-3.42$ / $33.3$ & $-4.70$ / $40.2$ & $-6.38$ / $45.6$ \\
 & BaCR $\kappa=0$ & $-1.09$ / $14.4$ & $-2.16$ / $24.7$ & $-3.16$ / $33.2$ & $-4.43$ / $39.9$ & $-5.95$ / $45.1$ \\
 & BaCR $\lambda=0$ & $-1.25$ / $14.5$ & $-2.20$ / $25.1$ & $-3.03$ / $33.7$ & $-3.92$ / $40.4$ & $-5.48$ / $45.8$ \\
 & \textbf{BaCR} & $+1.20$ / $14.6$ & $+0.37$ / $25.1$ & $-0.42$ / $33.4$ & $-1.45$ / $39.9$ & $-2.94$ / $44.7$ \\
\midrule
\multirow{6}{*}{\rotatebox{90}{BAY}} & Cells & 21319--21804 & 3264--3551 & 2838--3192 & 1639--1702 & 1887--1970 \\
 & BaCR w/o tracker & $-1.83$ / $6.2$ & $-2.73$ / $12.2$ & $-2.57$ / $14.8$ & $-3.45$ / $16.9$ & $-6.02$ / $22.3$ \\
 & BaCR w/o recalibrator & $-2.05$ / $6.2$ & $-2.74$ / $12.4$ & $-2.75$ / $15.1$ & $-3.26$ / $17.2$ & $-4.78$ / $22.2$ \\
 & BaCR $\kappa=0$ & $-1.95$ / $6.2$ & $-2.68$ / $12.4$ & $-2.70$ / $15.1$ & $-3.20$ / $17.2$ & $-4.67$ / $22.1$ \\
 & BaCR $\lambda=0$ & $-1.86$ / $6.3$ & $-2.34$ / $12.5$ & $-2.36$ / $15.3$ & $-2.52$ / $17.4$ & $-3.21$ / $22.3$ \\
 & \textbf{BaCR} & $+0.72$ / $6.3$ & $+0.22$ / $12.5$ & $+0.17$ / $15.2$ & $-0.17$ / $17.3$ & $-1.21$ / $22.1$ \\
\midrule
\multirow{6}{*}{\rotatebox{90}{SD}} & Cells & 13813--15677 & 16094--16903 & 8265--9285 & 2493--2704 & 2149--2637 \\
 & BaCR w/o tracker & $-1.76$ / $98.9$ & $-2.66$ / $124.3$ & $-4.54$ / $146.4$ & $-8.60$ / $191.6$ & $-12.87$ / $251.8$ \\
 & BaCR w/o recalibrator & $-2.19$ / $100.2$ & $-2.63$ / $126.3$ & $-3.72$ / $146.6$ & $-6.18$ / $185.6$ & $-8.88$ / $234.4$ \\
 & BaCR $\kappa=0$ & $-2.04$ / $100.3$ & $-2.50$ / $126.3$ & $-3.57$ / $146.4$ & $-5.90$ / $184.9$ & $-8.45$ / $232.2$ \\
 & BaCR $\lambda=0$ & $-1.12$ / $101.0$ & $-1.35$ / $127.0$ & $-1.69$ / $146.7$ & $-2.15$ / $183.9$ & $-2.48$ / $227.1$ \\
 & \textbf{BaCR} & $+0.87$ / $101.4$ & $+0.52$ / $127.1$ & $-0.15$ / $146.5$ & $-1.57$ / $182.9$ & $-3.06$ / $225.4$ \\
\bottomrule
\end{tabular}
\end{table}

\begin{table}[h]
\centering
\caption{Component ablation by local tail pressure $\chi$ (RNN backbone, causal feedback, $W=3P$, 10 seeds). Each cell is $\Delta$Cov (pp) / Winkler score. \emph{Cells} is the per-seed number of component--window units in the stratum, reported as a range over seeds. $\kappa=0$ keeps the $\lambda(\log s)^2$ penalty with the anchor target set to $s=1$; $\lambda=0$ removes the anchor term.}
\label{tab:chi-strata-rnn}
\scriptsize
\setlength{\tabcolsep}{4pt}
\begin{tabular}{llccccc}
\toprule
 & & $<\!0.6$ & $0.6$--$0.8$ & $0.8$--$1$ & $1$--$1.2$ & $\ge\!1.2$ \\
\midrule
\multirow{6}{*}{\rotatebox{90}{AIR}} & Cells & 5674--5725 & 584--621 & 181--205 & 61--81 & 68--79 \\
 & BaCR w/o tracker & $-1.42$ / $79.2$ & $-5.86$ / $121.1$ & $-7.97$ / $157.6$ & $-9.92$ / $183.3$ & $-9.57$ / $279.2$ \\
 & BaCR w/o recalibrator & $-1.87$ / $81.3$ & $-3.79$ / $122.0$ & $-4.97$ / $155.5$ & $-6.05$ / $178.7$ & $-6.62$ / $263.5$ \\
 & BaCR $\kappa=0$ & $-1.41$ / $81.5$ & $-3.61$ / $122.1$ & $-4.76$ / $155.7$ & $-5.74$ / $178.7$ & $-6.26$ / $262.7$ \\
 & BaCR $\lambda=0$ & $-1.10$ / $81.8$ & $-2.16$ / $122.3$ & $-3.05$ / $155.4$ & $-3.46$ / $177.8$ & $-4.91$ / $262.8$ \\
 & \textbf{BaCR} & $+0.55$ / $82.2$ & $-1.06$ / $122.5$ & $-2.07$ / $155.8$ & $-2.70$ / $178.0$ & $-3.86$ / $260.7$ \\
\midrule
\multirow{6}{*}{\rotatebox{90}{LA}} & Cells & 6792--6865 & 1859--1941 & 1833--1952 & 872--922 & 468--521 \\
 & BaCR w/o tracker & $-0.27$ / $14.0$ & $-1.35$ / $23.9$ & $-2.49$ / $31.8$ & $-4.31$ / $38.9$ & $-6.35$ / $44.6$ \\
 & BaCR w/o recalibrator & $-1.46$ / $14.3$ & $-2.40$ / $24.8$ & $-3.41$ / $33.1$ & $-4.81$ / $40.5$ & $-6.48$ / $45.5$ \\
 & BaCR $\kappa=0$ & $-1.14$ / $14.3$ & $-2.12$ / $24.7$ & $-3.15$ / $33.0$ & $-4.57$ / $40.3$ & $-5.99$ / $45.0$ \\
 & BaCR $\lambda=0$ & $-1.30$ / $14.5$ & $-2.21$ / $25.0$ & $-3.06$ / $33.5$ & $-4.17$ / $40.9$ & $-5.37$ / $45.6$ \\
 & \textbf{BaCR} & $+1.17$ / $14.6$ & $+0.40$ / $25.0$ & $-0.40$ / $33.2$ & $-1.54$ / $40.2$ & $-2.88$ / $44.5$ \\
\midrule
\multirow{6}{*}{\rotatebox{90}{BAY}} & Cells & 21470--21708 & 3267--3466 & 2869--3066 & 1663--1736 & 1901--1957 \\
 & BaCR w/o tracker & $-1.59$ / $6.2$ & $-2.56$ / $12.3$ & $-2.51$ / $14.7$ & $-3.35$ / $16.8$ & $-6.07$ / $22.4$ \\
 & BaCR w/o recalibrator & $-2.01$ / $6.2$ & $-2.74$ / $12.5$ & $-2.77$ / $15.0$ & $-3.26$ / $17.1$ & $-4.85$ / $22.3$ \\
 & BaCR $\kappa=0$ & $-1.88$ / $6.2$ & $-2.64$ / $12.5$ & $-2.70$ / $15.0$ & $-3.16$ / $17.1$ & $-4.69$ / $22.3$ \\
 & BaCR $\lambda=0$ & $-1.81$ / $6.3$ & $-2.32$ / $12.6$ & $-2.36$ / $15.2$ & $-2.56$ / $17.3$ & $-3.16$ / $22.5$ \\
 & \textbf{BaCR} & $+0.75$ / $6.3$ & $+0.22$ / $12.6$ & $+0.16$ / $15.1$ & $-0.16$ / $17.2$ & $-1.23$ / $22.2$ \\
\midrule
\multirow{6}{*}{\rotatebox{90}{SD}} & Cells & 14715--16175 & 15644--16513 & 8000--8675 & 2458--2731 & 2275--2576 \\
 & BaCR w/o tracker & $-1.52$ / $99.6$ & $-2.62$ / $125.8$ & $-4.67$ / $150.6$ & $-8.23$ / $192.8$ & $-11.95$ / $250.1$ \\
 & BaCR w/o recalibrator & $-2.17$ / $101.3$ & $-2.71$ / $128.1$ & $-3.88$ / $150.9$ & $-6.05$ / $187.8$ & $-8.48$ / $235.0$ \\
 & BaCR $\kappa=0$ & $-1.99$ / $101.3$ & $-2.56$ / $128.0$ & $-3.71$ / $150.8$ & $-5.77$ / $187.4$ & $-8.02$ / $233.5$ \\
 & BaCR $\lambda=0$ & $-1.15$ / $102.0$ & $-1.44$ / $128.6$ & $-1.77$ / $151.0$ & $-2.18$ / $186.5$ & $-2.52$ / $229.3$ \\
 & \textbf{BaCR} & $+0.88$ / $102.4$ & $+0.46$ / $128.8$ & $-0.24$ / $150.7$ & $-1.49$ / $185.5$ & $-2.84$ / $227.6$ \\
\bottomrule
\end{tabular}
\end{table}

\begin{table}[h]
\centering
\caption{Window-length sensitivity. Each entry is the coverage advantage of the complete model over the named ablation in the highest $\chi$ stratum minus the same quantity in the lowest, in percentage points (10 seeds, mean$\pm$std). AIR at $W=6P$ and $W=12P$ has too few units in the highest stratum to support the comparison (7--13 and 0--2 per seed; one Transformer seed is empty).}
\label{tab:chi-window}
\scriptsize
\begin{tabular}{llccc}
\toprule
 & & $W=3P$ & $W=6P$ & $W=12P$ \\
\midrule
\multirow{16}{*}{\rotatebox{90}{Transformer}} & w/o tracker (AIR) & $+4.08\pm0.43$ & $+6.49\pm0.99$ & $+2.59\pm1.19$ \\
 & w/o recalibrator (AIR) & $+0.45\pm0.17$ & $+1.78\pm0.44$ & $+0.43\pm0.41$ \\
 & $\kappa=0$ (AIR) & $+0.46\pm0.17$ & $+1.82\pm0.44$ & $+0.37\pm0.50$ \\
 & $\lambda=0$ (AIR) & $-0.60\pm0.18$ & $-2.09\pm0.40$ & $-1.68\pm0.28$ \\
 & w/o tracker (LA) & $+1.94\pm0.28$ & $+2.32\pm0.39$ & $+3.20\pm0.31$ \\
 & w/o recalibrator (LA) & $+0.81\pm0.09$ & $+0.67\pm0.24$ & $+0.33\pm0.19$ \\
 & $\kappa=0$ (LA) & $+0.72\pm0.09$ & $+0.76\pm0.15$ & $+0.96\pm0.14$ \\
 & $\lambda=0$ (LA) & $+0.09\pm0.14$ & $-0.82\pm0.24$ & $-2.00\pm0.32$ \\
 & w/o tracker (BAY) & $+2.27\pm0.32$ & $+4.65\pm0.36$ & $+7.39\pm0.73$ \\
 & w/o recalibrator (BAY) & $+0.81\pm0.09$ & $+0.93\pm0.13$ & $+1.51\pm0.22$ \\
 & $\kappa=0$ (BAY) & $+0.79\pm0.11$ & $+1.57\pm0.16$ & $+2.56\pm0.34$ \\
 & $\lambda=0$ (BAY) & $-0.57\pm0.05$ & $-1.50\pm0.13$ & $-2.13\pm0.24$ \\
 & w/o tracker (SD) & $+7.17\pm1.36$ & $+7.33\pm1.61$ & $+5.86\pm1.39$ \\
 & w/o recalibrator (SD) & $+2.76\pm0.61$ & $+2.97\pm0.74$ & $+2.51\pm0.63$ \\
 & $\kappa=0$ (SD) & $+2.48\pm0.51$ & $+2.73\pm0.61$ & $+2.22\pm0.50$ \\
 & $\lambda=0$ (SD) & $-2.58\pm0.44$ & $-2.99\pm0.55$ & $-2.35\pm0.44$ \\
\midrule
\multirow{16}{*}{\rotatebox{90}{RNN}} & w/o tracker (AIR) & $+3.73\pm0.52$ & $+6.02\pm1.44$ & $+2.19\pm1.06$ \\
 & w/o recalibrator (AIR) & $+0.34\pm0.25$ & $+1.82\pm0.47$ & $+0.41\pm0.48$ \\
 & $\kappa=0$ (AIR) & $+0.45\pm0.20$ & $+1.67\pm0.38$ & $+0.16\pm0.58$ \\
 & $\lambda=0$ (AIR) & $-0.60\pm0.19$ & $-1.97\pm0.21$ & $-1.92\pm0.52$ \\
 & w/o tracker (LA) & $+2.03\pm0.25$ & $+2.42\pm0.18$ & $+3.09\pm0.27$ \\
 & w/o recalibrator (LA) & $+0.97\pm0.11$ & $+1.01\pm0.26$ & $+0.47\pm0.12$ \\
 & $\kappa=0$ (LA) & $+0.80\pm0.09$ & $+0.82\pm0.09$ & $+1.02\pm0.19$ \\
 & $\lambda=0$ (LA) & $+0.01\pm0.05$ & $-0.79\pm0.16$ & $-1.81\pm0.32$ \\
 & w/o tracker (BAY) & $+2.50\pm0.36$ & $+4.73\pm0.39$ & $+7.81\pm0.99$ \\
 & w/o recalibrator (BAY) & $+0.86\pm0.10$ & $+0.96\pm0.16$ & $+1.55\pm0.29$ \\
 & $\kappa=0$ (BAY) & $+0.83\pm0.10$ & $+1.56\pm0.14$ & $+2.69\pm0.41$ \\
 & $\lambda=0$ (BAY) & $-0.63\pm0.04$ & $-1.57\pm0.14$ & $-2.20\pm0.21$ \\
 & w/o tracker (SD) & $+6.72\pm0.86$ & $+6.68\pm1.10$ & $+5.31\pm0.82$ \\
 & w/o recalibrator (SD) & $+2.59\pm0.39$ & $+2.74\pm0.49$ & $+2.30\pm0.39$ \\
 & $\kappa=0$ (SD) & $+2.31\pm0.31$ & $+2.48\pm0.41$ & $+2.04\pm0.30$ \\
 & $\lambda=0$ (SD) & $-2.35\pm0.21$ & $-2.73\pm0.28$ & $-2.16\pm0.25$ \\
\bottomrule
\end{tabular}
\end{table}

\subsubsection{Saturation Signal Analysis}
\label{App:mechanism-diagnostics}

We use two experiments to examine whether saturation behaves
as intended. The first uses synthetic data, where the true conditional residual quantiles are known, to isolate the effect of insufficient tail reach. The second uses BAY to test whether changing only the anchor gain produces the intended response in the real-data pipeline.

For the synthetic diagnostic, we run the quantile-level tracker with the recalibrator disabled. Exact conditional quantiles provide a well-specified reference. We then deliberately narrow the oracle quantile geometry while leaving the residual stream unchanged, creating a controlled shortage of value-space tail reach.

Tab.~\ref{tab:mechanism-oracle} shows a clear pattern. Even with exact quantiles, binary feedback produces temporary tracker displacements and therefore a nonzero saturation baseline. Nevertheless, boundary clipping remains rare and coverage stays close to the target. As the quantile estimates is narrowed, the tracker spends more time near its grid boundaries, widening clips become more frequent, and coverage deteriorates. In the most severely narrowed setting, the widening clip term accounts for nearly all of the observed coverage deficit, while the decomposition in Theorem~\ref{thm:coverage-decomp} holds to numerical precision. This supports the intended distinction: realized clip mass is the direct ex-post coverage certificate, whereas saturation is the operational signal indicating that the available quantile geometry is under strain.

\begin{table*}[t]
\centering
\caption{Controlled diagnostics using the exact conditional residual quantiles of the synthetic generator (seed $0$). Tail-reach deficiencies are introduced by multiplying the oracle quantile geometry by the reported factor. The adverse clip term is $100(1-\alpha/2)\bar\pi^{\mathrm{wid}}$ in percentage points.}
\small
\begin{tabular}{lccccc}
\toprule
Quantile geometry
& Mean saturation
& 90th pct.
& Coverage
& $\bar\pi^{\mathrm{wid}}$
& Adverse clip term \\
\midrule
Exact
& 0.359 & 0.658 & 89.60\% & 0.0057 & 0.54 pp \\
$0.7\times$ oracle
& 0.709 & 0.848 & 86.16\% & 0.038 & 3.61 pp \\
$0.5\times$ oracle
& 0.857 & 0.918 & 79.52\% & 0.109 & 10.36 pp \\
\bottomrule
\end{tabular}
\label{tab:mechanism-oracle}
\end{table*}

\begin{figure*}[t]
    \centering
    \includegraphics[width=0.95\linewidth]
    {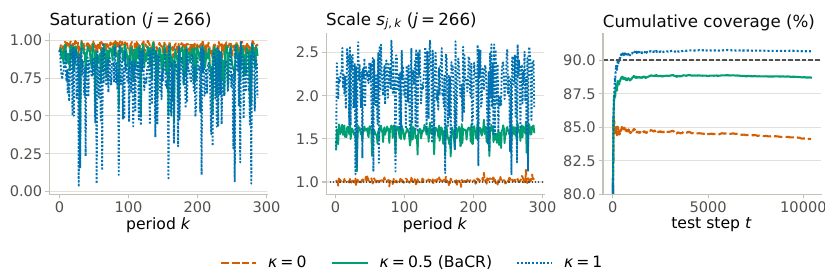}
    \caption{Paired saturation-gain diagnostic on BAY using the Transformer backbone \textcolor{black}{under causal feedback (seed $0$)}. The first two panels show period-wise saturation and affine scale for the component with the largest frozen-geometry tail excess ($j=266$); the third shows cumulative coverage on the fixed top-decile tail-excess slice. Only $\kappa$ changes across the three runs.}
    \label{fig:mechanism-bay-kappa}
\end{figure*}

\textcolor{black}{For the real-data diagnostic, we run the BAY dataset three times under causal feedback while changing only $\kappa\in\{0,0.5,1\}$. Setting $\kappa=0$ removes the saturation dependence of the anchor but leaves the pinball-based recalibration active. The same high-tail-excess component and the same top-decile tail-excess slice are used in all three runs. Fig.~\ref{fig:mechanism-bay-kappa} shows a consistent directional response. A larger $\kappa$ produces a greater value-space expansion: the mean scale of the selected component is $1.02$, $1.56$ and $2.12$ for $\kappa=0$, $0.5$ and $1$. At the same time, its mean saturation falls from $0.96$ to $0.88$ and $0.74$, and the coverage on the fixed slice rises from $84.1\%$ to $88.7\%$ and $90.7\%$, while the mean interval width on this slice grows from $7.3$ to $8.7$ and $9.8$. With $\kappa=0$ the scale stays close to one, so in this run the scale expansion is driven mainly by the saturation anchor. On all components, the coverage is $87.5\%$, $90.3\%$ and $91.9\%$, so the default $\kappa=0.5$ is the closest to the nominal level and $\kappa=1$ over-covers.} As this is a single-seed diagnostic, it is intended to illustrate the mechanism rather than serve as an additional performance comparison.

\subsection{Sensitivity Analysis}
\label{App:sens}

We examine the key online-calibration hyperparameters of BaCR around the common default configuration
$(\eta,P,B,\lambda,\kappa)=(0.03,36,128,1,0.5)$. We sweep $\eta\in\{0.01,0.03,0.05,0.1,0.5\}$, $P\in\{12,24,36,72\}$, $B\in\{32,64,128,256\}$, $\lambda\in\{0,1,2\}$, $\kappa\in\{0,0.25,0.5,1,2\}$, and target coverage in $\{0.80,0.90,0.95\}$. All experiments use the Transformer backbone on the four real datasets and reuse the same frozen point forecaster and residual quantile model as the main experiments; only the online BaCR stage is rerun. We vary one parameter at a time, except for the full $\eta\times P$ cross, and report both coverage deviation and Winkler score over all components and the $S^+$ slice. Results are averaged over the same ten seeds as the main experiments.

\begin{figure*}[t]
    \centering
    \includegraphics[width=0.98\linewidth]{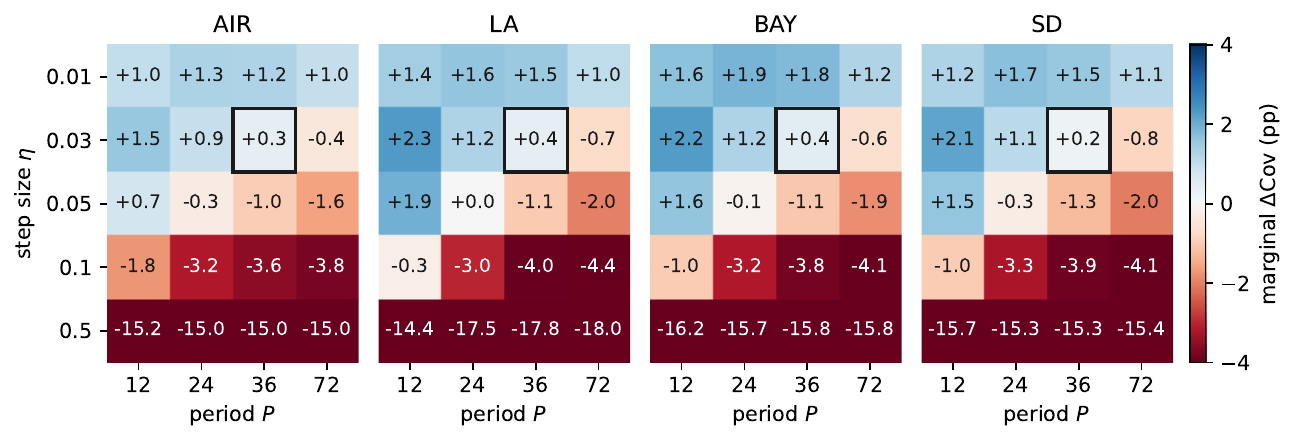}
    \caption{Marginal $\Delta$Cov (points, target $90\%$) over the $\eta\times P$ cross (Transformer, 10 seeds), one panel per dataset. Cell text gives exact values; the color scale diverges around $0$ and is clipped at $\pm4$; the boxed cell is the default configuration. \textcolor{black}{Under causal feedback, coverage stays within about $2$ pp of the target for $\eta\in\{0.01,0.03\}$ over the full tested range of $P$.}}
    \label{fig:sens-etaP}
\end{figure*}

\begin{figure*}[t]
    \centering
    \includegraphics[width=0.98\linewidth]{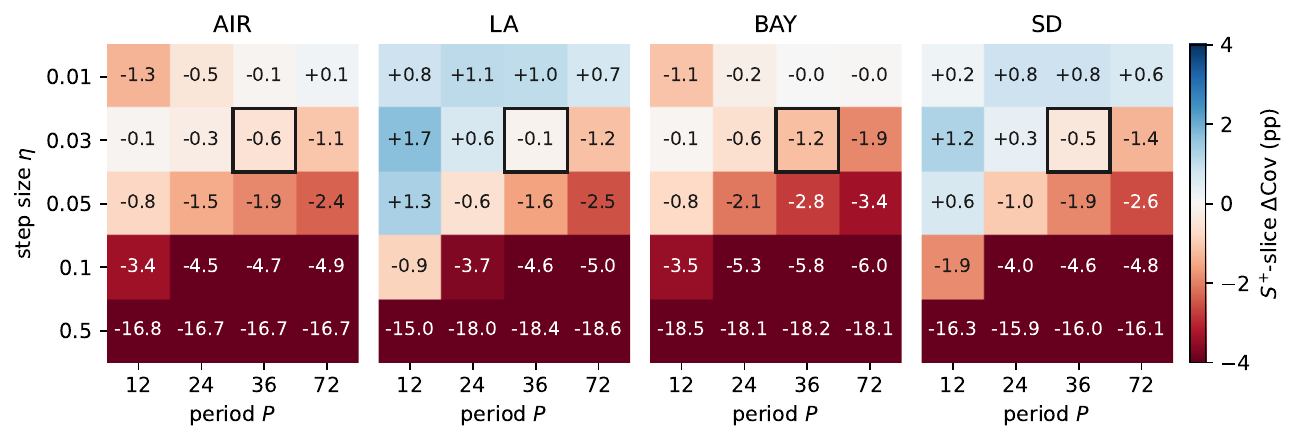}
    \caption{As Figure~\ref{fig:sens-etaP}, for the $S^{+}$ shift slice. \textcolor{black}{The stable region and the $\eta=0.5$ collapse have the same geometry as the marginal view. Within the stable region, the $S^{+}$ cells sit below their marginal counterparts (by up to $2.7$ pp, BAY the most), consistent with the residual $S^{+}$ gaps of the main results.}}
    \label{fig:sens-etaP-splus}
\end{figure*}

\begin{figure*}[t]
    \centering
    \includegraphics[width=0.98\linewidth]{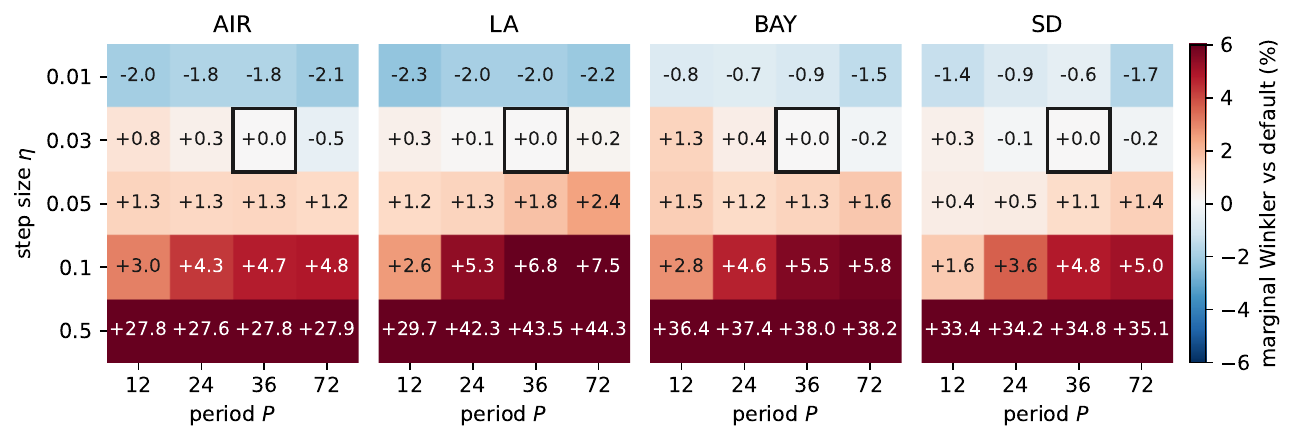}
    \caption{Efficiency companion to Fig.~\ref{fig:sens-etaP}: marginal Winkler score over the $\eta\times P$ cross, reported as the percentage change relative to each dataset's default cell (Transformer, 10 seeds; red denotes a higher, worse score). \textcolor{black}{The Winkler score increases with $\eta$, moderately up to $\eta=0.1$ and sharply at $\eta=0.5$, where the coverage collapses.}}
    \label{fig:sens-etaP-winkler}
\end{figure*}

\begin{figure*}[t]
    \centering
    \includegraphics[width=0.98\linewidth]{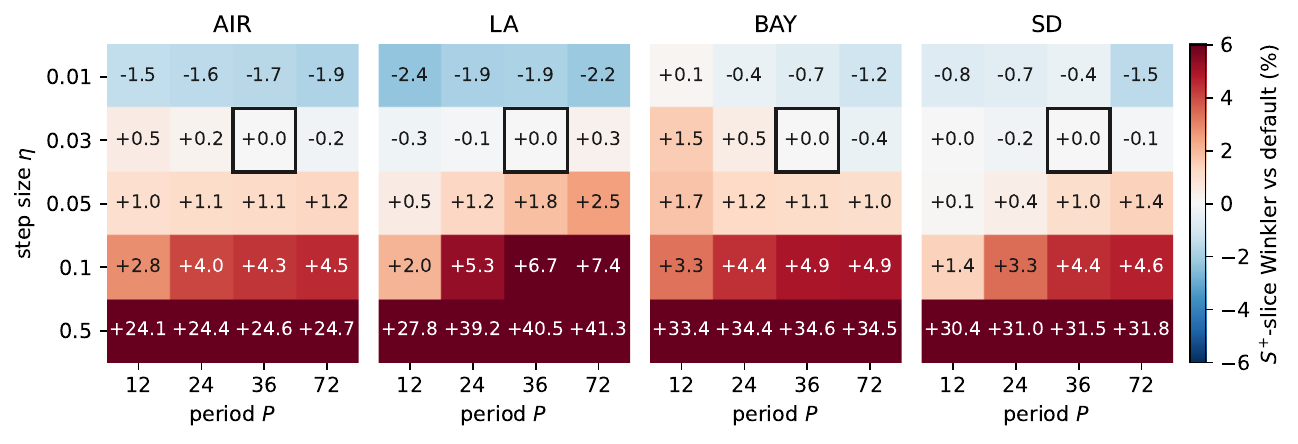}
    \caption{As Fig.~\ref{fig:sens-etaP-winkler}, for the $S^{+}$ slice (\% change relative to each dataset's default-cell $S^{+}$ Winkler score).}
    \label{fig:sens-etaP-winkler-splus}
\end{figure*}

\paragraph{Step size $\eta$ and period $P$.}
\textcolor{black}{Fig.~\ref{fig:sens-etaP} and Fig.~\ref{fig:sens-etaP-splus} show a region of stable coverage. For $\eta\in\{0.01,0.03\}$, the marginal coverage deviation stays between $-0.8$ and $+2.3$ pp over the six-fold range $P\in[12,72]$. At the default $\eta=0.03$, a longer period lowers the coverage, from $+1.5$ to $+2.3$ pp at $P=12$ to $-0.4$ to $-0.8$ pp at $P=72$, because the scale is refreshed less often. Larger learning rates produce increasingly negative coverage deviations. The Winkler panels (Fig.~\ref{fig:sens-etaP-winkler} and Fig.~\ref{fig:sens-etaP-winkler-splus}) show the corresponding efficiency. At $P=36$, increasing $\eta$ from $0.03$ to $0.05$ costs $1.3$--$1.5$ pp of coverage and raises the Winkler score by $1.1\%$--$1.8\%$; $\eta=0.1$ costs $3.9$--$4.4$ pp and raises the Winkler score by $4.7\%$--$6.8\%$. Conversely, $\eta=0.01$ raises the coverage by $0.9$--$1.3$ pp and lowers the Winkler score by $0.6\%$--$2.0\%$, but it over-covers by $1.2$ to $1.8$ pp. At $\eta=0.5$, coverage decreases by $15$--$18$ pp and depends only weakly on $P$. The default $(\eta,P)=(0.03,36)$ lies inside the coverage band on all four datasets.}

\begin{figure*}[t]
    \centering
    \includegraphics[width=0.98\linewidth]{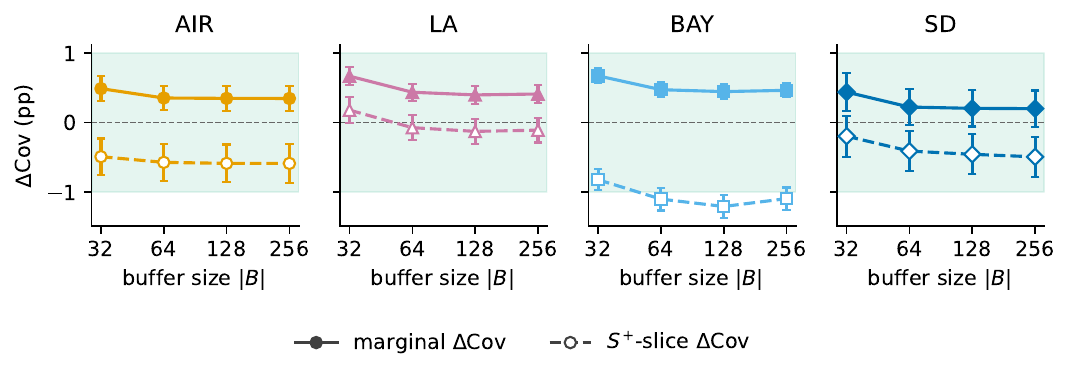}
    \caption{Sensitivity to the rolling recalibration buffer size $B$ (Transformer, 10 seeds): marginal $\Delta$Cov (solid, filled markers) and $S^{+}$-slice $\Delta$Cov (dashed, open markers) for each dataset. Error bars denote the standard deviation across seeds, and the shaded region denotes the empirical coverage-acceptability band $|\Delta\mathrm{Cov}|\leq1$ pp.}
    \label{fig:sens-B}
\end{figure*}

\paragraph{Recalibration buffer size $|\mathcal B|$.}
\textcolor{black}{Fig.~\ref{fig:sens-B} examines the influence of the recalibration buffer size $B$. Across $B\in\{32,64,128,256\}$, the marginal coverage deviation varies by at most $0.3$ pp on every dataset, and the variation on the $S^+$ slice is at most $0.4$ pp. The smallest buffer gives slightly higher coverage, and the Winkler score changes by less than $0.5\%$. The default $B=128$ is used unchanged across datasets. These results indicate that BaCR is not sensitive to the recalibration buffer size over the tested range.}

\begin{figure*}[t]
    \centering
    \includegraphics[width=0.98\linewidth]{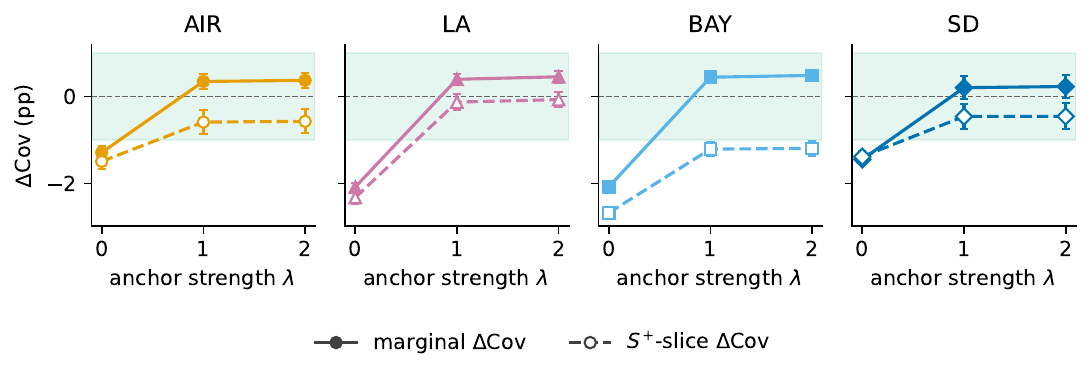}
    \caption{Sensitivity to the anchor strength $\lambda$ (Transformer,
    10 seeds); markers and band as in Fig.~\ref{fig:sens-B}.}
    \label{fig:sens-lambda}
\end{figure*}

\paragraph{Anchor strength $\lambda$.}
\textcolor{black}{Fig.~\ref{fig:sens-lambda} examines the strength $\lambda$ of the quadratic saturation-anchor penalty. Setting $\lambda=0$ removes this penalty while retaining the pinball-based refitting of the affine recalibrator. Without the penalty, BaCR under-covers by $1.3$ to $2.1$ pp on all components and by $1.4$ to $2.7$ pp on the $S^+$ slice. With the penalty, the exact weight matters little: $\lambda=1$ and $\lambda=2$ differ by less than $0.1$ pp on every dataset and on both views, and the Winkler score changes by less than $0.5\%$ over the whole range. Thus, the penalty is necessary under causal feedback, but BaCR is not sensitive to its weight once it is active. We use $\lambda=1$ as the common default across datasets.}

\begin{figure*}[t]
    \centering
    \includegraphics[width=0.98\linewidth]{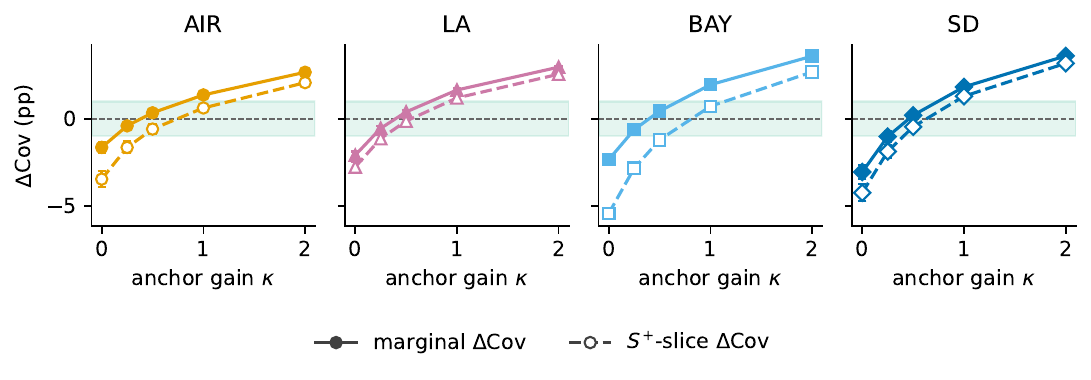}
    \caption{Sensitivity to the anchor gain $\kappa$ (Transformer, 10 seeds); markers and band as in Fig.~\ref{fig:sens-B}.}
    \label{fig:sens-kappa}
\end{figure*}

\paragraph{Anchor gain $\kappa$.}
Fig.~\ref{fig:sens-kappa} examines the gain $\kappa$ that maps the observed saturation statistic to the component-specific anchor target $\log s^{\mathrm{anchor}}_{j,k}=\kappa\,\mathrm{sat}_{j,k}$. When $\kappa=0$, the affine recalibrator is still refit using the pinball loss, while the anchor penalty is centered at the identity scale $\log s_j=0$. Increasing $\kappa$ therefore strengthens the saturation-dependent expansion target rather than changing the overall penalty weight. \textcolor{black}{Across $\kappa\in\{0,0.25,0.5,1,2\}$, Fig.~\ref{fig:sens-kappa} shows that the coverage increases monotonically with $\kappa$. On all components, the deviation moves from $-1.6$ to $-3.1$ pp at $\kappa=0$ to $+2.7$ to $+3.6$ pp at $\kappa=2$. On the $S^+$ slice, it moves from $-2.8$ to $-5.4$ pp to $+2.1$ to $+3.2$ pp. The Winkler score is almost unchanged for $\kappa\le0.5$, and increases by $1.7\%$--$3.3\%$ at $\kappa=1$ and by $7.5\%$--$13.7\%$ at $\kappa=2$. Under causal feedback, $\kappa$ is therefore the most influential hyperparameter after the step size: it sets how strongly the observed saturation expands the intervals. The default $\kappa=0.5$ is the only tested value that keeps all four datasets within the coverage band on all components; $\kappa=1$ brings the BAY $S^+$ slice into the band, but over-covers on all components. We use $\kappa=0.5$ as the common default across datasets.}

\begin{figure*}[t]
    \centering
    \includegraphics[width=0.98\linewidth]{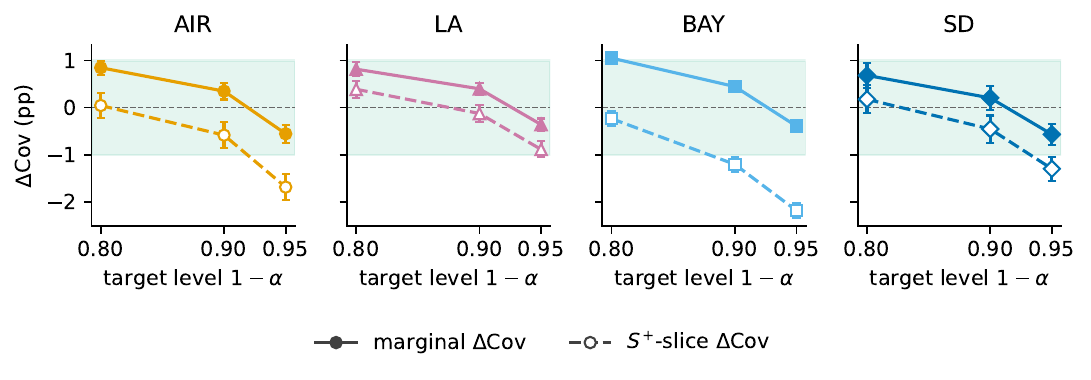}
    \caption{Sensitivity to the target level $1-\alpha$ (Transformer, 10 seeds); markers and band as in Fig.~\ref{fig:sens-B}. $\Delta$Cov is measured against the respective target ($80/90/95\%$).}
    \label{fig:sens-level}
\end{figure*}

\paragraph{Target level.}
Fig.~\ref{fig:sens-level} examines BaCR at target coverage levels $1-\alpha\in\{0.80,0.90,0.95\}$, with $\Delta\mathrm{Cov}$ measured relative to the corresponding target and all other hyperparameters held fixed. \textcolor{black}{At the $80\%$ target, the marginal coverage deviation ranges from $+0.7$ pp on SD to $+1.1$ pp on BAY, while the $S^+$ deviation ranges from $-0.2$ to $+0.4$ pp. The $90\%$ target reproduces the coverage pattern of the main experiments. At the more extreme $95\%$ target, the marginal deviations are between $-0.4$ and $-0.6$ pp, but the $S^+$ slice under-covers by $0.9$ to $2.2$ pp, and BAY exhibits the largest $S^+$ deficit. This deterioration on the hardest components is consistent with the reduced outward level-space headroom at more extreme target levels.} On the fixed quantile grid, the widening budget
\[
\delta_{\max}
=\min\{\tau_{\mathrm{lo}}-q_{\min},
       q_{\max}-\tau_{\mathrm{hi}}\}
\]
decreases from $0.09$ at the $80\%$ target to $0.04$ at $90\%$ and $0.015$ at $95\%$. Consequently, the tracker reaches its outer boundaries after a smaller outward displacement, making the boundary-limited regime more likely. The target-level sweep therefore shows that BaCR remains stable at moderate coverage levels, while very
high target coverage remains more challenging under a fixed finite quantile grid.

\medskip
\textcolor{black}{Overall, the default configuration lies inside the coverage band on all four datasets, while the BAY $S^+$ slice remains just outside it. The step size $\eta$ and the saturation gain $\kappa$ are the two influential hyperparameters: both change the coverage monotonically, and moderate values give a stable coverage--Winkler trade-off. The recalibration period has a smaller effect, and the buffer size and the anchor strength (once $\lambda>0$) have only mild effects. At the $95\%$ target, the $S^+$ slice under-covers as the available quantile-level headroom shrinks.} These patterns are qualitatively consistent with the roles of fixed-step fluctuation and boundary clipping in the analysis.

\end{document}